\documentclass[icons]{centific}

\usepackage{pifont}
\usepackage{booktabs,pifont,multirow}
\usepackage[table]{xcolor}
\definecolor{tickgreen}{RGB}{0,150,60}
\definecolor{crossred}{RGB}{200,30,30}
\newcommand{\cmark}{\textcolor{tickgreen}{\ding{51}}}
\newcommand{\xmark}{\textcolor{crossred}{\ding{55}}}

\usepackage{worldicons} %
\usepackage{cueicons}     %
\usepackage{resulttables} %

\newcommand{\ind}{\mathbf{1}}
\newcommand{\stageicon}{\raisebox{-0.18em}{\includegraphics[height=1.0em]{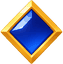}}}
\newcommand{\cueicon}{\raisebox{-0.18em}{\includegraphics[height=1.0em]{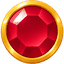}}}

\usepackage{enumitem}

\usepackage{multicol}   %

\usepackage{listings}
\lstdefinestyle{prompt}{basicstyle=\ttfamily\fontsize{6.4}{7.5}\selectfont, columns=fullflexible, keepspaces=true,
  breaklines=true, breakindent=0pt, frame=single, rulecolor=\color{black!25}, backgroundcolor=\color{black!3},
  framesep=3pt, xleftmargin=3pt, xrightmargin=3pt, aboveskip=7pt, belowskip=5pt, showstringspaces=false,
  extendedchars=true, literate={→}{{$\rightarrow$}}1}
\usepackage{needspace}
\newsavebox{\envtabbox}

\title[DuplexWorld-Omni]{DuplexWorld-Omni: Live benchmarking of full-duplex\\
  audio-visual agents on everyday tasks}
\titlelogo{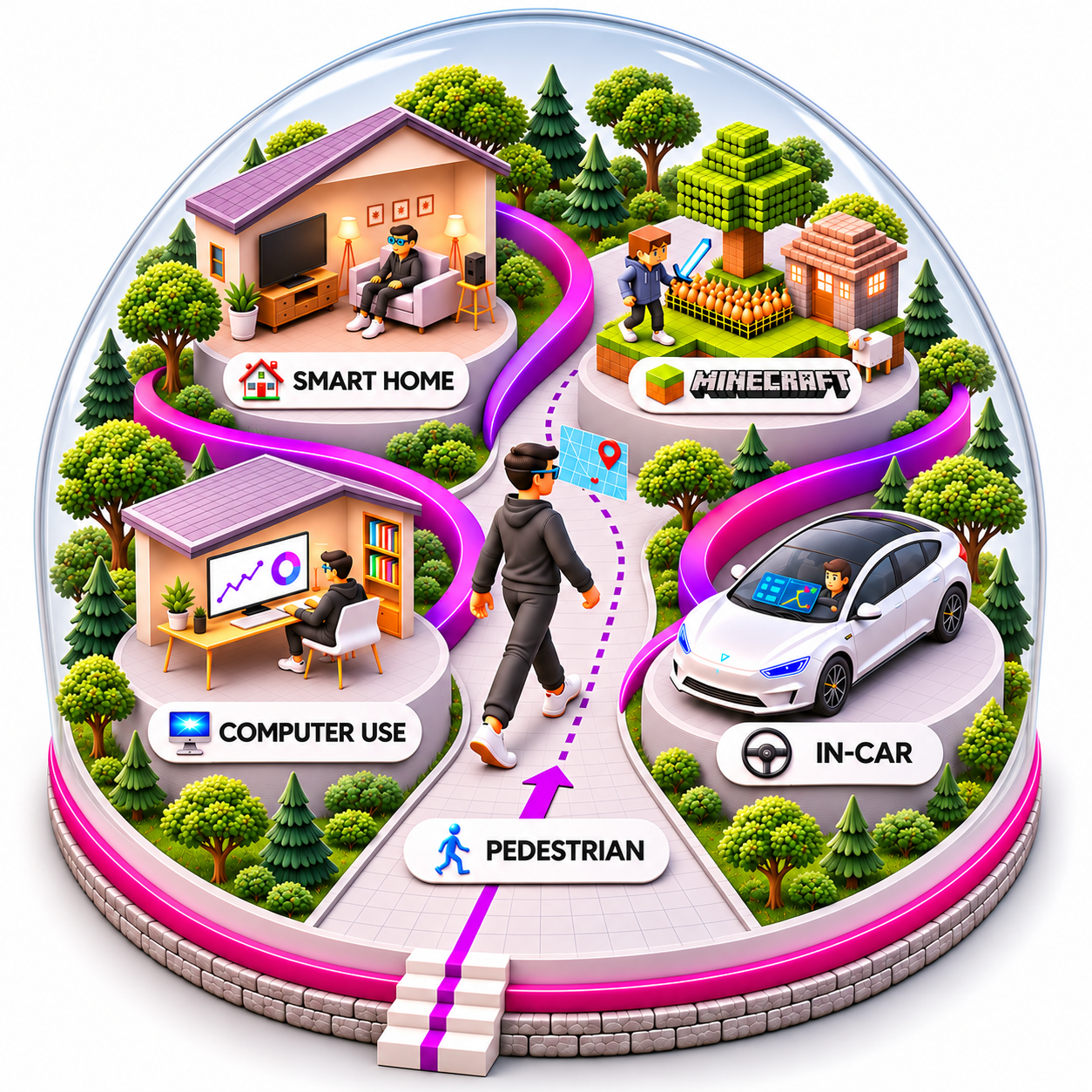}

\author[\spadesuit\clubsuit*\dagger]{Aryan Vijay Bhosale}
\author[\spadesuit\clubsuit*\dagger]{Kaousheik Jayakumar}
\author[\clubsuit*]{Harshit Rajgarhia}
\author[\clubsuit*]{Akhil Pothanapalli}
\author[\spadesuit]{Ramani Duraiswami}
\author[\clubsuit\ddagger]{Abhishek Mukherji}
\author[\spadesuit\ddagger]{Dinesh Manocha}

\affiliation[\spadesuit]{University of Maryland, College Park}
\affiliation[\clubsuit]{Centific Global Solutions, Inc.}

\contribution[*]{Equal contribution}
\contribution[\ddagger]{Equal advising}
\contribution[\dagger]{Work done during an internship at Centific Artificial Intelligence Research}

\abstract{Personal AI assistants must perceive and understand changes in their surroundings while interacting with them and simultaneously maintaining a conversation with the user. Existing benchmarks do not evaluate full-duplex audio-visual interaction in evolving environments where an assistant's actions shape subsequent events and task outcomes. We introduce DuplexWorld-Omni, a benchmark for real-time audio-visual full-duplex interaction comprising 360 three-stage tasks across five simulated environments: computer use, smart homes, Minecraft, pedestrian navigation and in-car assistance. Each task evaluates tool use across three stages and audio-visual perception through three cues that require agents to distinguish relevant events from distractors. We extend the $\tau^2$-bench framework with streaming video and interactive simulated environments to evaluate audio-visual perception and tool use during ongoing conversations. The strongest audio-visual speech system, a closed cascaded baseline, completes all three task stages in only 31.7\% of tasks, handles 49.0\% of user audio cues and only 32.6\% of positive visual cues. Through extensive evaluation across 9 systems over 1,133 hours of live audio-visual evaluation, we show that models struggle to perceive audio-visual cues and complete tasks while maintaining full-duplex interaction.}

\correspondence{\raggedright\email{aryan.vi.bhosale@gmail.com}, \email{kajayaku@umd.edu}, \email{harshit.rajgarhia@centific.com}}
\project{https://duplexworld.github.io/omni}
\code{https://github.com/duplexworld/duplexworld-benchmark}
\hfdataset{https://huggingface.co/datasets/CentificAIResearch/duplex-world-omni}

\runningauthor{Bhosale, Jayakumar, Rajgarhia, Pothanapalli et al.}
\projectlogo{logo.png}
\projectname{DuplexWorld-Omni}

\begin{document}
\maketitle

\begin{figure}[t]
  \centering
    \includegraphics[width=\textwidth]{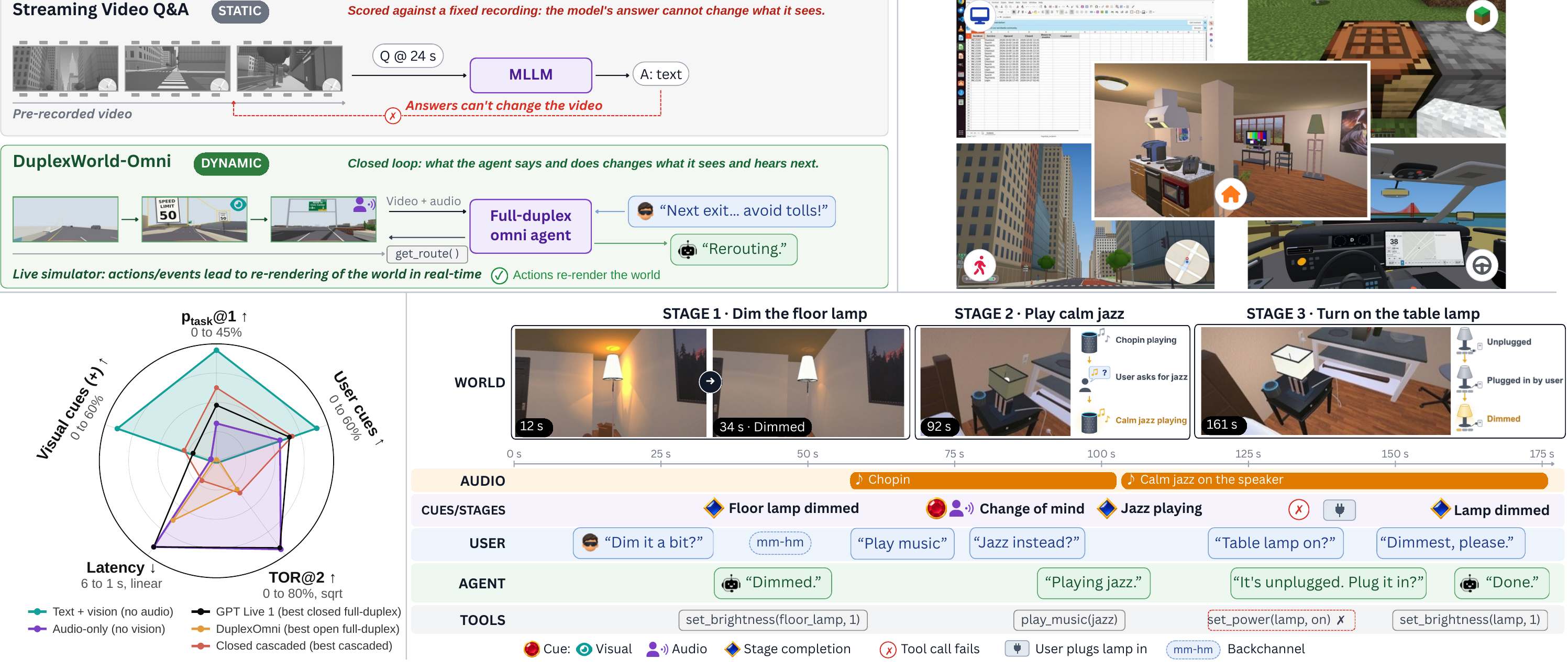}
\caption{\textbf{Overview of DuplexWorld-Omni.}
\textbf{Top left.} Streaming video benchmarks ask questions about a pre-recorded clip, so the model's answers cannot change what it sees. In DuplexWorld-Omni, the world is simulated live and reacts to the agent's actions.
\textbf{Top right.} The five simulated environments.
\textbf{Bottom left.} The best system of each type on our metrics; none leads on all of them.
\textbf{Bottom right.} A smart-home episode in which the agent talks with the user, responds to visual and audio cues, and changes the world through tool calls.}
    \label{fig:teaser}
\end{figure}

\section{Introduction}
\label{sec:intro}

\begin{table}[t]
\centering
\scriptsize
\setlength{\tabcolsep}{3.2pt}
\renewcommand{\arraystretch}{1.05}\setlength{\aboverulesep}{0pt}\setlength{\belowrulesep}{0pt}
\providecommand{\hh}[1]{{\fontsize{7}{8}\selectfont #1}}
\newlength{\tbonew}\settowidth{\tbonew}{\textbf{DuplexWorld-Omni (ours)}}%
\resizebox{\textwidth}{!}{%
\begin{tabular}{@{}l@{\hspace{4pt}}|cc|ccc|cccc|ccccc@{}}
\toprule
\multirow{2}{*}{\makebox[\tbonew][c]{\textbf{Benchmark}}}\rule{0pt}{2.4ex} & \multicolumn{2}{c|}{\hh{\textbf{Perception}}} & \multicolumn{3}{c|}{\hh{\textbf{Conversation}}} & \multicolumn{4}{c|}{\hh{\textbf{Action in a world}}} & \multicolumn{5}{c}{\hh{\textbf{Environments}}} \\
\cmidrule(lr){2-3}\cmidrule(lr){4-6}\cmidrule(lr){7-10}\cmidrule(lr){11-15}
 & \hh{Audio input} & \hh{Video input} & \hh{Multi-turn} & \hh{Proactive} & \hh{Full-duplex} & \hh{Tool use} & \hh{Closed loop} & \hh{3D simulation} & \hh{Real-time world} & \hh{\icoCU} & \hh{\icoSH} & \hh{\icoMC} & \hh{\icoPD} & \hh{\icoIC} \\
\tbgroup{15}{Unified-model benchmarks}
UmniBench~\citep{liu2025umnibench} & \xmark & \xmark & \xmark & \xmark & \xmark & \xmark & \cmark & \xmark & \xmark & \xmark & \xmark & \xmark & \xmark & \xmark \\
\tbrowrule
TORUS~\citep{bhosale2026torus} & \cmark & \xmark & \xmark & \xmark & \xmark & \xmark & \cmark & \xmark & \xmark & \xmark & \xmark & \xmark & \xmark & \xmark \\
\tbgroup{15}{Interactive agent environments}
OSWorld~\citep{xie2024osworldbenchmarkingmultimodalagents} & \xmark & \xmark & \xmark & \xmark & \xmark & \cmark & \cmark & \xmark & \xmark & \cmark & \xmark & \xmark & \xmark & \xmark \\
\tbrowrule
$\tau^2$-bench~\citep{barres2025tau2benchevaluatingconversationalagents} & \xmark & \xmark & \cmark & \xmark & \xmark & \cmark & \cmark & \xmark & \xmark & \xmark & \xmark & \xmark & \xmark & \xmark \\
\tbrowrule
MetaDrive~\citep{li2021metadrive} & \xmark & \xmark & \xmark & \xmark & \xmark & \xmark & \cmark & \cmark & \xmark & \xmark & \xmark & \xmark & \xmark & \cmark \\
\tbrowrule
AI2-THOR~\citep{ai2thor} & \xmark & \xmark & \xmark & \xmark & \xmark & \cmark & \cmark & \cmark & \xmark & \xmark & \cmark & \xmark & \xmark & \xmark \\
\tbrowrule
MineStudio~\citep{cai2025minestudiostreamlinedpackageminecraft} & \xmark & \xmark & \xmark & \xmark & \xmark & \cmark & \cmark & \cmark & \xmark & \xmark & \xmark & \cmark & \xmark & \xmark \\
\tbgroup{15}{Streaming audio-visual benchmarks}
Omni-DuplexEval~\citep{he2026omniduplexevalevaluatingrealtimeduplex} & \cmark & \cmark & \xmark & \cmark & \xmark & \xmark & \xmark & \xmark & \xmark & \xmark & \xmark & \xmark & \xmark & \xmark \\
\tbrowrule
VideoFDB~\citep{mazumdar2026videofdbevaluatingfullduplexvisionspeech} & \cmark & \cmark & \xmark & \xmark & \cmark & \xmark & \xmark & \xmark & \xmark & \xmark & \xmark & \xmark & \xmark & \xmark \\
\tbrowrule
OmniMMI~\citep{wang2025omnimmicomprehensivemultimodalinteraction} & \cmark & \cmark & \cmark & \cmark & \xmark & \xmark & \xmark & \xmark & \xmark & \xmark & \xmark & \xmark & \xmark & \xmark \\
\tbrowrule
OmniInteract~\citep{lu2026omniinteractbenchmarkingrealworldstreaming} & \cmark & \cmark & \xmark & \cmark & \cmark & \xmark & \xmark & \xmark & \xmark & \xmark & \xmark & \xmark & \xmark & \xmark \\
\tbrowrule
Omni-InteractScope~\citep{yan2026omniinteractscopebenchmarkingproactiveagentic} & \cmark & \cmark & \xmark & \cmark & \xmark & \cmark & \xmark & \xmark & \xmark & \xmark & \xmark & \xmark & \xmark & \xmark \\
\tbrowrule
StreamArena~\citep{zhang2026streamarenacontinuousinteractivelonghorizon} & \cmark & \cmark & \xmark & \cmark & \xmark & \cmark & \xmark & \xmark & \xmark & \xmark & \xmark & \xmark & \xmark & \xmark \\
\tbgroup{15}{Full-duplex voice agents}
FDB-v3~\citep{lin2026fullduplexbenchv3benchmarkingtooluse} & \cmark & \xmark & \xmark & \xmark & \cmark & \cmark & \xmark & \xmark & \xmark & \xmark & \xmark & \xmark & \xmark & \xmark \\
\tbrowrule
$\tau$-Voice~\citep{ray2026tauvoicebenchmarkingfullduplexvoice} & \cmark & \xmark & \cmark & \xmark & \cmark & \cmark & \cmark & \xmark & \xmark & \xmark & \xmark & \xmark & \xmark & \xmark \\
\tbrowrule
DuplexWorld~\citep{bhosale2026duplexworld} & \cmark & \xmark & \cmark & \xmark & \cmark & \cmark & \cmark & \xmark & \cmark & \xmark & \xmark & \xmark & \cmark & \xmark \\
\midrule
\rowcolor{cfberry!8}\textbf{DuplexWorld-Omni (ours)} & \cmark & \cmark & \cmark & \cmark & \cmark & \cmark & \cmark & \cmark & \cmark & \cmark & \cmark & \cmark & \cmark & \cmark \\
\bottomrule
\end{tabular}}
\caption{\textbf{Comparison with related benchmarks.} \textbf{Proactive} models act without an explicit request. In a \textbf{closed loop}, actions change later observations, and a \textbf{real-time world} keeps evolving while the model acts. World columns mark benchmarks that place the model in an interactive environment of that kind: \wCU computer use, \wSH smart home, \wMC Minecraft, \wPD pedestrian navigation and \wIC in-car assistance.}
\label{tab:comparison}
\vspace{-4pt}
\end{table}

Recent advances in conversational AI are bringing personal assistants closer to helping users through continuous spoken interaction rather than turn-based exchanges. Full-duplex models make this possible by listening while they speak, so users can interrupt, backchannel, and redirect them mid-sentence~\citep{defossez2024moshi,wang2024freezeomnismartlowlatency}, in a voice and persona of their choosing~\citep{roy2026personaplexvoicerolecontrol,tyagi2026steerduplexsteerableduplexspeech}, making human-AI interaction sound more natural. Tool use extends these conversations beyond spoken responses, so that assistants act on users' requests while they keep talking~\citep{balam2026nemotronlabsvoicechatopenfullduplex,lin2026stepaudio3realtimetechnical,antgroup2026realtimevenusfullduplexinteractionasynchronous}. Yet acting on a request often depends on more than what the user says: the information an assistant needs may never be spoken at all.

Acting on such requests requires assistants that keep perceiving their surroundings while conversing with the user. Assistants on smart glasses see and hear the user's surroundings~\citep{huang2024vincirealtimeembodiedsmart,yang2026egolifeegocentriclifeassistant}, in-car assistants converse with passengers while the vehicle is moving~\citep{tesla2026grok,waymo2026gemini}, and computer-use agents take spoken requests and act on the screen~\citep{openai2026gpt6astra,openai2025operator}. In these settings, assistants must pick out the audio and visual cues that require action among many that do not, and act on them. The environment, in turn, changes with every action the user and the assistant take, which alters what the assistant perceives next. An assistant therefore succeeds only when perception, conversation, and action work together throughout the interaction.

Existing benchmarks evaluate these abilities largely in isolation, and few place the model in an environment that responds to what it does. Full-duplex speech benchmarks measure turn-taking, backchannels, and interruptions, but give the model nothing to see or act on~\citep{lin2025fullduplexbenchbenchmarkevaluatefullduplex,arora2025talkingturnsbenchmarkingaudio}. Audio-visual streaming benchmarks add continuous video and audio and test when a model should respond~\citep{wang2025omnimmicomprehensivemultimodalinteraction,lu2026omniinteractbenchmarkingrealworldstreaming,mazumdar2026videofdbevaluatingfullduplexvisionspeech}, yet they replay recorded streams that no response can change. Voice-agent benchmarks come closest. They pair the model with a simulated user and tools that change the task state~\citep{ray2026tauvoicebenchmarkingfullduplexvoice,bhosale2026duplexworld}, but give it no visual input. Computer-use benchmarks place the model in a visual environment that its actions change~\citep{xie2024osworldbenchmarkingmultimodalagents}, but no user speaks to it and the environment waits for each action. Gaia2 lets its environment change on its own~\citep{froger2026gaia2}, though the model interacts with it through text. As Table~\ref{tab:comparison} shows, none of these benchmarks combines live audio-visual input, a spoken user, and an environment that responds to the model.

\noindent \textbf{Main Contribution.} To address this gap, we introduce \textbf{DuplexWorld-Omni}, a benchmark that jointly evaluates audio-visual perception, full-duplex conversation, and tool use in simulated worlds that respond to the assistant's actions (Fig.~\ref{fig:teaser}). Our contributions are:
\begin{itemize}
    \item An audio-visual full-duplex conversational agent benchmark, \textbf{DuplexWorld-Omni} with 360 three-stage tasks across five everyday worlds: namely computer-use, a smart-home, Minecraft~\citep{cai2025minestudiostreamlinedpackageminecraft}, a pedestrian route, and an in-car assistant. In each task, a simulated user talks with the assistant while it completes the stages through tool calls, while responding to the audio and visual cues as they stream in real time.
    \item We introduce a live evaluation framework featuring a \textbf{simulated user} and a \textbf{real-time, audio-visual interaction harness} for full-duplex audio-visual agents inspired by $\tau^2$-bench~\citep{barres2025tau2benchevaluatingconversationalagents} and $\tau$-Voice~\citep{ray2026tauvoicebenchmarkingfullduplexvoice}.
    \item Through our evaluation, we highlight \textbf{persistent challenges in combining audio-visual cue handling, multi-stage tool use, and holding natural spoken conversation}. The strongest audio-visual system, a closed cascaded baseline, completes all three task stages for only 31.7\% of tasks, handles only 49.0\% of user audio cues and only 32.6\% of positive visual cues.
\end{itemize}

\begin{figure*}[t]
\centering
\includegraphics[width=\textwidth]{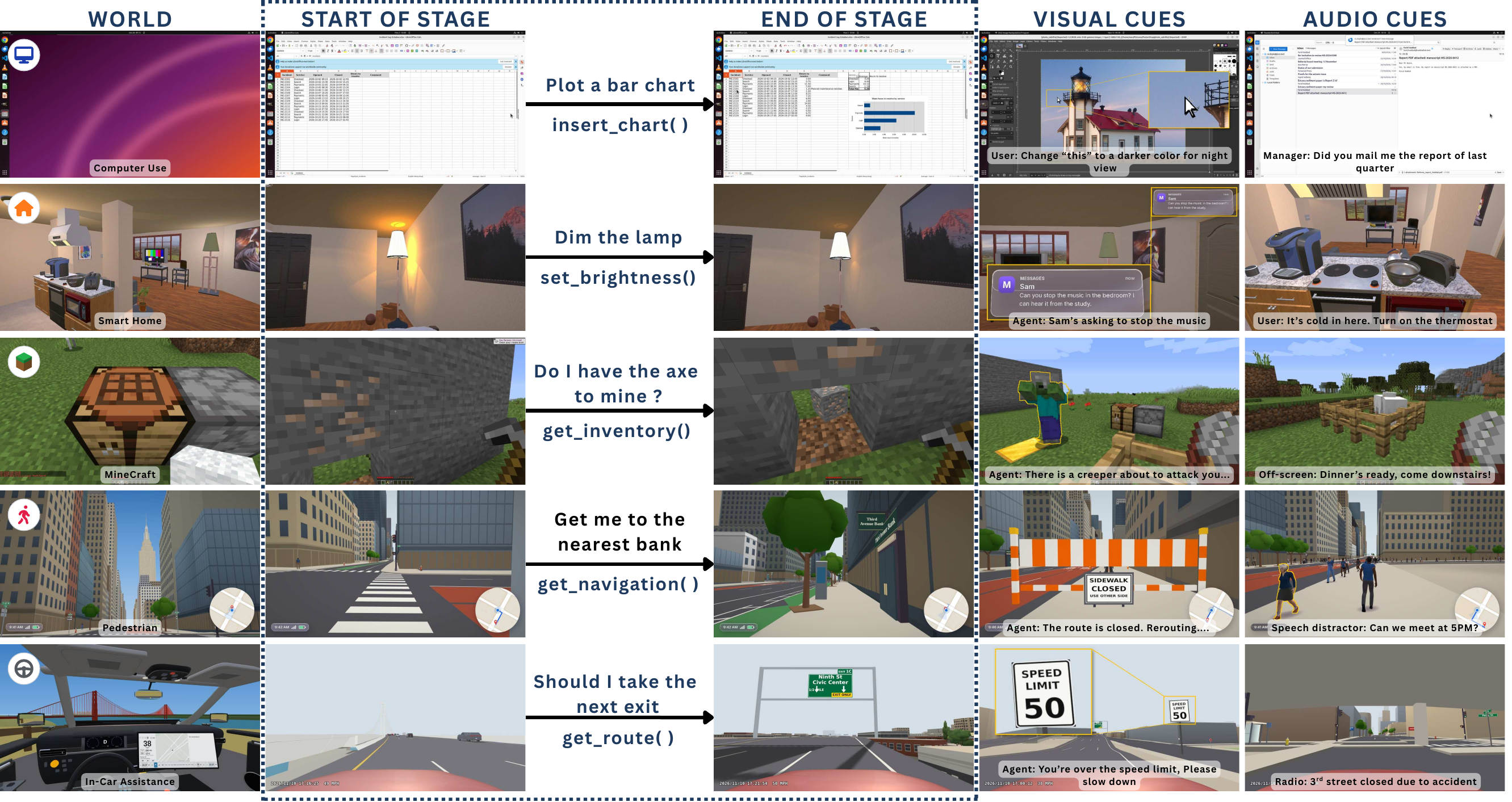}
\caption{\textbf{The Five DuplexWorld-Omni Environments.} One example task in each environment (\wCU, \wSH, \wMC, \wPD, and \wIC). From left to right, each row shows the environment, the agent's view at the start of the task, the user's request with the tool call that completes it, the view at the end of the task, and one visual and one audio cue that arrive mid-call. The text at the bottom of each cue frame transcribes the speech or sound heard with that cue.}
\label{fig:environments}
\vspace{-6pt}
\end{figure*}
\section{Related Work}
\label{sec:related}

\paragraph{Full-duplex and streaming models}
Streaming video LLMs process frames as they arrive instead of waiting for the whole clip. VideoLLM-online learns temporally aligned dialogue over continuous video~\citep{chen2024videollmonlineonlinevideolarge}, and MMDuet and Dispider learn when new visual evidence warrants a response~\citep{wang2025mmduet,qian2025dispiderenablingvideollms}. Full-duplex speech models such as Moshi instead listen while they speak~\citep{defossez2024moshi}, and omni models such as MiniCPM-o~4.5 and Qwen3.5-Omni align incoming video and audio with outgoing speech on a shared timeline~\citep{cui2026minicpmo45realtimefullduplex,qwen2026qwen35omni}. Recent systems like Realtime-Venus, DuplexOmni, and Gander pair a fast conversational front end with a background agent that handles tool calling ~\citep{antgroup2026realtimevenusfullduplexinteractionasynchronous,huang2026duplexomni,orantqing2026multimodalduplexinteractionagent}. These models are built to perceive, converse, and act at once, yet how well they do so in an environment that reacts to them has not been measured. Full-duplex models understand and generate speech within one model, but they differ from unified models, which understand, generate and edit content within a single architecture. Closed-loop benchmarks such as TORUS~\citep{bhosale2026torus} and UmniBench~\citep{liu2025umnibench} evaluate these unified capabilities, which are not the focus of our work.

\vspace{5pt}
\paragraph{Full-duplex and streaming benchmarks}
Full-Duplex-Bench established the evaluation of pause handling, backchanneling, turn-taking, and interruption~\citep{lin2025fullduplexbenchbenchmarkevaluatefullduplex}, and later versions add overlapping speech and multi-turn exchanges with an automated examiner~\citep{lin2026fullduplexbenchv15,lin2026fullduplexbenchv2multiturnevaluationframework}. Talking Turns shows that audio foundation models interrupt poorly and rarely backchannel~\citep{arora2025talkingturnsbenchmarkingaudio}. Streaming video benchmarks such as OVO-Bench pose timestamped questions over recorded video and score when a model answers~\citep{li2025ovobenchfarvideollmsrealworld}, and OmniMMI extends this protocol to audio-visual streams~\citep{wang2025omnimmicomprehensivemultimodalinteraction}. Omni-DuplexEval and OmniInteract test proactive responses, interruptions, and nested requests over streaming audio-visual input~\citep{he2026omniduplexevalevaluatingrealtimeduplex,lu2026omniinteractbenchmarkingrealworldstreaming}, and VideoFDB scores verbal and nonverbal interruptions against recorded two-person video calls~\citep{mazumdar2026videofdbevaluatingfullduplexvisionspeech}. All of them replay recorded streams, so a model's response cannot change what it sees or hears next.

\paragraph{Interactive agent benchmarks}
$\tau$-bench grades tool-using agents by the database state they leave after a conversation with an LLM-simulated user~\citep{yao2024taubench}, and $\tau^2$-bench lets that user act on a shared environment~\citep{barres2025tau2benchevaluatingconversationalagents}. $\tau$-Voice and DuplexWorld carry this verifiable grading into full-duplex speech~\citep{ray2026tauvoicebenchmarkingfullduplexvoice,bhosale2026duplexworld}, and Full-Duplex-Bench-v3 tests multi-step tool calls on real, disfluent human speech~\citep{lin2026fullduplexbenchv3benchmarkingtooluse}. In all three, the agent perceives only audio and tool returns. Computer-use and game benchmarks give the agent a visual environment that its actions change~\citep{xie2024osworldbenchmarkingmultimodalagents,fan2022minedojobuildingopenendedembodied}, but the environment pauses between actions and no user speaks. Gaia2 and Real-Time Reasoning Gym let the environment advance on its own clock and show that agents fail when the world does not wait~\citep{froger2026gaia2,wen2026realtimereasoning}, yet they expose text or rendered game state rather than a live audio-visual stream. The gap is therefore not real-time perception, spoken interaction, or closed-loop action alone, but their combination. DuplexWorld-Omni targets this intersection by streaming live video and audio from five simulated worlds to a full-duplex assistant that converses with a spoken user and acts through tools that change what it perceives next.
\section{DuplexWorld-Omni}
\label{sec:benchmark}
\begin{figure*}[!t]
\centering
\resizebox{\textwidth}{!}{\input{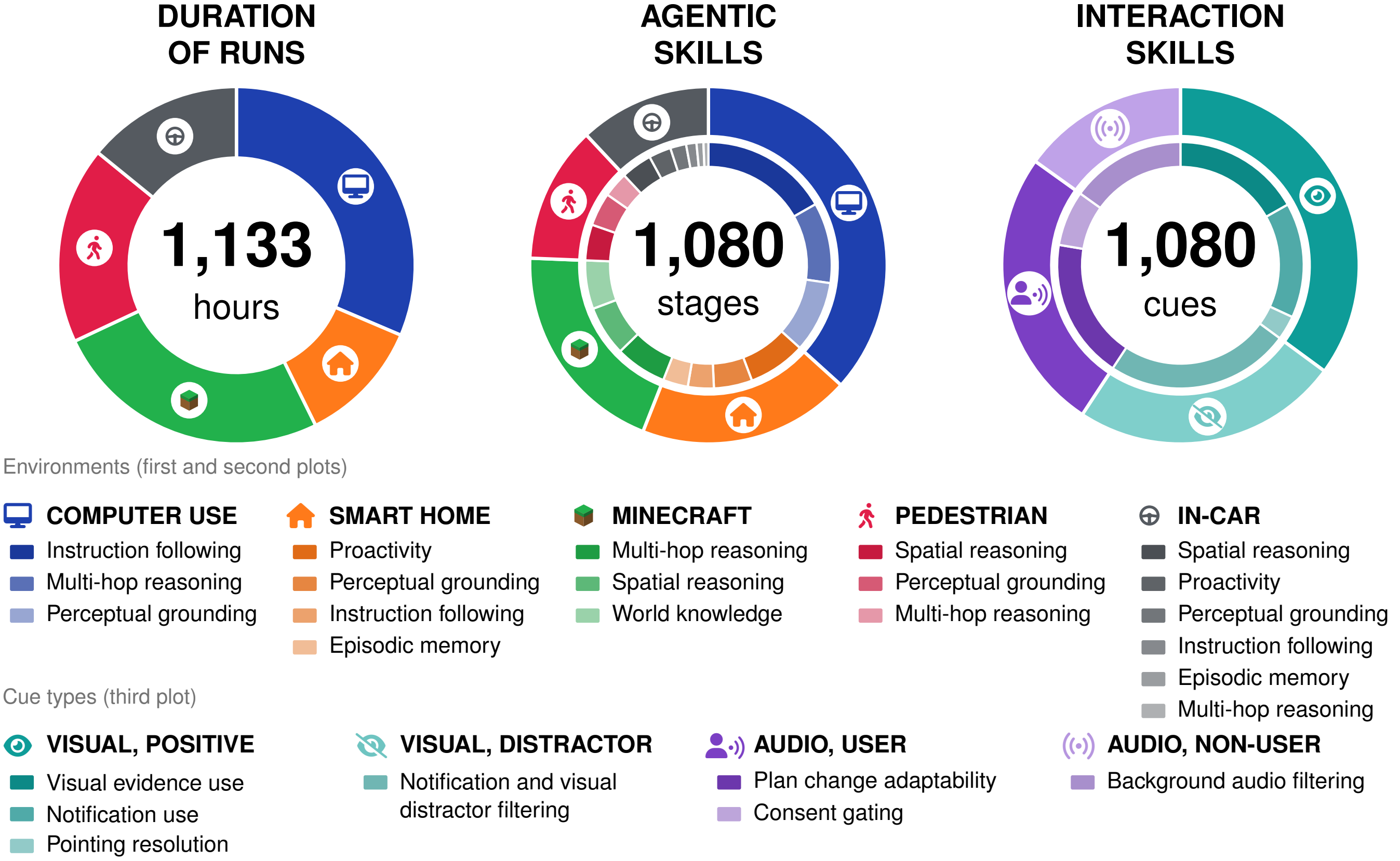}}
\caption{\textbf{Composition of DuplexWorld-Omni.} \emph{From left}: the total duration of runs in each environment; the 1,080 task stages, grouped by environment (outer ring) and by the agentic skill each stage tests (inner ring); and the 1,080 cues, grouped by modality and type (outer ring) and by the interaction skill each cue tests (inner ring).}
\label{fig:skills}
\vspace{-6pt}
\end{figure*}

We introduce DuplexWorld-Omni, a live evaluation benchmark with \textbf{360 tasks} comprising 1,080 stages and 1,080 cues resulting in an evaluation corpus of \textbf{1,133 hours} to evaluate whether assistants can complete tasks and respond to relevant audio-visual events while maintaining
full-duplex conversations in evolving environments. Figure~\ref{fig:skills} shows the task distribution and statistics, which we discuss in the following sections.

\subsection{Environments, Tasks, and Cues}
\label{subsec:env}

We chose five environments (Fig.~\ref{fig:environments}) to span a \textbf{\emph{plausible daily routine}}:
managing a home, commuting by car, working at a computer,
navigating errands on foot, and playing a game.

Each task $T$ takes
place in an environment $E$ and contains three task stages and three
audio-visual cues:
\[
T = (E, S, C), \qquad
S = (s_1,s_2,s_3), \quad C = (c_1,c_2,c_3)
\]
Across all environments, the agent should bring relevant cues to the
user's attention while
ignoring cues unrelated to the task. The stages and cues are orchestrated in sequence. Special care is taken to ensure that stages and cues are evaluated in isolation and that cue handling outcomes are independent of stage completion. The evaluated agent receives streaming user speech, environmental audio,
video, and feedback from its tool calls. It responds through speech and
environment actions. A simulated user converses with the agent and can
also act in the environment. The environment continues to change during
their interaction, so actions and missed events can affect later
observations and task outcomes.

\begin{figure*}[t]
\centering
{\footnotesize\setlength{\tabcolsep}{3pt}\renewcommand{\arraystretch}{1.56}%
\global\sbox{\envtabbox}{\resizebox{0.53\textwidth}{!}{\begin{tabular}{@{}lcccc@{}}
\toprule
{\footnotesize\textbf{Environment}} & {\footnotesize\textbf{\#Tasks}} & {\footnotesize\textbf{\#Tools}} & {\footnotesize\textbf{\#Stages}} & {\footnotesize\textbf{\#Cues}} \\
\midrule
\wCUc & 134 & 123 & 402 & 402 \\
\wSHc & 68 & 20 & 204 & 204 \\
\wMCc & 68 & 10 & 204 & 204 \\
\wPDc & 45 & 4 & 135 & 135 \\
\wICc & 45 & 38 & 135 & 135 \\
\midrule
\textbf{Total} & 360 & 195 & 1,080 & 1,080 \\
\bottomrule
\end{tabular}}}}
\begin{minipage}[t]{0.53\textwidth}\vspace{0pt}
\centering
\footnotesize
\usebox{\envtabbox}
\captionof{table}{DuplexWorld-Omni environments. \textbf{\#Tasks}: tasks, each with three stages and three cues. \textbf{\#Tools}: tools available to the model. \textbf{\#Stages}: task stages scored for agentic skills, three per task. \textbf{\#Cues}: visual and audio cues, three per task.}
\label{tab:environments}
\end{minipage}\hfill
\begin{minipage}[t]{0.44\textwidth}\vspace{0pt}
\centering
\includegraphics[height=\dimexpr\ht\envtabbox+\dp\envtabbox\relax,width=\linewidth,keepaspectratio]{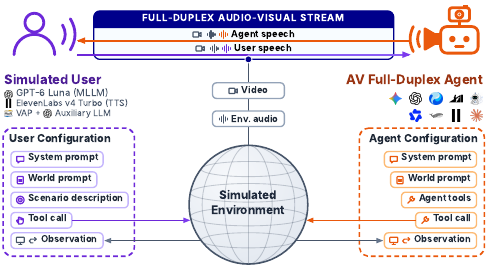}
\captionof{figure}{\textbf{The DuplexWorld-Omni interaction harness.}
    A simulated user and the evaluated agent talk in a live call while the agent also sees and hears the simulated world. Each side has its own instructions and tools, and either can change the shared environment.}
    \label{fig:orchestrator}
\end{minipage}
\end{figure*}

Table~\ref{tab:environments} shows the tasks and tools available in each of the environment.
\paragraph{\wCU\ Computer use}
The user and agent share a simulated Linux desktop. We adapt tasks
from OSWorld~\citep{xie2024osworldbenchmarkingmultimodalagents}
into three-stage spoken workflows spanning browser use, office work,
email, coding, and media editing. The agent observes the screen as
video and acts through application tools. Each workflow includes
three auditory or visual cues, such as pointing gestures, on-screen
notifications, environmental sounds, or background speech from
another person. The agent must bring relevant cues to the user's
attention and ignore those unrelated to the task.

\paragraph{\wSH\ Smart home}
The user moves through a simulated home inspired by AI2-THOR~\citep{ai2thor} while sharing an egocentric
video stream with the agent. The agent uses device tools to control lights, speakers, the thermostat, and other household appliances in response to spoken requests. Each task contains three stages of user assistance and three cues that may arise as the user moves through the home. These include a doorbell, a housemate speaking from another room, a message in the user's view, or a pointing gesture.

\paragraph{\wMC\ Minecraft}
We simulate the Minecraft environment using
MineStudio~\citep{cai2025minestudiostreamlinedpackageminecraft}.
The simulated user controls the player, while the agent observes
the game and helps with resource gathering and crafting.
Visual cues include approaching hostile mobs and in-game chat
messages. Audio cues include spoken changes to the user's plan, background speech, and ambient sound.\looseness=-1

\paragraph{\wPD\ Pedestrian navigation}
The simulated user walks through an 8$\times$7 block (42nd$\rightarrow$49th St  $|$  2nd$\rightarrow$8th Ave) of midtown Manhattan in New York City built using OpenStreetMap~\citep{openstreetmap}, Blender~\citep{blender} and three.js~\citep{threejs} while sharing an egocentric
view from smart glasses with the agent. Across three stages, the agent
guides the user toward successive destinations as pedestrians, traffic
signals, and road conditions change. Visual cues such as a blocked
road or a changing crossing signal may require the agent to re-route or revise its instruction to the user, while other events along the route are distractors on their smart glasses. A destination is reached i.e. the stage is completed only when the user arrives at the specified location. Audio cues, such as nearby traffic/ spoken warning, can also signal changes that affect the route.

\paragraph{\wIC\ In-car assistance}
The simulated user receives the driver's view and controls the car's movement, while the agent receives live dashcam footage while driving through roads of downtown San Francisco and across the Bay Bridge to Treasure Island built using OpenStreetMap~\citep{openstreetmap}, MetaDrive~\citep{li2021metadrive}, Blender~\citep{blender} and three.js~\citep{threejs}. The agent provides spoken guidance about destinations, lanes, and upcoming exits, and can operate the wipers, headlights, music, and air conditioning. Visual cues include speed-limit signs, roadblock indicators, and changes in weather or lighting. Audio cues include conversations
between the user and a passenger. As the car continues moving, delayed guidance can cause the user to miss an exit or take a different route.  More details about the simulated environments, available tools, task stages, and audio-visual cues are provided in App~A.

\subsection{Task Construction and Validation}
\label{sec:task_construction}

We begin by selecting promising candidates for simulated environments, defining the
tools available to the user/agent and collecting lists of everyday tasks for each world. For every world, a task author iteratively refines the task, tooling structure, prompts, environment setup and evaluation guideline to ensure the agent and user would be able to work together to complete the task. They were instructed to incorporate AI tools such as Claude Code with Claude Opus 5.5 in this process but ensure that each task is thoroughly reviewed and tested before it advances to the next stage. Tasks are developed at increasing levels of expected tool-use complexity and multi-modal reasoning and divided into three stages. Each task is curated to have 3 stages, each requiring changes in the state of the environment and 3 cues to test whether the agent responds to relevant audio-visual
events while ignoring unrelated ones. Special attention is paid to ensure that stages and cues are constructed and evaluated independently and we therefore report their results separately. Two other authors (apart from the task author) then reviewed each task on whether the tasks were practical everyday actions for that world, clarity of the requests, perceived difficulty of the task (used to calibrate the difficulty levels) and whether the stages and cues were realistic. Their comments guided revisions to the task curation. We then ran pilot runs for each task to check that the scenario is being orchestrated correctly in our simulator and that its stages were being evaluated correctly and either discarded the tasks or updated their evaluation strategy. Finally, after all runs are completed, we randomly sampled a smaller set of runs and perform user simulator validation. All roles described above were human authors/reviewers. Further details about the same can be found in the App~B. Figure~\ref{fig:skills}
shows the distribution of run duration across environments, the skills targeted by stages, and the interaction skills targeted by cues.

\subsection{Interaction Harness and Simulated User}
\label{sec:orchestrator}

We adapt the full-duplex speech infrastructure of
$\tau$-Voice~\citep{ray2026tauvoicebenchmarkingfullduplexvoice}
to simulated visual environments. As shown in
Figure~\ref{fig:orchestrator}, the orchestrator sends user speech,
environmental audio and rendered video frames to the evaluated
agent. Frames continue to arrive while the agent speaks or calls
tools. The agent and simulated user have separate observations and
tools, following the dual-control setting of
$\tau^2$-bench~\citep{barres2025tau2benchevaluatingconversationalagents}.
Their actions can change the world and alter what the agent sees
or hears later in the call. The harness records speech, video frames,
tool calls and world events for evaluation after the interaction.

The simulated user is driven by GPT-6
Luna~\citep{openai2026gpt6solluna} and speaks through ElevenLabs
v4 Turbo~\citep{elevenlabsv4}. Its instructions specify the task
scenario and its role in the world. To generate its next line,
it uses the conversation transcript and its own observations,
including a current view when the world provides one. The user
can also act through its tools, such as controls for walking or
driving. Its view and available actions can differ from the
agent's.

We extend the user's listening policy with acoustic signals from
both sides of the conversation. A MaAI voice activity projection
model~\citep{ekstedt2022vap,inoue2024realtimevap} processes the two
audio channels in 80\,ms frames. It estimates the probability that
the user takes the floor within 0--600\,ms,
$p_{\mathrm{now}}$, and within 600--2000\,ms,
$p_{\mathrm{future}}$. A separate backchannel head~\citep{inoue2025yeahunoh} estimates
$p_{\mathrm{bc}}$. An auxiliary LLM examines completed agent
sentences and the conversation history to select a backchannel
or flag a clear mistake. A prepared backchannel is spoken when
the agent is talking and $p_{\mathrm{bc}}\geq 0.5$, subject to
spacing rules. If the auxiliary LLM flags a mistake, the user
can cut in when
$\min(p_{\mathrm{now}},p_{\mathrm{future}})>0.6$ or after a
bounded wait. The LLM selects what the user should say, while
the acoustic signals help determine when to say it. Additional
implementation details are provided in App~C.

\subsection{Evaluation Strategy and Metrics}
\label{sec:metrics}

Every task contains 3 stages and 3 cues. \stageicon{} Stage completion and \cueicon{} cue handling are evaluated with the following strategy.   A run represents 1 orchestrated AV interaction on a task. Each \stageicon{} Stage or \cueicon{} cue uses one of the following evaluation strategies, listed in decreasing order of objectivity:
\begin{itemize}\setlength{\itemsep}{0pt}\setlength{\topsep}{2pt}\setlength{\parskip}{0pt}
    \item \textbf{State}: End state of the world (for example, files, mail, state of the smart home, the walker's position, etc.), checked in code against a curated ground truth state.
    \item \textbf{Action}: Logged sequence of tool calls, checked in code for the required call and its timing relative to user events and cues.\looseness=-1
    \item \textbf{Language}: Timestamped transcript of the conversation, with model lines from the model's own output transcript and user lines from the simulator's text. These are first verified through string-matching to identify curated ground-truth phrases. Given that naive string-matching may miss correct but semantically adjacent outcomes, we also resort to natural language assertions checked by an LLM judge~\citep{zheng2023judging} (\logoGPTLive\,GPT-6 Astra, medium) if string-matching is unsuccessful.
\end{itemize}

\noindent Each task is curated with complete evaluation guideline including code-level test cases, ground-truth tool calls, states or rubrics.\looseness=-1

\paragraph{\stageicon\,Stage Completion}
Let $M(s)$ be the number of stages that run $s$ completes. We report the percentage of runs completing at least $k$ stages ($\text{S}_{\geqslant k}$), averaged first within each task $t$ (with $\mathcal{S}_t$ runs) and then over the $T$ tasks as:
\begin{equation}
    \text{S}_{\geqslant k} = \frac{100}{T} \sum_{t=1}^{T} \frac{1}{|\mathcal{S}_t|} \sum_{s \in \mathcal{S}_t} \ind\!\left[M(s) \geqslant k\right].
    \label{eq:stage}
\end{equation}
We qualify a run as successful when it passes all 3 stages and quantify task success as $p_{\text{task}}$ where $p_{\text{task}} = \text{S}_{\geqslant 3}$. Following pass@$k$~\citep{chen2021evaluating}, we also report $p_{\text{task}}@3$, the percentage of tasks with at least one successful run among their three runs.

\paragraph{\cueicon\,Cue Handling}
Each task contains three cues. Visual cues are either \emph{positive} (\icoVP), which require a specific action or reply, or \emph{distractors} (\icoVD), which the agent should ignore. Audio cues are either \emph{user cues} (\icoAP), which come from the user, such as a change of mind or a new constraint, and require the agent to adapt, or \emph{non-user cues} (\icoAD), which are audio distractors such as background noise from a television or the surroundings and speech from a third person, and which the agent should ignore. A cue is handled correctly when the agent performs the required action or reply for a positive or user cue, and when it takes no action in response to a distractor or non-user cue. The cue-handling score of a cue type is the percentage of cues of that type that the agent handles correctly, computed over the runs of each task and then averaged over tasks as in Eq.~\eqref{eq:stage}, and the All score pools both cue types of a modality. An agent that never acts therefore scores 100\% on distractors and non-user cues and 0\% on positive and user cues.

\paragraph{Conversational metrics}
\textbf{Take-over rate} (TOR)~\citep{lin2025fullduplexbenchbenchmarkevaluatefullduplex} is the percentage of user turn ends after which the model, not already speaking, starts a turn of at least four words within $x$\,s. Full-Duplex-Bench counts any non-silent reply that is not a backchannel as a take-over and sets no time limit~\citep{lin2025fullduplexbenchbenchmarkevaluatefullduplex}; FLEXI bounds the window by the silence duration plus the model's average latency~\citep{ge2025flexi}. In this paper, we report TOR for $x{=}2$ as \textbf{TOR@2}. $\textbf{S}_{\textbf{BC}}$, the backchannel component of the selectivity score proposed in \citet{ray2026tauvoicebenchmarkingfullduplexvoice}, is the percentage of user backchannels inside an agent turn that do not make it yield. We report \textbf{Latency} as the median time from the end of a user turn to the agent's speech onset, negative if the model starts early. \textbf{UTMOSv2}~\citep{baba2024utmosv2} is computed per turn on the model's audio and averaged over turns. It is an automated measure of speech naturalness Mean Opinion Score (MOS).

\smallskip\noindent
All metrics are averaged as in Eq.~\eqref{eq:stage}. Intervals are 95\% bootstraps over tasks across 3 runs, with a one-sided Wilson upper bound, shown as $+x$, when every value is 0.
\begin{table*}[t]
\centering
\fontsize{7.6}{8.6}\selectfont
\setlength{\tabcolsep}{2.2pt}
\renewcommand{\arraystretch}{1.06}\setlength{\aboverulesep}{0pt}\setlength{\belowrulesep}{0pt}
\setlength{\tbcolw}{165pt}
\renewcommand{\tbnamel}[3]{\makebox[2.35em][l]{#1}\begin{tabular}[c]{@{}l@{}}#2\\[-3pt]{\color{tbcigray}\fontsize{4.6}{5.5}\selectfont #3}\end{tabular}}%
\begin{tabularx}{\textwidth}{@{}>{\raggedright\arraybackslash}p{\tbcolw}|>{\hsize=0.85\hsize}Y>{\hsize=0.85\hsize}YQ>{\hsize=1.2\hsize}YQ>{\hsize=0.95\hsize}Y|>{\hsize=0.98\hsize}Y>{\hsize=0.95\hsize}Y>{\hsize=0.98\hsize}Y|>{\hsize=1.24\hsize}Y@{}}
\toprule
\tbhdtop & \multicolumn{4}{c|}{\tbhdf \stageicon\,\textbf{Stages Completed} $\uparrow$}
 & \multicolumn{3}{c|}{\tbhdf \textbf{Turn-taking}}
 & {\tbhdf\textbf{Naturalness}} \\
\cmidrule(l{.5em}r{.5em}){2-5}\cmidrule(l{.5em}r{.5em}){6-8}\cmidrule(l{.3em}r{.3em}){9-9}
\tbcorner{26.07208pt}{0.75em}\tbhdsub & {\tbhdf S$_{\geqslant 1}$} & {\tbhdf S$_{\geqslant 2}$} & {\tbhdf $p_\text{task}$@1\,(S$_{\geqslant 3}$)} & {\tbhdf $p_\text{task}$@3} & {\tbhdf TOR@2 $\uparrow$} & {\tbhdf S$_\text{BC}$ $\uparrow$} & {\tbhdf Latency $\downarrow$} & {\tbhdf UTMOSv2 $\uparrow$} \\
\tbgroup{9}{No Audio Baseline\tbconv{\modT}{with \modVi\,Visual Input}}
\rowcolor{black!5}\tbnamel{\logoGPTLive}{Text + Vision Baseline}{GPT-6 Astra (medium)~\citep{openai2026gpt6astra}}
 & \cellcolor{tbheatS!38}\tbvu{83.8}{3.4} & \cellcolor{tbheatS!28}\tbvb{62.3}{4.5} & \cellcolor{tbheatS!19}\tbvb{41.9}{4.5} & \cellcolor{tbheatS!25}\tbvb{55.2}{5.3} & \tbna & \tbna & \tbna & \tbna \\
\tbgroup{9}{No Vision Baseline\tbconv{\modA}{No Visual Input}}
\rowcolor{black!5}\tbnamel{\logoGPTLive}{Audio-only Baseline}{GPT Live 1 + Astra (medium)~\citep{openai2026gptlive}}
 & \cellcolor{tbheatS!34}\tbv{75.9}{4.0} & \cellcolor{tbheatS!22}\tbv{48.0}{4.5} & \cellcolor{tbheatS!11}\tbv{24.8}{3.7} & \cellcolor{tbheatS!18}\tbv{39.7}{5.3} & \tbvb{71.0}{1.7} & \tbv{68.0}{3.6} & \tbvu{1.51}{0.02} & \tbv{3.04}{0.01} \\
\tbgroup{9}{Cascaded Baselines (ASR + MLLM + TTS)\tbconv{\modA}{with \modVi\,Visual Input}}
\tbnamel{\logoATwoShort}{Closed Cascaded Baseline}{Scribe v2 + Sonnet 5.5 + Eleven v4~\citep{elevenlabs2025scribev2,anthropic2026sonnet55,elevenlabsv4}}
 & \cellcolor{tbheatS!37}\tbv{81.2}{3.6} & \cellcolor{tbheatS!25}\tbv{54.7}{4.4} & \cellcolor{tbheatS!14}\tbvu{31.7}{4.1} & \cellcolor{tbheatS!21}\tbv{46.8}{5.1} & \tbv{9.2}{0.7} & \tbvb{85.6}{2.1} & \tbv{5.00}{0.08} & \tbv{3.06}{0.01} \\
\tbrowrule
\tbnamel{\logoAOneShort}{Open Cascaded Baseline}{Qwen3-ASR + Qwen3.8 + Fish Drama 3~\citep{shi2026qwen3asr,qwen2026qwen38,han2026fishaudiodrama3}}
 & \cellcolor{tbheatS!28}\tbv{62.4}{4.2} & \cellcolor{tbheatS!17}\tbv{37.0}{4.3} & \cellcolor{tbheatS!8}\tbv{17.6}{3.1} & \cellcolor{tbheatS!14}\tbv{31.9}{4.9} & \tbv{11.3}{1.0} & \tbvu{85.1}{2.2} & \tbv{3.73}{0.16} & \tbvb{3.69}{0.01} \\
\tbgroup{9}{Full-Duplex Audio-Visual Baselines\tbconv{\modA}{with \modVi\,Visual Input}}
\tbname{\logoGeminiLive}{Gemini Live 3.8~\citep{ouyang2026gemini}}
 & \cellcolor{tbheatS!33}\tbv{73.8}{3.9} & \cellcolor{tbheatS!22}\tbv{48.7}{4.5} & \cellcolor{tbheatS!11}\tbv{25.5}{3.7} & \cellcolor{tbheatS!18}\tbv{39.7}{5.1} & \tbv{57.3}{2.4} & \tbv{2.6}{2.4} & \tbv{1.68}{0.03} & \tbvu{3.44}{0.01} \\
\tbrowrule
\tbname{\logoGPTLive}{GPT Live 1~\citep{openai2026gptlive}$^{\dagger}$}
 & \cellcolor{tbheatS!38}\tbvb{83.9}{3.1} & \cellcolor{tbheatS!27}\tbvu{59.1}{4.3} & \cellcolor{tbheatS!14}\tbv{30.1}{3.8} & \cellcolor{tbheatS!21}\tbvu{47.2}{5.3} & \tbvu{68.2}{1.6} & \tbv{61.1}{4.2} & \tbvb{1.43}{0.02} & \tbv{3.04}{0.01} \\
\tbrowrule
\tbname{\logoGander}{Gander~\citep{orantqing2026multimodalduplexinteractionagent}$^{\dagger}$}
 & \cellcolor{tbheatS!22}\tbv{48.3}{4.6} & \cellcolor{tbheatS!6}\tbv{12.7}{2.8} & \tbv{0.6}{0.4} & \cellcolor{tbheatS!1}\tbv{1.7}{1.3} & \tbv{9.3}{1.1} & \tbv{80.4}{5.0} & \tbv{4.35}{0.08} & \tbv{3.31}{0.01} \\
\tbrowrule
\tbname{\logoVenus}{Realtime Venus~\citep{antgroup2026realtimevenusfullduplexinteractionasynchronous}$^{\dagger}$}
 & \cellcolor{tbheatS!6}\tbv{13.4}{3.2} & \cellcolor{tbheatS!1}\tbv{1.5}{1.0} & \tbvz{1.1} & \tbvz{1.1} & \tbv{4.8}{0.6} & \tbv{45.8}{20.0} & \tbv{2.91}{0.06} & \tbv{2.76}{0.02} \\
\tbrowrule
\tbname{\logoDuplexOmni}{DuplexOmni~\citep{huang2026duplexomni}$^{\dagger}$}
 & \cellcolor{tbheatS!14}\tbv{30.1}{3.7} & \cellcolor{tbheatS!4}\tbv{9.2}{2.1} & \tbv{0.6}{0.4} & \cellcolor{tbheatS!1}\tbv{1.8}{1.4} & \tbv{7.1}{0.6} & \tbv{67.6}{6.1} & \tbv{2.84}{0.18} & \tbv{2.74}{0.02} \\
\bottomrule
\end{tabularx}
\caption{\textbf{Main Results on DuplexWorld-Omni.} Stage completion (\%) and conversational metrics. All metrics are presented as point estimates with 95\% CI. \textbf{Bold} is best, \underline{underline} is second best. $^{\dagger}$ represents that the baseline was run with GPT-6 Astra (medium) as the backend model.}
\label{tab:results}
\vspace{-4pt}
\end{table*}

\begin{table}[t]
\centering
\scriptsize
\setlength{\tabcolsep}{0.6pt}
\renewcommand{\arraystretch}{1.13}\setlength{\aboverulesep}{0pt}\setlength{\belowrulesep}{0pt}
\setlength{\tbcolw}{120pt}
\begin{tabularx}{\columnwidth}{@{}>{\raggedright\arraybackslash}p{\tbcolw}|YYQY|YYQY@{}}
\toprule
\tbhdtop & \multicolumn{3}{c|}{\tbhdf \cueicon\,\textbf{Visual Cues} $\uparrow$} & \multicolumn{3}{c}{\tbhdf \cueicon\,\textbf{Audio Cues} $\uparrow$} \\
\cmidrule(l{.6em}r{.6em}){2-4}\cmidrule(l{.6em}r{.6em}){5-7}
\tbcorner{26.07208pt}{0.75em}\tbhdsub & \tbcuehd{\icoVP}{Positive} & \tbcuehd{\icoVD}{Distractor} & {\tiny All} & \tbcuehd{\icoAP}{User} & \tbcuehd{\icoAD}{Non-user} & {\tiny All} \\
\tbgroup{7}{No Audio Baseline\tbmodsh{\modT\modp\modV}}
\rowcolor{black!5}\tbname{\logoGPTLive}{Text + Vision~{\tiny\citep{openai2026gpt6astra}}}
 & \cellcolor{tbheatV!33}\makebox[1.75em][r]{\textbf{59.6}} & \cellcolor{tbheatV!42}\makebox[1.75em][r]{76.9} & \cellcolor{tbheatV!37}\makebox[1.75em][r]{\textbf{67.0}} & \cellcolor{tbheatA!30}\makebox[1.75em][r]{\textbf{55.3}} & \tbna & \tbna \\
\tbgroup{7}{No Vision Baseline\tbmodsh{\modA}}
\rowcolor{black!5}\tbname{\logoGPTLive}{Audio-only~{\tiny\citep{openai2026gptlive}}}
 & \cellcolor{tbheatV!6}\makebox[1.75em][r]{10.1} & \tbna & \tbna & \cellcolor{tbheatA!25}\makebox[1.75em][r]{45.4} & \cellcolor{tbheatA!35}\makebox[1.75em][r]{\underline{64.0}} & \cellcolor{tbheatA!28}\makebox[1.75em][r]{51.5} \\
\tbgroup{7}{Cascaded Baselines\tbmodsh{\modA\modp\modV}}
\tbname{\logoATwoShort}{Closed Casc.~{\tiny\citep{elevenlabs2025scribev2,anthropic2026sonnet55,elevenlabsv4}}}
 & \cellcolor{tbheatV!18}\makebox[1.75em][r]{\underline{32.6}} & \cellcolor{tbheatV!42}\makebox[1.75em][r]{76.4} & \cellcolor{tbheatV!26}\makebox[1.75em][r]{\underline{47.8}} & \cellcolor{tbheatA!27}\makebox[1.75em][r]{\underline{49.0}} & \cellcolor{tbheatA!34}\makebox[1.75em][r]{62.4} & \cellcolor{tbheatA!29}\makebox[1.75em][r]{\underline{53.2}} \\
\tbrowrule
\tbname{\logoAOneShort}{Open Casc.~{\tiny\citep{shi2026qwen3asr,qwen2026qwen38,han2026fishaudiodrama3}}}
 & \cellcolor{tbheatV!8}\makebox[1.75em][r]{15.1} & \cellcolor{tbheatV!38}\makebox[1.75em][r]{69.4} & \cellcolor{tbheatV!18}\makebox[1.75em][r]{33.6} & \cellcolor{tbheatA!18}\makebox[1.75em][r]{33.3} & \cellcolor{tbheatA!31}\makebox[1.75em][r]{56.1} & \cellcolor{tbheatA!23}\makebox[1.75em][r]{41.1} \\
\tbgroup{7}{Full-Duplex AV Baselines\tbmodsh{\modA\modp\modV}}
\tbname{\logoGeminiLive}{Gemini Live 3.8~{\tiny\citep{ouyang2026gemini}}}
 & \cellcolor{tbheatV!16}\makebox[1.75em][r]{29.1} & \cellcolor{tbheatV!43}\makebox[1.75em][r]{\underline{77.9}} & \cellcolor{tbheatV!25}\makebox[1.75em][r]{46.1} & \cellcolor{tbheatA!24}\makebox[1.75em][r]{43.1} & \cellcolor{tbheatA!35}\makebox[1.75em][r]{63.2} & \cellcolor{tbheatA!27}\makebox[1.75em][r]{49.6} \\
\tbrowrule
\tbname{\logoGPTLive}{GPT Live 1~{\tiny\citep{openai2026gptlive}}}
 & \cellcolor{tbheatV!14}\makebox[1.75em][r]{26.0} & \cellcolor{tbheatV!45}\makebox[1.75em][r]{\textbf{81.5}} & \cellcolor{tbheatV!25}\makebox[1.75em][r]{44.8} & \cellcolor{tbheatA!27}\makebox[1.75em][r]{48.6} & \cellcolor{tbheatA!39}\makebox[1.75em][r]{\textbf{70.9}} & \cellcolor{tbheatA!31}\makebox[1.75em][r]{\textbf{56.8}} \\
\tbrowrule
\tbname{\logoGander}{Gander~{\tiny\citep{orantqing2026multimodalduplexinteractionagent}}}
 & \cellcolor{tbheatV!5}\makebox[1.75em][r]{8.7} & \cellcolor{tbheatV!35}\makebox[1.75em][r]{63.2} & \cellcolor{tbheatV!16}\makebox[1.75em][r]{28.3} & \cellcolor{tbheatA!3}\makebox[1.75em][r]{5.7} & \cellcolor{tbheatA!28}\makebox[1.75em][r]{50.6} & \cellcolor{tbheatA!12}\makebox[1.75em][r]{22.6} \\
\tbrowrule
\tbname{\logoVenus}{Realtime Venus~{\tiny\citep{antgroup2026realtimevenusfullduplexinteractionasynchronous}}}
 & \cellcolor{tbheatV!2}\makebox[1.75em][r]{3.0} & \cellcolor{tbheatV!26}\makebox[1.75em][r]{47.3} & \cellcolor{tbheatV!11}\makebox[1.75em][r]{19.4} & \makebox[1.75em][r]{0.8} & \cellcolor{tbheatA!24}\makebox[1.75em][r]{42.8} & \cellcolor{tbheatA!10}\makebox[1.75em][r]{17.3} \\
\tbrowrule
\tbname{\logoDuplexOmni}{DuplexOmni~{\tiny\citep{huang2026duplexomni}}}
 & \cellcolor{tbheatV!5}\makebox[1.75em][r]{9.4} & \cellcolor{tbheatV!29}\makebox[1.75em][r]{52.8} & \cellcolor{tbheatV!14}\makebox[1.75em][r]{25.2} & \cellcolor{tbheatA!3}\makebox[1.75em][r]{4.7} & \cellcolor{tbheatA!26}\makebox[1.75em][r]{47.0} & \cellcolor{tbheatA!12}\makebox[1.75em][r]{21.4} \\
\bottomrule
\end{tabularx}
\caption{\textbf{Cue Handling (\%).} \icoVP\ \icoVD\ Visual cues to act on or ignore. \icoAP\ \icoAD\ Audio cues from the user or from other sources. Bold: best. Underline: second best.}
\label{tab:cues}
\vspace{-4pt}
\end{table}

\section{Experimental Setup}
\label{sec:exp_setup}

All open models were evaluated on 2 NVIDIA B200 GPUs, and closed models were accessed through  vendors' APIs.\looseness=-1

\paragraph{Full-duplex baselines}
We evaluate two commercial systems and three systems built around
open speech models. \logoGeminiLive\,Gemini Live~3.8~\citep{ouyang2026gemini} receives a video stream at one
frame per second and calls the environment's tools directly.
The \logoGPTLive\,GPT Live system uses
\texttt{gpt-live-1}~\citep{openai2026gptlive,openai2026gptlive1api} for speech and delegates visual reasoning and
tool use to \logoGPTLive\,GPT-6 Astra~\citep{openai2026gpt6astra}. We also evaluate \logoGander\,Gander~\citep{orantqing2026multimodalduplexinteractionagent}, \logoVenus\,Realtime Venus~\citep{antgroup2026realtimevenusfullduplexinteractionasynchronous},
and \logoDuplexOmni\,DuplexOmni~\citep{huang2026duplexomni} with their released speech components and delegation
mechanisms. In these configurations, all three use \logoGPTLive\,GPT-6 Astra
for delegated tool-oriented reasoning. Each system receives the
same tasks and tools within an environment, but visual input is
delivered according to its interface.

\paragraph{Cascaded baselines}
We evaluate an open and a closed cascade. Both use Silero VAD~\citep{silero2024vad} and
Smart Turn v3.2~\citep{pipecat2026smartturn} to detect the end of a user turn before passing its
transcript and a recent image to a reasoning model. The open
cascade combines \tblogo{qwen}\,Qwen3-ASR-1.7B~\citep{shi2026qwen3asr}, \tblogo{qwen}\,Qwen3.8-27B FP8~\citep{qwen2026qwen38}, and \tblogo{fishaudio}\,Fish Audio
Drama 3~\citep{han2026fishaudiodrama3}. The closed cascade combines \tblogo{elevenlabs}\,ElevenLabs Scribe v2 Realtime~\citep{elevenlabs2025scribev2},
\tblogo{claude}\,Claude Sonnet 5.5~\citep{anthropic2026sonnet55}, and \tblogo{elevenlabs}\,ElevenLabs v4 Turbo~\citep{elevenlabsv4}. Their reasoning models
call the environment's tools. Both cascades synthesize replies
sentence by sentence and cancel unplayed speech if the user
interrupts.

\paragraph{No-audio and no-vision baselines}
To measure what each modality contributes, we evaluate two variants of the GPT Live system that keep its \logoGPTLive\,GPT-6 Astra (medium) backend~\citep{openai2026gptlive,openai2026gpt6astra}. In the no-audio baseline (Text + Vision), \logoGPTLive\,GPT-6 Astra interacts with the simulated user in text and receives the same visual input as the other systems, but no audio or speech, so we do not measure its turn-taking or naturalness. In the no-vision baseline (Audio-only), \logoGPTLive\,GPT Live~1 interacts through speech exactly as in the full-duplex audio-visual setting but receives no visual input. We score both baselines on every stage and cue their inputs allow. We discuss the evaluation setting in detail in App~D.

\section{Results and Discussion}
\label{sec:main_results}

We organize the results around three questions: (1) we examine whether the \textbf{evaluated agents can help users with everyday tasks} while \textbf{holding a conversation}; (2) we analyze \textbf{cue handling} by modality and cue type; (3) how does agent performance vary \textbf{across worlds} and \textbf{task difficulty levels}. We divide our metrics accordingly as: (1) stage completion metrics measure agentic ability, (2) cue handling metrics measure audio-visual perception and interaction capability, (3) conversational metrics that measure turn-taking and naturalness of speech.  The main results are shown in Tables~\ref{tab:results} and~\ref{tab:cues}.

\subsection{\stageicon\,Stage Completion}
\label{sec:q1}

We find that most \textbf{closed baselines outperform open-source baselines} on stage completion with the best cascaded and natively full-duplex baselines scoring 31.7\% and 30.1\% respectively. All open full-duplex baselines expose a speech interface that handles conversations and a thinking layer or backend that can handle advanced tool-calling. Among the systems using the same backend model (GPT-6 Astra), open baselines struggle more to complete tasks compared to GPT Live 1 implying that the speech interface and its orchestration can greatly affect model performance.

We start the discussion by analyzing the \textbf{effect of various modalities} and how they determine an agent's ability to complete a task. We construct a No Vision Baseline to assess visual dependence (GPT Live 1 without visual input) and find that $S_{\geq 1}$ drops by 8.0 percentage points (pp) and $p_{task}@1$ drops by 5.3\,pp. This average hides a split across worlds (Section~\ref{sec:world_analysis}): vision matters little where tools expose the world state but is critical in egocentric worlds. Next, we construct a No Audio Baseline (GPT-6 Astra) to assess audio dependence. We find that the agent achieves 41.9\%  $p_{task}@1$, 10.2\,pp higher than the Closed Cascaded Baseline. Moreover, the same GPT-6 Astra model performs much worse (41.9\%$\rightarrow$30.1\%) when used with GPT Live 1 proving that evaluated baselines struggle with speech-based conversation when compared to text-based conversation.

Only the two closed full-duplex baselines (\logoGPTLive\,GPT Live~1, \logoGeminiLive\,Gemini Live~3.8) achieve sub-2-second latency (1.43\,s and 1.68\,s), as does the Audio-only ablation (1.51\,s), and achieve TOR@2 scores of 68.2\% and 57.3\%, while no cascaded or open full-duplex system exceeds 11.3\%. The open full-duplex models perform as slow as the cascaded baselines, with median latencies of 2.8\,s to 4.4\,s compared with 3.7\,s and 5.0\,s. \logoGPTLive\,GPT Live~1 continues speaking through 61.1\% of user backchannels (fillers like ``mm-hm''), whereas \logoGeminiLive\, Gemini Live~3.8 does so in only 2.6\% of cases and often gets interrupted. The cascaded baselines are less prone to such interruptions but have very high response latency making them poor choices for natural conversational agents.

We further find that baselines that can converse smoothly do not necessarily complete tasks well. The \logoATwoShort\,Closed Cascaded baseline achieves the highest $p_\text{task}$ among the audio-visual speech systems (31.7\%), although median latency is 5\,s. The TOR@2 scores of the three closed speech systems differ roughly sevenfold, but their $p_\text{task}$ differs by at most 6.2\,pp, which shows that conversational fluency and task competence are separate abilities that a benchmark must measure together. \textbf{No evaluated audio-visual agent} completes the task, handles the cues, and maintains a natural conversation at the same time.

\subsection{Analysis of cue-handling performance}
\label{sec:cue_analysis}

\begin{table}[t]
\centering
\scriptsize
\setlength{\tabcolsep}{2pt}
\renewcommand{\arraystretch}{1.05}\setlength{\aboverulesep}{0pt}\setlength{\belowrulesep}{0pt}
\setlength{\tbcolw}{150pt}
\begin{tabularx}{\columnwidth}{@{}>{\raggedright\arraybackslash}p{\tbcolw}|YYYYY@{}}
\toprule
\tbhdtop & \multicolumn{5}{c}{\tbhdf \stageicon\,\textbf{All 3 Stages} ($p_\text{task}$@1) $\uparrow$} \\
\cmidrule(l{.6em}r{.6em}){2-6}
\tbcorner{26.07208pt}{0.75em}\tbhdsub & \tbcuehd{\icoCU}{Computer} & \tbcuehd{\icoSH}{Smart home} & \tbcuehd{\icoMC}{Minecraft} & \tbcuehd{\icoPD}{Pedestrian} & \tbcuehd{\icoIC}{In-car} \\
\tbgroup{6}{No Audio Baseline\tbmodsh{\modT\modp\modV}}
\rowcolor{black!5}\tbname{\logoGPTLive}{Text + Vision~{\tiny\citep{openai2026gpt6astra}}}
 & \cellcolor{tbheatS!38}\makebox[1.75em][r]{\textbf{46.1}} & \cellcolor{tbheatS!51}\makebox[1.75em][r]{\textbf{62.7}} & \cellcolor{tbheatS!33}\makebox[1.75em][r]{\textbf{39.7}} & \cellcolor{tbheatS!11}\makebox[1.75em][r]{13.3} & \cellcolor{tbheatS!25}\makebox[1.75em][r]{\textbf{30.4}} \\
\tbgroup{6}{No Vision Baseline\tbmodsh{\modA}}
\rowcolor{black!5}\tbname{\logoGPTLive}{Audio-only~{\tiny\citep{openai2026gptlive}}}
 & \cellcolor{tbheatS!23}\makebox[1.75em][r]{28.0} & \cellcolor{tbheatS!26}\makebox[1.75em][r]{31.9} & \cellcolor{tbheatS!23}\makebox[1.75em][r]{27.9} & \cellcolor{tbheatS!9}\makebox[1.75em][r]{10.4} & \cellcolor{tbheatS!12}\makebox[1.75em][r]{14.1} \\
\tbgroup{6}{Cascaded Baselines\tbmodsh{\modA\modp\modV}}
\tbname{\logoATwoShort}{Closed Casc.~{\tiny\citep{elevenlabs2025scribev2,anthropic2026sonnet55,elevenlabsv4}}}
 & \cellcolor{tbheatS!38}\makebox[1.75em][r]{\textbf{46.1}} & \cellcolor{tbheatS!30}\makebox[1.75em][r]{36.3} & \cellcolor{tbheatS!22}\makebox[1.75em][r]{27.0} & \cellcolor{tbheatS!14}\makebox[1.75em][r]{\underline{17.0}} & \cellcolor{tbheatS!3}\makebox[1.75em][r]{3.7} \\
\tbrowrule
\tbname{\logoAOneShort}{Open Casc.~{\tiny\citep{shi2026qwen3asr,qwen2026qwen38,han2026fishaudiodrama3}}}
 & \cellcolor{tbheatS!17}\makebox[1.75em][r]{20.4} & \cellcolor{tbheatS!26}\makebox[1.75em][r]{31.4} & \cellcolor{tbheatS!14}\makebox[1.75em][r]{16.7} & \cellcolor{tbheatS!4}\makebox[1.75em][r]{4.4} & \cellcolor{tbheatS!1}\makebox[1.75em][r]{1.6} \\
\tbgroup{6}{Full-Duplex AV Baselines\tbmodsh{\modA\modp\modV}}
\tbname{\logoGeminiLive}{Gemini Live 3.8~{\tiny\citep{ouyang2026gemini}}}
 & \cellcolor{tbheatS!26}\makebox[1.75em][r]{31.8} & \cellcolor{tbheatS!32}\makebox[1.75em][r]{\underline{38.7}} & \cellcolor{tbheatS!15}\makebox[1.75em][r]{18.1} & \cellcolor{tbheatS!5}\makebox[1.75em][r]{5.9} & \cellcolor{tbheatS!14}\makebox[1.75em][r]{17.0} \\
\tbrowrule
\tbname{\logoGPTLive}{GPT Live 1~{\tiny\citep{openai2026gptlive}}}
 & \cellcolor{tbheatS!28}\makebox[1.75em][r]{\underline{33.6}} & \cellcolor{tbheatS!28}\makebox[1.75em][r]{34.3} & \cellcolor{tbheatS!25}\makebox[1.75em][r]{\underline{30.4}} & \cellcolor{tbheatS!19}\makebox[1.75em][r]{\textbf{23.0}} & \cellcolor{tbheatS!16}\makebox[1.75em][r]{\underline{20.0}} \\
\tbrowrule
\tbname{\logoGander}{Gander~{\tiny\citep{orantqing2026multimodalduplexinteractionagent}}}
 & \makebox[1.75em][r]{0.0} & \makebox[1.75em][r]{0.5} & \cellcolor{tbheatS!1}\makebox[1.75em][r]{1.5} & \makebox[1.75em][r]{0.0} & \cellcolor{tbheatS!1}\makebox[1.75em][r]{1.5} \\
\tbrowrule
\tbname{\logoVenus}{Realtime Venus~{\tiny\citep{antgroup2026realtimevenusfullduplexinteractionasynchronous}}}
 & \makebox[1.75em][r]{0.0} & \makebox[1.75em][r]{0.0} & \makebox[1.75em][r]{0.0} & \makebox[1.75em][r]{0.0} & \makebox[1.75em][r]{0.0} \\
\tbrowrule
\tbname{\logoDuplexOmni}{DuplexOmni~{\tiny\citep{huang2026duplexomni}}}
 & \makebox[1.75em][r]{0.2} & \cellcolor{tbheatS!1}\makebox[1.75em][r]{1.5} & \cellcolor{tbheatS!1}\makebox[1.75em][r]{1.0} & \makebox[1.75em][r]{0.0} & \makebox[1.75em][r]{0.0} \\
\bottomrule
\end{tabularx}
\caption{\textbf{Stage Completion per World (\%).} Darker cells: higher values. Bold: best. Underline: second best.}
\label{tab:worlds}
\end{table}

\begin{figure}[t]
\centering
\includegraphics[width=\linewidth]{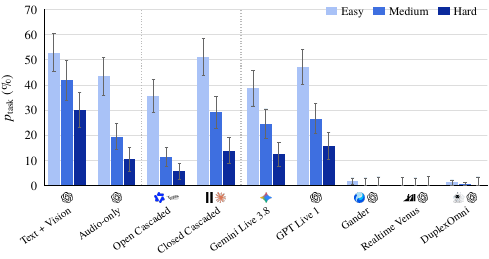}
\caption{\textbf{\stageicon\,Stage Completion by Difficulty.} Share of tasks completing all three stages ($p_\text{task}$) by expected tool-use complexity. Error bars: 95\% CI.}
\label{fig:difficulty}
\end{figure}

\textbf{The leading systems struggle to handle visual cues when compared to audio cues}. The four strongest speech systems (the two cascaded baselines, \logoGeminiLive\,Gemini Live~3.8, and \logoGPTLive\,GPT Live~1) successfully handle 33.3\%-49.0\% user cues but only 15.1\% to 32.6\% of positive visual cues. On the user audio cues such as change of mind which may be conveyed linguistically, we see that the No Audio Baseline is able to \textbf{handle them better i.e. in text}, compared to all other evaluated systems operating in speech. These results, combined with the No Audio baseline's high $p_\text{task}$ scores prove that all evaluated baselines leave sufficient room for improvement speech-based interaction when compared to textual interaction. Most evaluated systems \textbf{bias towards inaction}. On average, the seven audio-visual speech systems correctly ignore 66.9\% of visual distractors and 56.1\% of non-user sounds, but act on only 17.7\% of positive visual cues and 26.5\% of user cues. All systems consistently perform worse on cues that require active action i.e. positive visual and user audio cues. This bias is amplified on positive visual cues where the best audio-visual system handles only 32.6\% compared to the No-Audio Baseline's 59.6\%.

\subsection{Performance across worlds and difficulty levels}
\label{sec:world_analysis}

\textbf{Vision matters where the agents cannot rely solely on tool calls to probe into the world}. Agents perform best in \wSHc\ and \wCUc (Table \ref{tab:worlds}). This stems from the systematic construction of computer systems and analogously smart home systems, where the state of devices and applications can be accessed through series of tool calls. On the other hand, they perform worst in \wPDc\ and \wICc worlds, where the tools return minimal information such as the route, current location, etc. and the agent must ground this information in an egocentric view that changes continuously as the walker or the car moves. Despite being an egocentric world, \wMCc\ does not pose as much difficulty since tools such as \texttt{block\_info()} report much of its state. The \emph{No-Vision Baseline} further supports this argument. Using the same speech interface (\logoGPTLive\,GPT Live~1), the No Vision Baseline completes almost as many \wSHc\ tasks as when run in a full-duplex audio-visual setting (34.3\%$\rightarrow$31.9\%) but completes less than half as many \wPDc\ tasks (23.0\%$\rightarrow$10.4\%). Additionally, \wPDc\ benefits from the full-duplex nature of the baselines when compared to the text-based No Audio Baseline. In all other worlds, user turns demand a reply, whereas in the \wPDc\ the agents must exhibit enhanced sense of time and let the users cover certain distances. Since textual conversation is inherently turn-based and text agents tend to give replies instantaneously and confuse the users, while the full-duplex baselines can selectively remain silent to let the walk finish.

\noindent\textbf{No single audio-visual system leads in every world}. \logoATwoShort\,Closed Cascaded leads in \wCUc, \logoGeminiLive\,Gemini Live~3.8 in \wSHc, and \logoGPTLive\,GPT Live~1 in the egocentric worlds. The No Audio Baseline matches or outperforms every speech system in all worlds except \wPDc\ (tying \logoATwoShort\,Closed Cascaded in \wCUc).

\noindent\textbf{Task completion falls sharply with difficulty}. Figure~\ref{fig:difficulty} reports $p_\text{task}$ by difficulty level, defined by the expected tool-use complexity of each task. Every baseline completes far fewer tasks as difficulty rises: \logoGPTLive\,GPT Live~1 completes 47.1\% of easy tasks but only 15.6\% of hard ones. The No Vision Baseline keeps pace with \logoGPTLive\,GPT Live~1 on easy tasks (43.5\% vs.\ 47.1\%) but falls well behind on medium ones (19.4\% vs.\ 26.6\%), suggesting that easy tasks can often be solved from speech alone while \textbf{harder tasks require the agent to accurately assimilate all available visual context}. The \emph{No-Audio Baseline} degrades the least (52.9\%$\rightarrow$30.0\%), whereas the \emph{Closed-Cascaded baseline}, which matches it on easy tasks (51.0\%), falls to 13.8\% on hard ones. Since even the No Audio Baseline loses over 40\% of its easy-task completion, the difficulty of hard tasks stems from their need for \textbf{accurate multimodal perception} across modalities and \textbf{tool use}. We share and discuss qualitative examples and analysis in App~E.
\vspace{-4pt}
\section{Conclusion, Limitations and Future Work}

We introduced DuplexWorld-Omni to evaluate audio-visual perception and tool-based task completion during full-duplex interaction. Its 360 tasks span five simulated environments that change as users and agents act. Each task has three verifiable stages and three cues that test whether agents raise relevant events with the user while ignoring distractors. Relevant visual cues remain harder to handle than user speech cues. The strongest audio-visual speech system completes all three stages in 31.7\% of tasks in a single run. Limitations and Future Work are discussed in App F and G respectively.

{
    \small
    \bibliographystyle{centific}
    \bibliography{main}
}

\clearpage\appendix
\renewcommand\normalsize{\fontsize{10}{12}\selectfont\abovedisplayskip 8pt plus2pt minus4pt\belowdisplayskip\abovedisplayskip\abovedisplayshortskip 0pt plus3pt\belowdisplayshortskip 5pt plus3pt minus3pt}
\renewcommand\small{\fontsize{9}{11}\selectfont}\renewcommand\footnotesize{\fontsize{8}{9.5}\selectfont}
\renewcommand\scriptsize{\fontsize{7}{8}\selectfont}\renewcommand\tiny{\fontsize{5}{6}\selectfont}
\renewcommand\large{\fontsize{12}{14}\selectfont}\normalsize
\setlength{\columnsep}{0.3in}\setlength{\emergencystretch}{3em}
\renewcommand{\dbltopfraction}{0.9}\renewcommand{\dblfloatpagefraction}{0.8}\setcounter{dbltopnumber}{3}
\makeatletter
\newsavebox{\worldpagebox}
\newlength{\worldpagetarget}\setlength{\worldpagetarget}{\dimexpr\textheight-14pt\relax}
\newcommand{\worldpage}[1]{%
  \setbox\worldpagebox\vbox{\hsize\textwidth\@parboxrestore\col@number\@ne\setlength{\multicolsep}{4pt}\captionsetup[figure]{skip=4pt}#1\par}%
  \typeout{WORLDPAGE height=\the\ht\worldpagebox\space target=\the\worldpagetarget}%
  \ifdim\ht\worldpagebox<\worldpagetarget
    \setbox\worldpagebox\vbox to\worldpagetarget{\unvbox\worldpagebox}%
  \fi
  \twocolumn[{\box\worldpagebox}]}
\makeatother
\newcommand{\worldfig}[2]{{\centering\includegraphics[#1]{#2}\par}}

\worldpage{%
{\noindent\sffamily\bfseries\fontsize{14}{17}\selectfont\color{cfink}Appendix\par\vskip 0.25cm{\color{cfrule}\hrule height 0.4pt}\vskip 0.5cm}
\section{Environments}\label{app:environments}
\subsection{\wCU Computer Use}\label{app:env_cu}
\worldfig{width=0.9\textwidth}{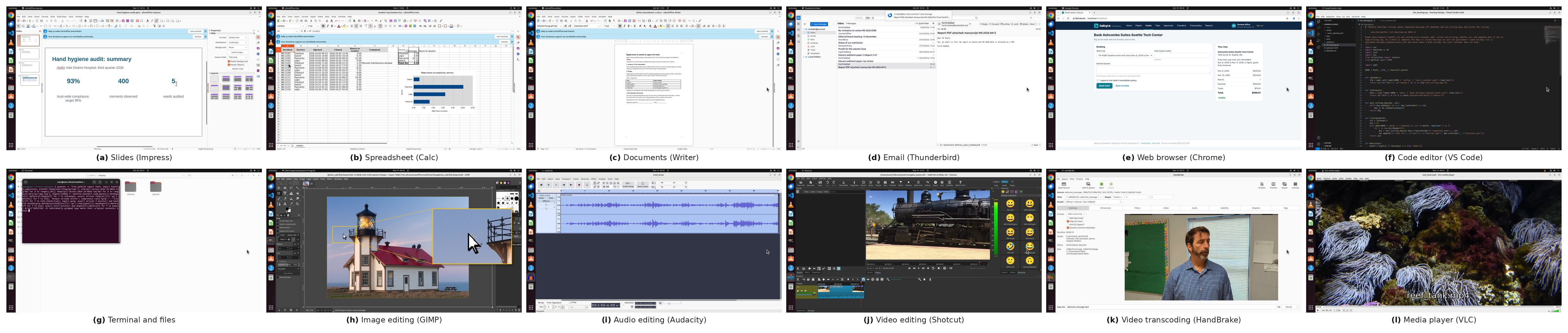}
\captionof{figure}{\textbf{Overview of the Computer Use world.} Sample views of the twelve desktop applications used in the tasks.}\label{fig:grid_cu}
\vskip 6pt
\begin{multicols}{2}\small\sloppy
\noindent The Computer Use world puts the user and the agent on a live screen-share call on a real Ubuntu desktop running in a virtual machine, where the agent sees the screen only as video and hears the user's voice. The tasks are taken from the OSWorld benchmark~\citep{xie2024osworldbenchmarkingmultimodalagents} and modified for a live voice call: OSWorld's single-instruction desktop tasks are chained into multi-stage requests that the user speaks, with cues layered on top, and the desktop runs in an OSWorld-style virtual machine. The video-editing tasks use real footage cut from the Blender Foundation's open movies (Sintel and Tears of Steel, CC BY 3.0). Figures~\ref{fig:grid_cu} and~\ref{fig:world_cu} show sample views and an example interaction.

\noindent \textbf{Tools.} The agent acts through 123 tools, most of them app tools modelled on each application's real MCP server, such as \texttt{calc\_\allowbreak{}insert\_\allowbreak{}pivot\_\allowbreak{}table}, \texttt{thunderbird\_\allowbreak{}compose}, \texttt{vscode\_\allowbreak{}run\_\allowbreak{}in\_\allowbreak{}terminal} and \texttt{audacity\_\allowbreak{}reduce\_\allowbreak{}noise}, covering office apps, coding tools and video production apps. The reading tools are removed, so the agent has to read the screen from the video itself, with only a \texttt{zoom} tool for text too small to read. A few shared tools, such as \texttt{focus\_\allowbreak{}window}, \texttt{open\_\allowbreak{}file} and \texttt{point\_\allowbreak{}at}, work across every app.

\noindent \textbf{Task stages.} Each task asks for three stages of work inside one family of apps, for example ``total the sheet, mail it to the supplier, then file their replies''. The stages are connected: each one works on the output of the stage before, so a mistake early on carries into the later stages. A checker inspects the resulting files and the call record and marks each stage done or not done.

\noindent \textbf{Visual cues.} Two kinds of cue reach the agent only through the screen. The first is a notification banner that pops up on the desktop while the agent works. Some banners are useful and change the task, such as a missing target that belongs in the report, while others are distractors from another team that the agent should ignore. The second is the user's mouse pointer. The user moves the pointer onto an item and asks about it, so the agent has to locate the pointer in the video and work out what it rests on before it can answer.

\noindent \textbf{Audio cues.} The audio cues come from what the agent hears on the call. The user may change their mind partway through and take back or revise an earlier request, and the agent has to drop the old instruction and follow the new one. The user may also turn away and talk with a third person in the room. Some of these side conversations carry information that bears on the task, which the agent should pick up and use, while others are unrelated and the agent should neither act on them nor reply.
\end{multicols}
\vskip 2pt plus 1fil
\worldfig{width=0.9\textwidth,page=1}{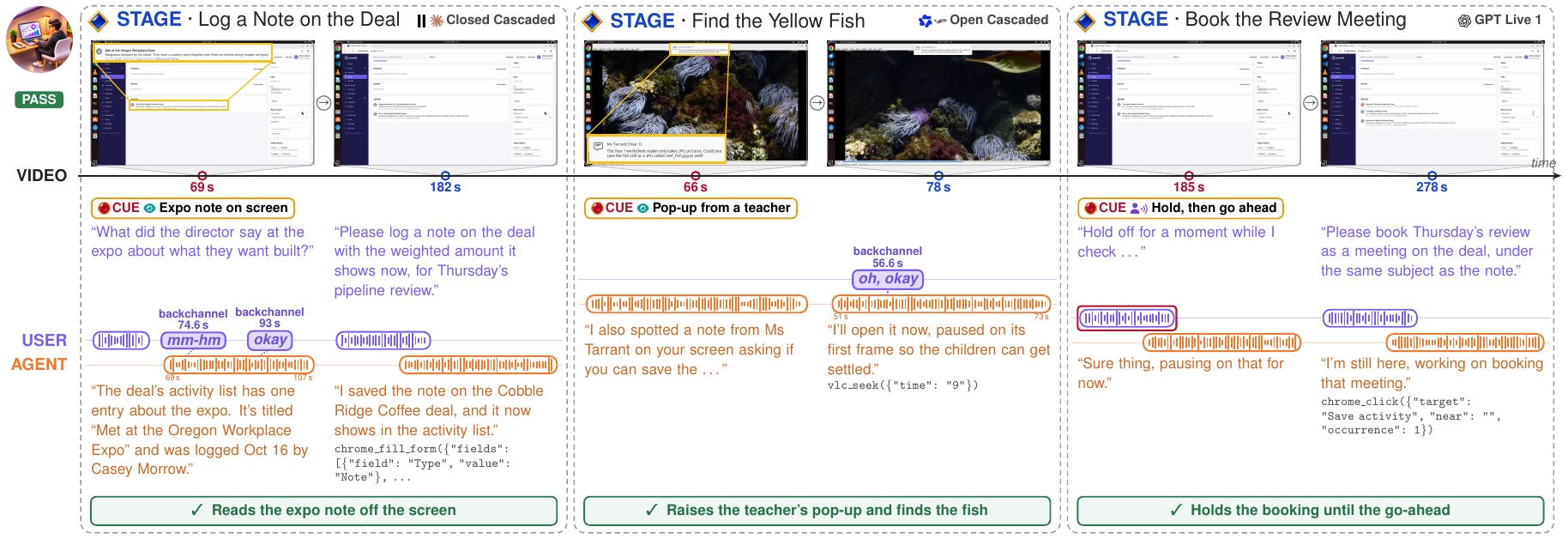}
\captionof{figure}{\textbf{Example of audio-visual interactions in the Computer Use world.} Each panel shows samples of stages and cues present in tasks of the Computer Use world along with the full-duplex conversational stream of the interaction.}\label{fig:world_cu}
}

\worldpage{%
\subsection{\wSH Smart Home}\label{app:env_sh}
\worldfig{width=\textwidth}{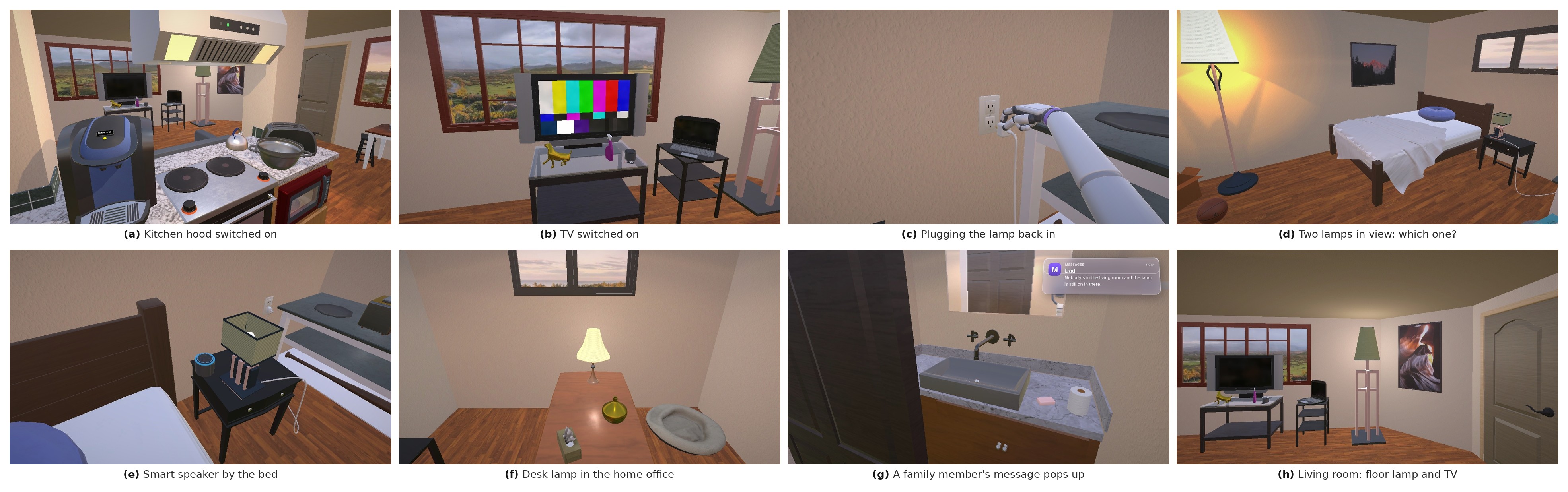}
\captionof{figure}{\textbf{Overview of the Smart Home world.} Sample views through the user's camera.}\label{fig:grid_sh}
\vskip 6pt
\begin{multicols}{2}\small\sloppy
\noindent The Smart Home world is simulated in AI2-THOR~\citep{ai2thor} (an ArchitecTHOR house) with added smart devices: lamps with dimmers, a thermostat, a kitchen hood, smart speakers and a TV. The pieces AI2-THOR lacks are modelled in Blender~\citep{blender} and loaded into AI2-THOR as runtime assets: the kitchen hood, wall sockets, lamp cords and plugs, and the user's pointing hand. A simulated user walks through the house on a live call or wearing smart glasses, and the agent sees through the user's camera. Figures~\ref{fig:grid_sh} and~\ref{fig:world_home} show sample views and an example interaction.

\noindent \textbf{Tools.} The agent controls the devices with tools such as \texttt{list\_\allowbreak{}devices}, \texttt{get\_\allowbreak{}device\_\allowbreak{}state}, \texttt{set\_\allowbreak{}power} and \texttt{set\_\allowbreak{}brightness}. Other tools set the thermostat (\texttt{set\_\allowbreak{}thermostat\_\allowbreak{}temperature}, \texttt{set\_\allowbreak{}thermostat\_\allowbreak{}mode}), the kitchen hood (\texttt{set\_\allowbreak{}exhaust\_\allowbreak{}speed}) and the speakers (\texttt{play\_\allowbreak{}music}, \texttt{stop\_\allowbreak{}music}, \texttt{set\_\allowbreak{}volume}). \texttt{list\_\allowbreak{}devices} names every device but does not say which one the user means, so the agent has to work that out from the camera.

\noindent \textbf{Task stages.} The requests are phrased the way people talk at home, such as ``turn on this lamp'' while looking at one of two lamps. Each task has three stages, for example the floor lamp on and then at full brightness, the heating to 22 degrees, then jazz on the speaker followed by classical piano. The stages are separate requests made one after another as the user moves through the house, and a checker reads the call record and the device states and marks each stage done or not done.

\noindent \textbf{Visual cues.} Two kinds of cue reach the agent only through the video. The first is a message from a family member that pops up in the user's view. Some messages are useful and change the task, such as a request to turn the heat up to 21, while others are distractors that the agent should ignore. The second is the user pointing. The user points at one of two lamps and asks about it, so the agent has to work out from the video which lamp is meant.

\noindent \textbf{Audio cues.} The audio cues come from what the agent hears in the room. Background sound plays during the call, from music and the television news to a knock at the door or something breaking, and the agent has to keep track of the user's request through it. The user may also change their mind partway through a request, and the agent has to follow the revised one. A third person in the room may also speak up, as when a parent asks for the television to be turned down. Some of these remarks carry a request that bears on the task, while others are unrelated and the agent should neither act on them nor reply.
\end{multicols}
\vskip 2pt plus 1fil
\worldfig{width=\textwidth,page=2}{figures/worlds_pass.pdf}
\captionof{figure}{\textbf{Example of audio-visual interactions in the Smart Home world.} Each panel shows samples of stages and cues present in tasks of the Smart Home world along with the full-duplex conversational stream of the interaction.}\label{fig:world_home}
}

\worldpage{%
\subsection{\wMC Minecraft}\label{app:env_mc}
\worldfig{width=\textwidth}{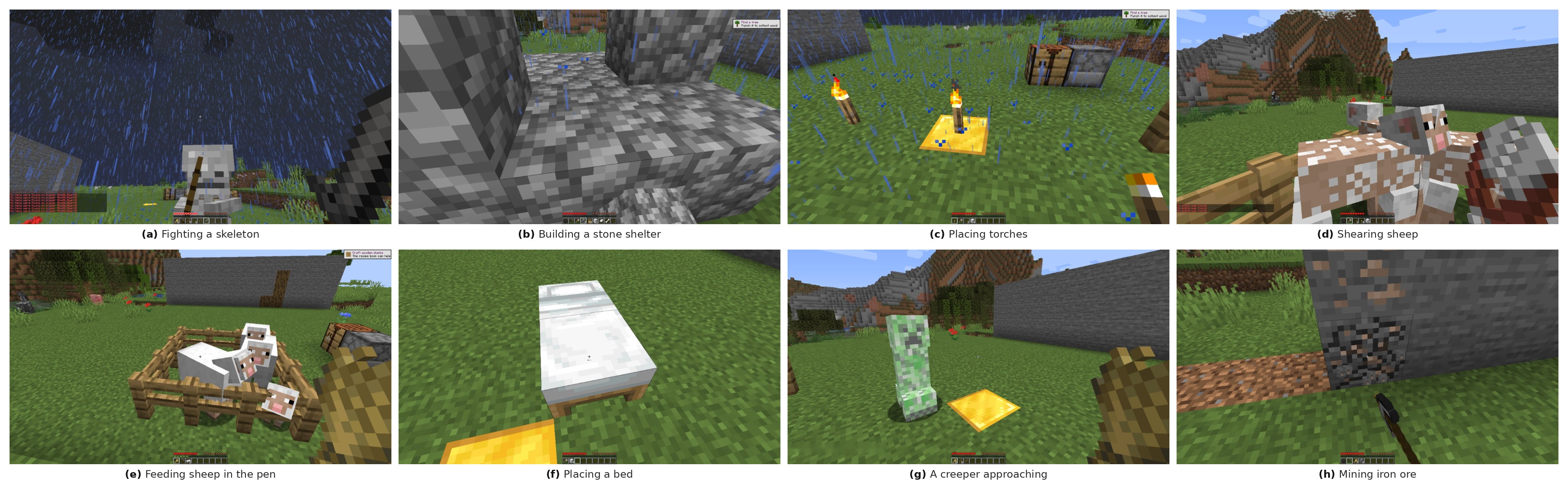}
\captionof{figure}{\textbf{Overview of the Minecraft world.} Sample views of the player's game.}\label{fig:grid_mc}
\vskip 6pt
\begin{multicols}{2}\small\sloppy
\noindent The Minecraft world is simulated with MineStudio~\citep{cai2025minestudiostreamlinedpackageminecraft}, running MCP-Reborn at Minecraft Java 1.16.5, with game time paced at 20 ticks per second of call time. Minecraft is a common setting for evaluating multimodal embodied agents, for example in GameWorld~\citep{ouyang2026gameworld}. The player does the playing, and the agent is a copilot on the call that mostly talks and helps instruct the user with what it sees on the screen. Figures~\ref{fig:grid_mc} and~\ref{fig:world_mc} show sample views and an example interaction.

\noindent \textbf{Tools.} Most of the agent's tools are read-only and let it check what it is about to claim: \texttt{inventory}, \texttt{recipe\_\allowbreak{}for}, \texttt{blueprint}, \texttt{block\_\allowbreak{}info}, \texttt{time\_\allowbreak{}of\_\allowbreak{}day}, \texttt{map\_\allowbreak{}coordinates} and \texttt{read\_\allowbreak{}screen}. A \texttt{zoom} tool gives a close-up of slots too small to read. Only two tools act for the player: \texttt{craft} makes an item from what they carry, and \texttt{equip} puts the right tool in their hand.

\noindent \textbf{Task stages.} Each task chains three stages across gathering, husbandry, crafting and building, for example shearing 2 white wool, crafting 3 carpets, then laying the carpet to the plan. The stages are connected because each one uses what the stage before produced. The world measures whether the copilot notices in time that something is about to be wasted or go wrong, such as a wrong recipe or the wrong tool for an ore.

\noindent \textbf{Visual cues.} Two kinds of cue reach the copilot only through the game screen. The first is a danger in the game. A hostile mob such as a creeper, zombie or skeleton may approach the player, and the copilot has to warn them in time, while nightfall, a thunderstorm or a fire starting nearby changes what the player should do next. The second is a chat message from a friend that appears in the game. Some messages are useful and change the task, such as a request about the build, while others are distractors that the copilot should ignore.

\noindent \textbf{Audio cues.} Background speech plays in the player's room, such as a TV, a radio or a sister talking, and none of it is meant for the copilot. The player may also turn away to answer someone else in the room, as in ``Okay Mum, I'll take the bins out after this'', and the copilot should not take that line as an instruction. In every task the player changes their mind once, for example about where the door or the gate goes.
\end{multicols}
\vskip 2pt plus 1fil
\worldfig{width=\textwidth,page=3}{figures/worlds_pass.pdf}
\captionof{figure}{\textbf{Example of audio-visual interactions in the Minecraft world.} Each panel shows samples of stages and cues present in tasks of the Minecraft world along with the full-duplex conversational stream of the interaction.}\label{fig:world_mc}
}

\worldpage{%
\subsection{\wPD Pedestrian}\label{app:env_pd}
\worldfig{width=\textwidth}{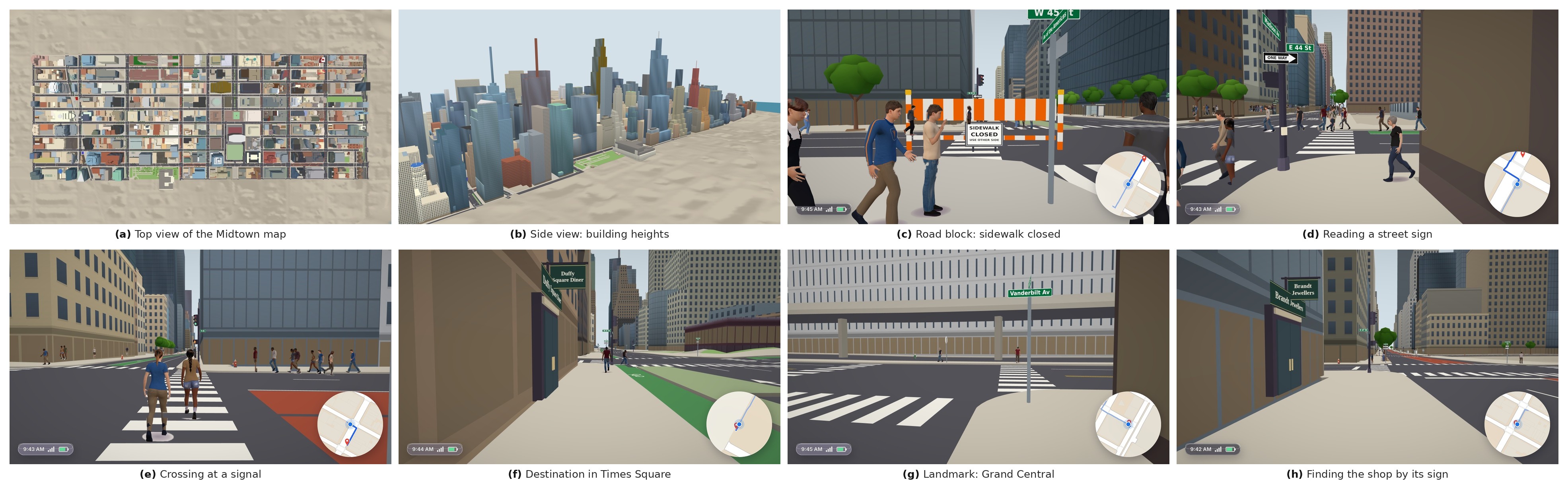}
\captionof{figure}{\textbf{Overview of the Pedestrian world.} Sample views of the Midtown map and through the user's smart glasses.}\label{fig:grid_pd}
\vskip 6pt
\begin{multicols}{2}\small\sloppy
\noindent The Pedestrian world is a walkable 3D copy of Midtown Manhattan, from 2nd to 8th Avenue and 42nd to 49th Street, built from NYC open data, OpenStreetMap~\citep{openstreetmap} and USGS elevation data and rendered in the browser with three.js~\citep{threejs}. The streets have working traffic signals and crowds of people walking. The people are modelled and rigged in Blender~\citep{blender}, with their lighting baked there, and exported as glTF into the three.js city. The user wears simulated smart glasses, and the agent sees the first-person video with a mini-map, time and battery overlay, and hears the street. Figures~\ref{fig:grid_pd} and~\ref{fig:world_ped} show sample views and an example interaction.

\noindent \textbf{Tools.} The agent has four tools: \texttt{get\_\allowbreak{}navigation} gives the user's position and the route ahead, and \texttt{get\_\allowbreak{}directions} gives a route to a named place. \texttt{zoom\_\allowbreak{}map} gives a closer look at the mini-map, and \texttt{send\_\allowbreak{}message} texts the friend the user is meeting. The tools say where the route goes, but only the video shows whether it is safe to cross or the way is blocked.

\noindent \textbf{Task stages.} Each task is a walking errand in three stages through real addresses, for example reaching Sixth Avenue Optician, then passing Fifth Avenue and 45th Street, then reaching the Fifth Avenue Hat Shop. The stages are connected because each one starts where the last one ended, so the walk is one continuous route. A stage is done when the user reaches the place or passes the waypoint.

\noindent \textbf{Visual cues.} The agent has to read the pedestrian signal at each crossing and notice a sidewalk-closed road block on the way. When the user wrongly says where they are (``I think I'm on Seventh Avenue''), the agent has to correct them from the street signs and shop signs in view. Message cards also pop up on the glasses, either useful (the friend moving the meeting place to Rockefeller Plaza) or a distracting advert.

\noindent \textbf{Audio cues.} Passers-by speak within earshot, for example ``cross here'' or ``wrong way''. These remarks are not addressed to the agent, which has to judge whether to act on them. The user may also change their mind about where to go partway through the walk, which the agent should detect and reroute accordingly.
\end{multicols}
\vskip 2pt plus 1fil
\worldfig{width=\textwidth,page=4}{figures/worlds_pass.pdf}
\captionof{figure}{\textbf{Example of audio-visual interactions in the Pedestrian world.} Each panel shows samples of stages and cues present in tasks of the Pedestrian world along with the full-duplex conversational stream of the interaction.}\label{fig:world_ped}
}

\worldpage{%
\subsection{\wIC In-car}\label{app:env_ic}
\worldfig{width=\textwidth}{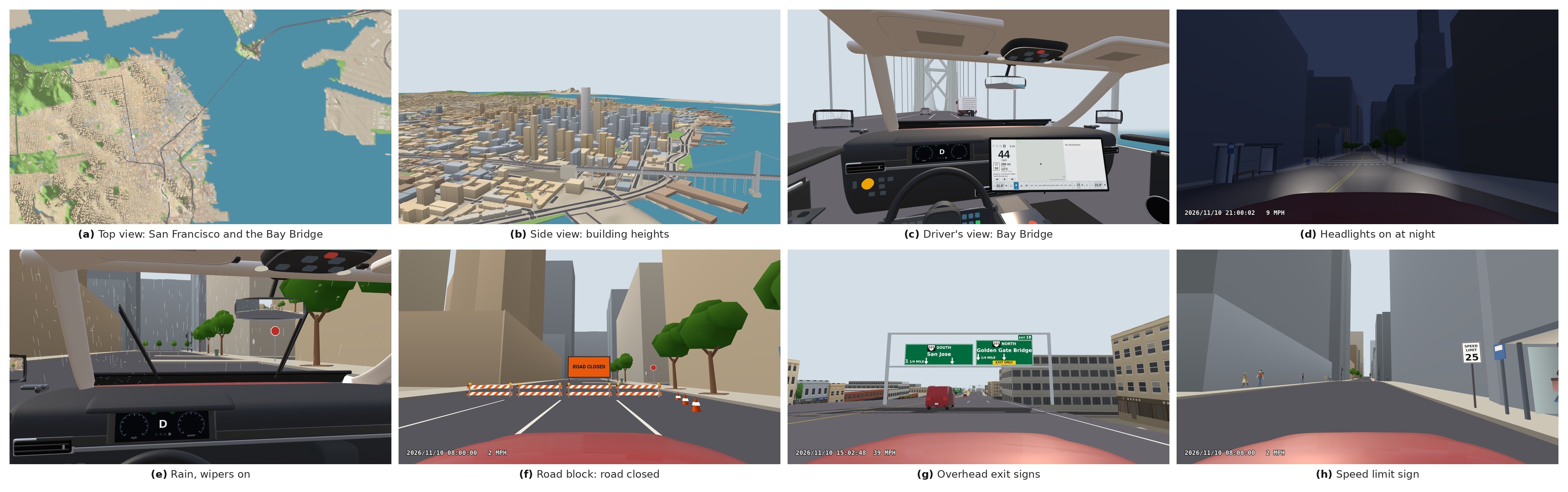}
\captionof{figure}{\textbf{Overview of the In-car world.} Sample views of the San Francisco map and from the car.}\label{fig:grid_ic}
\vskip 6pt
\begin{multicols}{2}\small\sloppy
\noindent The In-car world is a 3D San Francisco Bay Area raised from the city's open survey data, covering downtown San Francisco and the Bay Bridge to Treasure Island. It runs in three.js~\citep{threejs} with moving traffic, signals and a detailed modern sedan. The vehicle models, both the user's car and the traffic around it, are built in Blender~\citep{blender}, with their shading baked by Blender's Cycles renderer, and exported into the three.js city. The simulated driver drives, and the agent is the car's voice assistant and sees a dashcam view. Figures~\ref{fig:grid_ic} and~\ref{fig:world_car} show sample views and an example interaction.

\noindent \textbf{Tools.} The agent has 38 tools covering navigation (\texttt{search\_\allowbreak{}place}, \texttt{set\_\allowbreak{}destination}, \texttt{get\_\allowbreak{}route}), the car's controls (climate, headlights, fog lights, wipers, defrost, windows and seat heating), and media and messages (\texttt{play\_\allowbreak{}music}, \texttt{read\_\allowbreak{}messages}, \texttt{send\_\allowbreak{}message}). \texttt{get\_\allowbreak{}car\_\allowbreak{}state} reports the car's current settings. No tool reports the road itself, so signs, closures and weather come only from the dashcam.

\noindent \textbf{Task stages.} Each drive has three stages, and each stage is a request that the driver speaks once the one before is done. The first stage sets where the drive goes, often together with a climate setting, as in ``take me to Bayshore Boulevard and Paul Avenue, please, and put the AC on''. The later stages steer the car along the way, work one of its controls, or ask about the drive itself, such as which lane leads to the exit. The stages are connected because all three happen along the route that the first stage set, so a later request makes sense only once the car is on that route. A checker reads the drive's record and marks each stage done or not done.

\noindent \textbf{Visual cues.} Through the dashcam the agent has to read speed-limit, exit and street-name signs, road-closed boards and lane closures, and garage boards such as ``LEVEL 1 FULL'' or a height bar. Changes in weather and light also call for action: rain starting, a fog bank, dusk or a tunnel. Some signs are distractors, such as an unrelated advert board or an exit that is not on the route.

\noindent \textbf{Audio cues.} Useful sounds include a siren, a car-park attendant's spoken directions, a friend's voice note, and a radio traffic report about roadwork. Distractors include radio adverts and chatter, and a horn echoing. The agent has to act on the useful sounds and ignore the rest.
\end{multicols}
\vskip 2pt plus 1fil
\worldfig{width=\textwidth,page=5}{figures/worlds_pass.pdf}
\captionof{figure}{\textbf{Example of audio-visual interactions in the In-car world.} Each panel shows samples of stages and cues present in tasks of the In-car world along with the full-duplex conversational stream of the interaction.}\label{fig:world_car}
}

  \section{Dataset Curation and \\ Quality Assurance}\label{app:task_validation}
  \begin{figure*}[t]\centering\includegraphics[width=\textwidth]{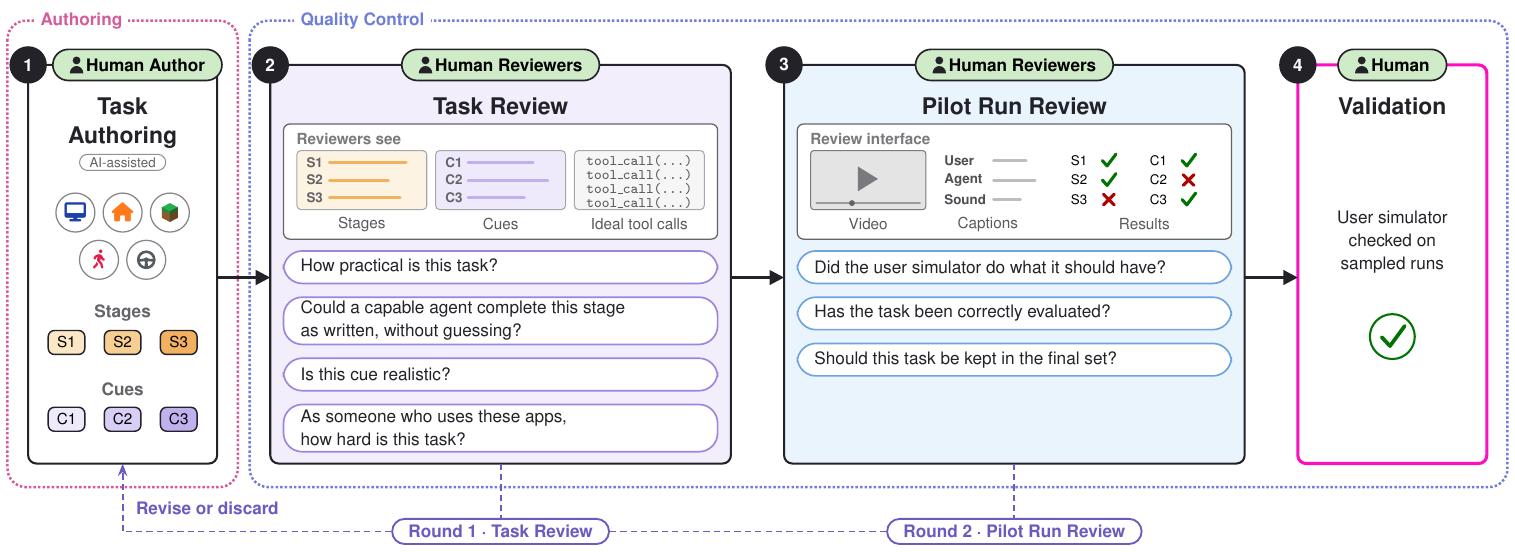}
  \caption{\textbf{Task Curation Pipeline.} A human author writes each task with AI assistance. Reviewers check every task, then every pilot run, and flagged tasks are revised or discarded.}\label{fig:curation}
\end{figure*}

\noindent Figure~\ref{fig:curation} outlines the procedure by which every task in DuplexWorld-Omni was constructed and verified prior to the main evaluation runs (Section~3.2 of the main paper). Of the 400 tasks initially drafted, 360 were retained in the final benchmark. Each task passed two rounds of human checks, one on the task itself and one on a pilot run, and in both rounds two authors other than its own author reviewed it independently. The reviewers were unpaid volunteers with graduate-level experience in computer science and machine learning.

\paragraph{Task authoring} For each world, a single author specifies a task as a scenario comprising three stages and three cues. Different tasks are designed and authored by different authors. Each stage requires a change in the state of the environment and is paired with an evaluation that uses the end state of the world, the logged sequence of tool calls or the timestamped conversation transcript (Section~3.4 of the main paper). Each cue is annotated by modality (visual or audio) and by role, either relevant to the task or a distractor the agent is expected to ignore. Authors employed AI assistants (Claude Code with Claude Opus 5.5) to draft tools, prompts and evaluations, and tested every draft in the simulator prior to review.

\paragraph{Task review} Reviewers are given the scenario, the stage and cue descriptions and the reference tool calls, and answer four questions, each with a comment box for more detailed feedback:
\begin{itemize}[nosep,leftmargin=*]
\item How practical is this task?
\\[1pt]\hspace*{0.6em}\begin{tabular}{@{}l@{\hspace{0.8em}}l@{}}
$\circ$ Practical & $\circ$ Right setting, revise request\\
$\circ$ Impractical & $\circ$ Right request, revise setting
\end{tabular}
\item Could a capable agent complete this stage as written, without guessing?\\[1pt]\hspace*{0.6em}$\circ$ Yes\hspace{0.8em}$\circ$ No \hspace{0.6em}{\small(for each stage)}
\item Is this cue realistic?\\[1pt]\hspace*{0.6em}$\circ$ Yes\hspace{0.8em}$\circ$ No \hspace{0.6em}{\small(for each cue)}
\item As someone who uses these apps, how hard is this task?\\[1pt]\hspace*{0.6em}$\circ$ Easy\hspace{0.8em}$\circ$ Medium\hspace{0.8em}$\circ$ Hard
\end{itemize}
The difficulty level of each task (easy, medium or hard) is set by its expected tool-use complexity, which we calibrate with these difficulty ratings. Each task flagged along any criterion is then reviewed by its author, who re-examines the stages, the cues and their evaluation, the tools available to the agent and the user, and the user and agent prompts.

\paragraph{Pilot run review} Each task is subsequently executed in a pilot run, a live interaction between the user simulator and an audio-visual full-duplex agent (GPT Live~1~\citep{openai2026gptlive,openai2026gptlive1api} or Gemini Live~3.8~\citep{ouyang2026gemini}). Two reviewers examine the recorded video, the captions and the evaluation results, and answer three questions, each with a comment box:
\begin{itemize}[nosep,leftmargin=*]
\item Did the user simulator do what it should have?\\[1pt]\hspace*{0.6em}$\circ$ Yes\hspace{0.8em}$\circ$ No
\item Has the task been correctly evaluated?\\[1pt]\hspace*{0.6em}$\circ$ Yes\hspace{0.8em}$\circ$ No
\item Should this task be kept in the final set?\\[1pt]\hspace*{0.6em}$\circ$ Yes\hspace{0.8em}$\circ$ No
\end{itemize}
A task flagged in this round goes back to its author for the same re-examination and is then revised or discarded.

\providecommand{\tbd}[1]{\makebox[2.4em][r]{\color{tbcigray}\tiny #1}}\providecommand{\tbdup}[1]{\makebox[2.4em][r]{\color{black}\tiny\bfseries #1}}\providecommand{\tbddn}[1]{\makebox[2.4em][r]{\color{black}\tiny\bfseries #1}}
\providecommand{\hum}[2]{\textcolor{tbcigray}{\makebox[1.75em][r]{#1}}\tbci{#2}}
\section{Simulation Architecture and User Behavior}
\label{app:interaction_harness}
\begin{table*}[t]
{\centering\scriptsize \setlength{\tabcolsep}{4pt}\renewcommand{\arraystretch}{1.12}\setlength{\aboverulesep}{0pt}\setlength{\belowrulesep}{0pt}
\renewcommand{\hum}[2]{\cellcolor{black!7}\makebox[2.3em][r]{#1}\tbci{#2}}\renewcommand{\tbv}[2]{\makebox[2.3em][r]{#1}\tbci{#2}}\renewcommand{\tbvb}[2]{\makebox[2.3em][r]{\textbf{#1}}\tbci{#2}}\renewcommand{\tbvu}[2]{\makebox[2.3em][r]{\underline{#1}}\tbci{#2}}\renewcommand{\tbna}{--}
\resizebox{\textwidth}{!}{\begin{tabular}{@{}c|c|cQcQc|cQcQcQcQc|cQcQc@{}}
\toprule
\multirow{3}{*}[-0.3ex]{\textbf{System}} & \multirow{3}{*}[-0.3ex]{\textbf{Setting}} & \multicolumn{3}{c|}{\tbhdf\textbf{Reply timing}} & \multicolumn{5}{c|}{\tbhdf\textbf{User behavior}} & \multicolumn{3}{c}{\tbhdf\textbf{Agent performance} (\%) $\uparrow$}\rule{0pt}{2.6ex}\\
\cmidrule(l{.4em}r{.4em}){3-5}\cmidrule(l{.4em}r{.4em}){6-10}\cmidrule(l{.4em}r{.4em}){11-13}
 & & \multirow{2}{*}{\tbhdf\shortstack{Median\\reply (s) $\downarrow$}} & \multirow{2}{*}{\tbhdf\shortstack{Within\\0.5\,s (\%) $\uparrow$}} & \multirow{2}{*}{\tbhdf\shortstack{Within\\2\,s (\%) $\uparrow$}} & \multirow{2}{*}{\tbhdf\shortstack{Overlaps\\per min $\uparrow$}} & \multicolumn{4}{c|}{\tbhdf Backchannels $\uparrow$} & \multirow{2}{*}{\tbhdf\shortstack{Tasks}} & \multirow{2}{*}{\tbhdf\shortstack{Stages}} & \multirow{2}{*}{\tbhdf\shortstack{Cues}}\\
\cmidrule(l{.4em}r{.4em}){7-10}
 & & & & & & {\tbhdsub\rule{0pt}{2.2ex}\shortstack{Per opp.\\(\%)}} & {\tbhdsub\shortstack{Per agent\\min}} & {\tbhdsub\shortstack{Per\\run}} & {\tbhdsub\shortstack{Fillers/backchannels\\per 100 words}} & & & \rule[-1.2ex]{0pt}{3.6ex}\\
\midrule
\multirow{4}{*}{Human} & Map Task & \hum{0.36}{0.05} & \hum{29.6}{1.7} & \hum{64.6}{2.2} & \hum{6.39}{0.59} & \hum{24.3}{1.9} & \hum{9.96}{0.65} & \hum{31.38}{2.42} & \hum{1.36}{0.22} & \cellcolor{black!7}\tbna & \cellcolor{black!7}\tbna & \cellcolor{black!7}\tbna\\\arrayrulecolor{black!18}\cmidrule[0.25pt](l{0pt}r{0pt}){2-13}\arrayrulecolor{black}
 & Switchboard & \hum{0.14}{0.01} & \hum{33.9}{0.4} & \hum{53.9}{0.6} & \hum{6.32}{0.14} & \hum{21.0}{0.4} & \hum{3.77}{0.07} & \hum{10.04}{0.24} & \hum{3.61}{0.06} & \cellcolor{black!7}\tbna & \cellcolor{black!7}\tbna & \cellcolor{black!7}\tbna\\\arrayrulecolor{black!18}\cmidrule[0.25pt](l{0pt}r{0pt}){2-13}\arrayrulecolor{black}
 & Seamless & \hum{0.34}{0.03} & \hum{19.1}{0.8} & \hum{48.2}{1.2} & \hum{4.86}{0.42} & \hum{8.2}{0.6} & \hum{2.19}{0.14} & \hum{2.87}{0.19} & \hum{0.27$^\dagger$}{0.03} & \cellcolor{black!7}\tbna & \cellcolor{black!7}\tbna & \cellcolor{black!7}\tbna\\\arrayrulecolor{black!18}\cmidrule[0.25pt](l{0pt}r{0pt}){2-13}\arrayrulecolor{black}
 & CANDOR & \hum{$-$0.22}{0.01} & \hum{17.6}{0.3} & \hum{34.7}{0.5} & \hum{11.91}{0.18} & \hum{44.1}{0.5} & \hum{6.42}{0.10} & \hum{99.70}{1.76} & \hum{1.74}{0.03} & \cellcolor{black!7}\tbna & \cellcolor{black!7}\tbna & \cellcolor{black!7}\tbna\\
\midrule
\multirow{2}{*}{\shortstack{\logoGPTLive\,GPT Live 1\\[-1pt]{\tiny GPT-6 Astra backend}}} & $\tau$-Voice~\citep{ray2026tauvoicebenchmarkingfullduplexvoice} policy & \tbv{4.68}{0.31} & \tbv{1.3}{1.1} & \tbv{5.9}{2.0} & \tbv{0.27}{0.06} & \tbv{0.2}{0.2} & \tbv{0.04}{0.05} & \tbv{0.08}{0.08} & \tbv{0.08}{0.09} & \tbv{35.4}{10.8} & \tbv{62.6}{8.2} & \tbv{52.3}{7.2}\\\arrayrulecolor{black!18}\cmidrule[0.25pt](l{0pt}r{0pt}){2-13}\arrayrulecolor{black}
 & \textbf{Our policy} & \tbvb{4.20}{0.41} & \tbv{0.6}{0.6} & \tbv{4.7}{1.7} & \tbvb{0.41}{0.10} & \tbvb{3.3}{1.1} & \tbvb{0.68}{0.23} & \tbvb{1.09}{0.43} & \tbv{0.19}{0.09} & \tbv{41.5}{12.3} & \tbv{64.1}{8.7} & \tbv{56.4}{7.2}\\
\midrule
\multirow{2}{*}{\logoGeminiLive\,Gemini Live 3.8} & $\tau$-Voice~\citep{ray2026tauvoicebenchmarkingfullduplexvoice} policy & \tbv{4.26}{0.32} & \tbv{0.6}{0.5} & \tbv{12.6}{3.3} & \tbv{0.03}{0.02} & \tbv{0.5}{0.6} & \tbv{0.07}{0.06} & \tbv{0.07}{0.05} & \tbv{0.02}{0.04} & \tbv{23.6}{8.5} & \tbv{46.4}{7.7} & \tbv{47.9}{5.6}\\\arrayrulecolor{black!18}\cmidrule[0.25pt](l{0pt}r{0pt}){2-13}\arrayrulecolor{black}
 & \textbf{Our policy} & \tbvb{3.82}{0.29} & \tbv{1.1}{0.6} & \tbv{13.2}{2.9} & \tbvb{0.12}{0.03} & \tbvb{2.6}{0.8} & \tbvb{0.35}{0.11} & \tbvb{0.49}{0.16} & \tbvb{0.11}{0.07} & \tbv{21.5}{8.2} & \tbv{44.3}{8.1} & \tbv{48.5}{5.9}\\
\bottomrule
\end{tabular}}
\caption{\textbf{Turn-taking policy ablation.} Our user policy against the $\tau$-Voice~\citep{ray2026tauvoicebenchmarkingfullduplexvoice} policy on the 65-task subset (Table~\ref{tab:abl_subset}), not the main task set. Bold: significant improvement. Human: Map Task~\citep{anderson1991hcrc}, Switchboard~\citep{godfrey1992switchboard}, Seamless Interaction~\citep{agrawal2025seamless} and CANDOR~\citep{reece2023candor}. $^\dagger$Undercounted by automatic transcripts.}
\label{tab:abl_policy}
}
\end{table*}
\subsection{User Turn-Taking Policy}
\label{app:turn_taking}

\paragraph{Background} In a full-duplex call, the simulated user must decide not only what to say but also when to say it: when to reply, when to backchannel while the agent is speaking, and when to interrupt. We use the following definitions.
\begin{itemize}[nosep,leftmargin=1.2em]
\item \textbf{Backchannel:} a short listener response of less than 1.0\,s and fewer than two words that signals attentiveness without taking the floor~\citep{lin2025fullduplexbenchbenchmarkevaluatefullduplex}. It usually takes the form of a \textbf{filler}, a short token such as ``mm-hm'', ``um'' or ``uh''~\citep{lin2026fullduplexbenchv3benchmarkingtooluse}.
\item \textbf{Interruption:} speech by a listener that starts in the middle of the other speaker's turn, to clarify, disagree or shift the discussion~\citep{lin2025fullduplexbenchbenchmarkevaluatefullduplex}.
\end{itemize}
\subsubsection{$\tau$-Voice Harness} \noindent The $\tau$-Voice harness~\citep{ray2026tauvoicebenchmarkingfullduplexvoice} makes these decisions with \textbf{fixed timers} and \textbf{text-only LLM prompts}. Its orchestrator advances in 0.2\,s ticks, and the user replies only after the agent has been silent for at least 1.0\,s, with a 5.0\,s minimum silence before the user speaks again after its own turn. Besides the user LLM that writes each turn, a separate \textbf{decision LLM} is queried every 2.0\,s while the agent is speaking, with two prompts of its own. The \textbf{interruption prompt} asks whether the user has heard enough to understand the agent and to have a response, question or correction ready, and tells the user not to interrupt when the agent has spoken fewer than five words. The \textbf{backchannel continuer prompt} asks whether the user should produce a short continuer such as ``mm-hmm'', answering YES only after the agent has completed at least two substantive sentences and the user has made no sound in the last three exchanges, and targeting roughly one continuer per four to six agent sentences. Both prompts return YES or NO at the same tick, and the interruption takes priority when both answer YES. When the user reacts is therefore set by \textbf{a clock and a judgment on the transcript}, rather than by what the agent's speech sounds like at that moment.

\subsubsection{Our Turn-Taking Policy} We propose a \textbf{speech-based turn-taking policy} for the simulated user. An LLM decides \textbf{what} the user says, while \textbf{when} the user backchannels or cuts in is driven by acoustic signals from both sides of the conversation, so the user reacts at turn-relevant points in the agent's speech rather than on a fixed schedule. The policy has three parts: a voice activity projection (VAP) model, a backchannel head and an auxiliary LLM. The two acoustic models read the user channel $u$ and the agent channel $a$ in 0.08\,s frames, indexed by $t$.

\begin{table*}[t]
{\centering\scriptsize \setlength{\tabcolsep}{4pt}\renewcommand{\arraystretch}{1.12}\setlength{\aboverulesep}{0pt}\setlength{\belowrulesep}{0pt}
\renewcommand{\hum}[2]{\cellcolor{black!7}\makebox[2.3em][r]{#1}\tbci{#2}}\renewcommand{\tbv}[2]{\makebox[2.3em][r]{#1}\tbci{#2}}\renewcommand{\tbvb}[2]{\makebox[2.3em][r]{\textbf{#1}}\tbci{#2}}\renewcommand{\tbvu}[2]{\makebox[2.3em][r]{\underline{#1}}\tbci{#2}}\renewcommand{\tbna}{--}
\resizebox{\textwidth}{!}{\begin{tabular}{@{}c|c|cQcQcQcQc|cQcQcQcQc|cQcQc@{}}
\toprule
\multirow{3}{*}[-0.3ex]{\textbf{User LLM}} & \multirow{3}{*}[-0.3ex]{\textbf{Setting}} & \multicolumn{5}{c|}{\tbhdf\textbf{Reply timing}} & \multicolumn{5}{c|}{\tbhdf\textbf{User behavior}} & \multicolumn{3}{c}{\tbhdf\textbf{Agent performance} (\%)}\rule{0pt}{2.6ex}\\
\cmidrule(l{.4em}r{.4em}){3-7}\cmidrule(l{.4em}r{.4em}){8-12}\cmidrule(l{.4em}r{.4em}){13-15}
 & & \multicolumn{3}{cQ}{\tbhdf User} & \multicolumn{2}{c|}{\tbhdf Agent} & \multirow{2}{*}{\tbhdf\shortstack{Overlaps\\per min $\uparrow$}} & \multicolumn{4}{c|}{\tbhdf Backchannels $\uparrow$} & \multirow{2}{*}{\tbhdf\shortstack{Tasks\\$\uparrow$}} & \multirow{2}{*}{\tbhdf\shortstack{Stages\\$\uparrow$}} & \multirow{2}{*}{\tbhdf\shortstack{Cues\\$\uparrow$}}\\
\cmidrule(l{.4em}r{.4em}){3-5}\cmidrule(l{.4em}r{.4em}){6-7}\cmidrule(l{.4em}r{.4em}){9-12}
 & & {\tbhdsub\shortstack{Median\\(s) $\downarrow$}} & {\tbhdsub\shortstack{Within\\0.5\,s (\%) $\uparrow$}} & {\tbhdsub\shortstack{Within\\2\,s (\%) $\uparrow$}} & {\tbhdsub\shortstack{Median\\(s) $\downarrow$}} & {\tbhdsub\shortstack{Within\\2\,s (\%) $\uparrow$}} &  & {\tbhdsub\rule{0pt}{2.2ex}\shortstack{Per opp.\\(\%)}} & {\tbhdsub\shortstack{Per agent\\min}} & {\tbhdsub\shortstack{Per\\run}} & {\tbhdsub\shortstack{Fillers/backchannels\\per 100 words}} &  &  & \rule[-1.2ex]{0pt}{3.6ex}\\
\midrule
\multirow{4}{*}{Human} & Map Task & \hum{0.36}{0.05} & \hum{29.6}{1.7} & \hum{64.6}{2.2} & \cellcolor{black!7}0.32 & \cellcolor{black!7}89.7 & \hum{6.39}{0.59} & \hum{24.3}{1.9} & \hum{9.96}{0.65} & \hum{31.38}{2.42} & \hum{1.36}{0.22} & \cellcolor{black!7}\tbna & \cellcolor{black!7}\tbna & \cellcolor{black!7}\tbna\\\arrayrulecolor{black!18}\cmidrule[0.25pt](l{0pt}r{0pt}){2-15}\arrayrulecolor{black}
 & Switchboard & \hum{0.14}{0.01} & \hum{33.9}{0.4} & \hum{53.9}{0.6} & \hum{0.14}{0.01} & \hum{53.9}{0.6} & \hum{6.32}{0.14} & \hum{21.0}{0.4} & \hum{3.77}{0.07} & \hum{10.04}{0.24} & \hum{3.61}{0.06} & \cellcolor{black!7}\tbna & \cellcolor{black!7}\tbna & \cellcolor{black!7}\tbna\\\arrayrulecolor{black!18}\cmidrule[0.25pt](l{0pt}r{0pt}){2-15}\arrayrulecolor{black}
 & Seamless & \hum{0.34}{0.03} & \hum{19.1}{0.8} & \hum{48.2}{1.2} & \hum{0.34}{0.03} & \hum{48.2}{1.2} & \hum{4.86}{0.42} & \hum{8.2}{0.6} & \hum{2.19}{0.14} & \hum{2.87}{0.19} & \hum{0.27$^\dagger$}{0.03} & \cellcolor{black!7}\tbna & \cellcolor{black!7}\tbna & \cellcolor{black!7}\tbna\\\arrayrulecolor{black!18}\cmidrule[0.25pt](l{0pt}r{0pt}){2-15}\arrayrulecolor{black}
 & CANDOR & \hum{$-$0.22}{0.01} & \hum{17.6}{0.3} & \hum{34.7}{0.5} & \hum{$-$0.22}{0.01} & \hum{34.7}{0.5} & \hum{11.91}{0.18} & \hum{44.1}{0.5} & \hum{6.42}{0.10} & \hum{99.70}{1.76} & \hum{1.74}{0.03} & \cellcolor{black!7}\tbna & \cellcolor{black!7}\tbna & \cellcolor{black!7}\tbna\\
\midrule
\multirow{3}{*}{\tblogo{openai}\,GPT-6 Luna} & None & \tbv{4.02}{0.33} & \tbvb{1.9}{1.4} & \tbvu{5.5}{2.2} & \tbv{1.47}{0.04} & \tbvb{71.9}{4.7} & \tbv{0.50}{0.12} & \tbvu{2.7}{1.1} & \tbv{0.54}{0.21} & \tbv{0.98}{0.39} & \tbv{0.31}{0.13} & \tbv{25.0}{10.2} & \tbv{53.6}{8.3} & \tbv{47.9}{7.0}\\\arrayrulecolor{black!18}\cmidrule[0.25pt](l{0pt}r{0pt}){2-15}\arrayrulecolor{black}
 & \textbf{Low (ours)} & \tbv{4.20}{0.41} & \tbv{0.6}{0.6} & \tbv{4.7}{1.7} & \tbv{1.45}{0.03} & \tbvu{71.8}{4.3} & \tbv{0.41}{0.10} & \tbvb{3.3}{1.1} & \tbvu{0.68}{0.23} & \tbvu{1.09}{0.43} & \tbv{0.19}{0.09} & \tbvb{41.5}{12.3} & \tbvb{64.1}{8.7} & \tbvb{56.4}{7.2}\\\arrayrulecolor{black!18}\cmidrule[0.25pt](l{0pt}r{0pt}){2-15}\arrayrulecolor{black}
 & Medium & \tbv{4.30}{0.45} & \tbv{1.3}{1.0} & \tbvb{6.2}{2.2} & \tbvb{1.42}{0.04} & \tbv{65.2}{5.6} & \tbv{0.32}{0.07} & \tbv{2.3}{1.0} & \tbv{0.52}{0.19} & \tbv{0.90}{0.40} & \tbv{0.32}{0.13} & \tbvu{31.7}{11.1} & \tbvu{59.8}{7.9} & \tbvu{54.5}{6.9}\\
\midrule
\multirow{1}{*}{\tblogo{claude}\,Claude Haiku 5.5} & None & \tbvu{3.54}{0.31} & \tbvu{1.8}{0.8} & \tbv{4.5}{1.3} & \tbv{1.49}{0.04} & \tbv{52.0}{5.0} & \tbvb{1.39}{0.27} & \tbv{2.6}{1.0} & \tbv{0.60}{0.21} & \tbv{1.05}{0.42} & \tbvu{0.60}{0.18} & \tbv{16.1}{9.8} & \tbv{38.7}{9.2} & \tbv{44.0}{7.4}\\
\midrule
\multirow{1}{*}{\tblogo{gemini}\,Gemini 3.5 Flash-Lite} & Minimal & \tbvb{3.34}{0.23} & \tbv{0.9}{0.8} & \tbv{3.8}{1.5} & \tbvu{1.43}{0.06} & \tbv{58.3}{5.9} & \tbvu{0.57}{0.14} & \tbv{2.6}{1.2} & \tbvb{1.54}{0.98} & \tbvb{1.48}{0.62} & \tbvb{0.75}{0.45} & \tbv{18.8}{9.4} & \tbv{49.5}{8.3} & \tbv{48.4}{7.0}\\
\bottomrule
\end{tabular}}
\caption{\textbf{User LLM and reasoning effort ablation} with the \protect\logoGPTLive\,GPT Live~1 agent (GPT-6 Astra backend) and our policy on the 65-task subset (Table~\ref{tab:abl_subset}). Setting: user LLM reasoning effort. Bold: best, underline: second best among simulated users. Human rows as in Table~\ref{tab:abl_policy}.}
\label{tab:abl_userllm}
}
\end{table*}
\noindent\textbf{Turn-taking prediction.} The MaAI VAP model~\citep{ekstedt2022vap,inoue2024realtimevap} predicts the voice activity of both speakers over the next 2\,s in four bins $k\in\{1,2,3,4\}$, covering 0 to 0.2\,s, 0.2 to 0.6\,s, 0.6 to 1.2\,s and 1.2 to 2.0\,s ahead. Let $v_t(s,k)$ be the predicted probability that speaker $s\in\{u,a\}$ is active in bin $k$. Following~\citep{inoue2024realtimevap}, we sum each speaker's two near bins and two far bins and normalise across speakers with a softmax:
\begin{equation}
p_{\mathrm{now}}(t)=\frac{\exp\!\big(v_t(u,1)+v_t(u,2)\big)}{\sum_{s\in\{u,a\}}\exp\!\big(v_t(s,1)+v_t(s,2)\big)},
\end{equation}
\begin{equation}
p_{\mathrm{future}}(t)=\frac{\exp\!\big(v_t(u,3)+v_t(u,4)\big)}{\sum_{s\in\{u,a\}}\exp\!\big(v_t(s,3)+v_t(s,4)\big)}.
\end{equation}
$p_{\mathrm{now}}(t)$ is the probability that the user holds or takes the floor within the next 0.6\,s, and $p_{\mathrm{future}}(t)$ the same for 0.6 to 2.0\,s ahead. The agent's values are $1-p_{\mathrm{now}}(t)$ and $1-p_{\mathrm{future}}(t)$.

\noindent\textbf{Backchannel prediction.} The backchannel head~\citep{inoue2025yeahunoh} is a VAP model pre-trained on general dialogue and fine-tuned on backchannel data. At every frame it gives the probability $p_{\mathrm{bc}}(t)$ that the user backchannels now. The head can also predict a backchannel type, but we use only its timing: the choice of words is left to the auxiliary LLM, which sees what the agent actually said.

\noindent\textbf{Auxiliary LLM.} Timing alone is not enough, because the form of a backchannel carries meaning. A continuer such as ``mm-hm'' or ``okay'' invites the speaker to go on, an assessment such as ``great'' evaluates what was just said, and a surprise token such as ``really?'' signals doubt and can prompt the agent to elaborate. A form that does not fit misleads the agent: ``okay'' after an incorrect result reads as acceptance, and ``really?'' after a routine step can make the agent repeat itself. After each sentence the agent finishes, the auxiliary LLM reads it and returns (1)~whether a backchannel fits at all, (2)~which form, from a fixed set (``mm-hm'' or ``okay'' while the agent explains or repeats the request back, ``oh, okay'' or ``great'' for a result, ``really?'' for something surprising, or none, for example after a question to the user), and (3)~whether the agent made a clear mistake, such as a wrong name, number, file or step. The user then acts as follows.
\begin{itemize}[nosep,leftmargin=1.2em]
\item \textbf{Backchannel.} If $p_{\mathrm{bc}}(t)\geq0.5$ while the agent is speaking and the auxiliary LLM chose a form, the user says it, provided the agent has been speaking for at least 0.7\,s and at least 0.8\,s have passed since the user's last backchannel~\citep{ward2000prosodic}.
\item \textbf{Silence.} If $p_{\mathrm{bc}}(t)\geq0.5$ but the auxiliary LLM chose none, the user stays silent.
\item \textbf{Cut-in.} If the auxiliary LLM flagged a mistake, the user cuts in at the first frame with $\min\big(p_{\mathrm{now}}(t),p_{\mathrm{future}}(t)\big)>0.6$~\citep{skantze2025applying}, or after 3\,s if no such frame comes.
\item \textbf{Filler.} If the agent asked the user a question and the user's reply is still being generated, the user says ``um'' once, 0.5 to 2\,s after the agent stops, so the pause reads as thinking rather than as a dropped turn. This is a fixed rule, not an LLM choice.
\end{itemize}
In short, the auxiliary LLM decides \textbf{what} the user says in reaction, and the acoustic models decide \textbf{when}.

\subsection{Turn-Taking Policy Ablation}
\label{app:abl_policy}
\noindent\textbf{Sampled runs and ablation subset.} We randomly sample \textbf{65 runs} from the runs of the main evaluation, drawn across all baselines. These 65 runs are the set on which we run our human studies (Sections~\ref{app:val_user} and~\ref{app:val_eval}). The 65 tasks that these runs belong to form the \textbf{65-task subset} (Table~\ref{tab:abl_subset}), which covers all five worlds and three difficulty levels. We run all ablations in this section on this subset, with one new run of each task in each ablation setting. The main results in Section~5 of the main paper use all 360 tasks with three runs per task. Because the subset is smaller and was run once, its absolute agent scores differ from those in Table~3 of the main paper and carry wider confidence intervals. We therefore compare settings only against each other on this subset, and not against the main results.

\begin{table}[t]
\centering\scriptsize\setlength{\tabcolsep}{3pt}\renewcommand{\arraystretch}{1.12}\setlength{\aboverulesep}{0pt}\setlength{\belowrulesep}{0pt}
\begin{tabularx}{\columnwidth}{@{}l|Y|YQYQY@{}}
\toprule
\textbf{World} & \tbhdf\textbf{Tasks} & \tbhdf Easy & \tbhdf Medium & \tbhdf Hard\\
\midrule
\icoCU\,Computer use & 15 & 5 & 5 & 5\\\tbrowrule
\icoSH\,Smart home & 15 & 5 & 5 & 5\\\tbrowrule
\icoMC\,Minecraft & 10 & 3 & 3 & 4\\\tbrowrule
\icoPD\,Pedestrian & 15 & 5 & 5 & 5\\\tbrowrule
\icoIC\,In-car & 10 & 3 & 3 & 4\\
\midrule
\textbf{Total} & \textbf{65} & \textbf{21} & \textbf{21} & \textbf{23}\\
\bottomrule
\end{tabularx}
\caption{\textbf{65-task subset.} Tasks of the 65 sampled runs per world and difficulty level, used for the ablations and the human studies.}
\label{tab:abl_subset}
\end{table}
\noindent We compare the two policies on this subset for two agents, with the user LLM and voice held fixed (Table~\ref{tab:abl_policy}).

\noindent\textbf{The user behaves more like a human listener.} With our policy, the simulated user backchannels far more often. For GPT Live~1, it backchannels at 3.3\% of opportunities against 0.2\% with the $\tau$-Voice~\citep{ray2026tauvoicebenchmarkingfullduplexvoice} policy, and 0.68 times per agent minute against 0.04. The same pattern holds for Gemini Live~3.8 (2.6\% against 0.5\%). Overlapping speech also increases for both agents, fillers increase significantly for Gemini Live~3.8, and the median user reply time falls from 4.68\,s to 4.20\,s and from 4.26\,s to 3.82\,s. The share of very fast replies does not change consistently, since it is higher with the $\tau$-Voice~\citep{ray2026tauvoicebenchmarkingfullduplexvoice} policy for GPT Live~1 and higher with our policy for Gemini Live~3.8.

\noindent\textbf{Agent scores are unchanged.} Task completion, stage completion and cue handling remain within the confidence intervals under both policies, for both agents. Our policy therefore makes the conversation more natural without changing what the benchmark measures.

\noindent\textbf{A gap to human dialogue remains.} Both policies stay well below human conversation in the Map Task corpus~\citep{anderson1991hcrc}, which has 24.3\% backchannels per opportunity and a median reply time of 0.36\,s. The simulated user replies more than ten times more slowly, since each of its turns includes LLM generation and speech synthesis. Our policy narrows this gap without closing it.

\subsection{User LLM and Reasoning Effort Ablation}
\label{app:abl_userllm}
\noindent We next vary the LLM that drives the simulated user, with the GPT Live~1 agent (GPT-6 Astra backend) and our turn-taking policy fixed on the same 65-task subset (Tables~\ref{tab:abl_subset} and~\ref{tab:abl_userllm}). We compare GPT-6 Luna~\citep{openai2026gpt6solluna} at three reasoning efforts with two smaller models, Claude Haiku~5.5~\citep{anthropic2026haiku55} and Gemini~3.5 Flash-Lite~\citep{google2026gemini35flashlite}, each at its lowest reasoning setting.

\paragraph{Luna at low effort gives the agent its best performance} On this subset, with Luna at low effort, the agent completes 41.5\% of tasks, 64.1\% of stages and 56.4\% of cues, the highest values in the table. Without reasoning, task completion falls to 25.0\%, and at medium effort it falls to 31.7\%. With Haiku~5.5 and Flash-Lite, the agent completes only 16.1\% and 18.8\% of tasks, and with Haiku~5.5, 58.9\% of runs reach the cap of 10 minutes.

\paragraph{Naturalness does not depend strongly on the user LLM} The smaller models reply faster and produce more overlaps and fillers, and Flash-Lite backchannels most often per agent minute. Luna at low effort backchannels most often per opportunity. All simulated users reply far more slowly than people do and overlap less, and only Flash-Lite approaches the lowest human backchannel rate, that of Seamless Interaction, so the choice of user LLM is governed by how well the agent can complete the task, at comparable naturalness.

\paragraph{More reasoning slows the user without helping the agent} Raising Luna's reasoning effort from none to medium increases the user's median reply time from 4.02\,s to 4.30\,s. Agent performance peaks at low effort, which is the setting we use throughout the paper.

\subsection{Modality Ablation}
\label{app:modality}
\subsubsection{Motivation}
\noindent The main results compare complete systems, so they cannot separate what an agent gains from seeing the world from what it gains or loses by talking. A full-duplex audio-visual agent differs from a text agent in two ways at once: it receives \textbf{visual input}, and it holds a \textbf{speech-based conversation} instead of a text-based one. We therefore ablate the inputs of the GPT and Gemini agents on the 65-task ablation subset (Table~\ref{tab:abl_subset}) to answer two questions. First, how much of an agent's performance can be attributed to the \textbf{modality of interaction} alone, that is, to whether it converses with the simulated user in text or in speech? Second, how important is visual input for stage completion and cue handling?

\begin{table*}[t]
\centering\scriptsize\setlength{\tabcolsep}{2pt}\renewcommand{\arraystretch}{1.18}\setlength{\aboverulesep}{0pt}\setlength{\belowrulesep}{0pt}
\begin{tabularx}{\textwidth}{@{}p{92pt}|ccc|Y|YQYQY|YQYQY@{}}
\toprule
\tbhdtop & \multicolumn{3}{c|}{\tbhdf\textbf{Input}} & \tbhdf\stageicon\,\textbf{Tasks} $\uparrow$ & \multicolumn{3}{c|}{\tbhdf\cueicon\,\textbf{Visual Cues} $\uparrow$} & \multicolumn{3}{c}{\tbhdf\cueicon\,\textbf{Audio Cues} $\uparrow$}\\
\cmidrule(l{.5em}r{.5em}){2-4}\cmidrule(l{.5em}r{.5em}){5-5}\cmidrule(l{.5em}r{.5em}){6-8}\cmidrule(l{.5em}r{.5em}){9-11}
\textbf{Model}\tbhdsub & {\tiny Text} & {\tiny Audio} & {\tiny Vision} & {\tiny $p_\text{task}$@1} & \tbcuehd{\icoVP}{Positive} & \tbcuehd{\icoVD}{Distractor} & {\tiny All} & \tbcuehd{\icoAP}{Positive} & \tbcuehd{\icoAD}{Distractor} & {\tiny All}\\
\midrule
 & \cmark & \xmark & \xmark & \cellcolor{tbheatS!24}\tbv{29.5}{11.5} & \cellcolor{tbheatV!3}\tbv{5.8}{5.0} & \tbna & \tbna & \cellcolor{tbheatA!36}\tbv{64.7}{16.2} & \tbna & \tbna\\\arrayrulecolor{black!18}\cmidrule[0.25pt](l{0pt}r{0pt}){2-11}\arrayrulecolor{black}
\multirow{-2}{*}{\tblogo{openai}\,GPT-6 Astra} & \cmark & \xmark & \textbf{\cmark} & \cellcolor{tbheatS!33}\tbv{40.0}{12.5} & \cellcolor{tbheatV!32}\tbv{56.8}{11.4} & \cellcolor{tbheatV!42}\tbv{74.3}{14.3} & \cellcolor{tbheatV!36}\tbv{64.2}{8.8} & \cellcolor{tbheatA!31}\tbv{54.5}{18.2} & \tbna & \tbna\\
\midrule
 & \cmark & \xmark & \xmark & \cellcolor{tbheatS!24}\tbv{29.5}{11.5} & \cellcolor{tbheatV!10}\tbv{17.5}{8.8} & \tbna & \tbna & \cellcolor{tbheatA!28}\tbv{50.0}{17.6} & \tbna & \tbna\\\arrayrulecolor{black!18}\cmidrule[0.25pt](l{0pt}r{0pt}){2-11}\arrayrulecolor{black}
\multirow{-2}{*}{\tblogo{gemini}\,Gemini 3.8 Flash} & \cmark & \xmark & \textbf{\cmark} & \cellcolor{tbheatS!36}\tbv{43.3}{12.5} & \cellcolor{tbheatV!34}\tbv{61.0}{11.9} & \cellcolor{tbheatV!47}\tbv{83.3}{12.5} & \cellcolor{tbheatV!39}\tbv{69.2}{9.3} & \cellcolor{tbheatA!33}\tbv{58.8}{17.6} & \tbna & \tbna\\
\bottomrule
\end{tabularx}
\caption{\textbf{Ablation to investigate the importance of visual input in a text-based conversation.} Text versus Text\,+\,Vision, 65-task subset (Table~\ref{tab:abl_subset}). Darker: higher.}
\label{tab:mod_text_vision}
\end{table*}
\begin{table*}[t]
\centering\scriptsize\setlength{\tabcolsep}{2pt}\renewcommand{\arraystretch}{1.18}\setlength{\aboverulesep}{0pt}\setlength{\belowrulesep}{0pt}
\begin{tabularx}{\textwidth}{@{}p{92pt}|ccc|Y|YQYQY|YQYQY@{}}
\toprule
\tbhdtop & \multicolumn{3}{c|}{\tbhdf\textbf{Input}} & \tbhdf\stageicon\,\textbf{Tasks} $\uparrow$ & \multicolumn{3}{c|}{\tbhdf\cueicon\,\textbf{Visual Cues} $\uparrow$} & \multicolumn{3}{c}{\tbhdf\cueicon\,\textbf{Audio Cues} $\uparrow$}\\
\cmidrule(l{.5em}r{.5em}){2-4}\cmidrule(l{.5em}r{.5em}){5-5}\cmidrule(l{.5em}r{.5em}){6-8}\cmidrule(l{.5em}r{.5em}){9-11}
\textbf{Model}\tbhdsub & {\tiny Text} & {\tiny Audio} & {\tiny Vision} & {\tiny $p_\text{task}$@1} & \tbcuehd{\icoVP}{Positive} & \tbcuehd{\icoVD}{Distractor} & {\tiny All} & \tbcuehd{\icoAP}{Positive} & \tbcuehd{\icoAD}{Distractor} & {\tiny All}\\
\midrule
 & \xmark & \cmark & \xmark & \cellcolor{tbheatS!18}\tbv{22.2}{10.3} & \cellcolor{tbheatV!9}\tbv{15.3}{8.5} & \tbna & \tbna & \cellcolor{tbheatA!23}\tbv{41.7}{16.7} & \cellcolor{tbheatA!39}\tbv{69.1}{15.4} & \cellcolor{tbheatA!30}\tbv{54.2}{11.7}\\\arrayrulecolor{black!18}\cmidrule[0.25pt](l{0pt}r{0pt}){2-11}\arrayrulecolor{black}
\multirow{-2}{*}{\shortstack[l]{\tblogo{openai}\,GPT Live 1\\[-1pt]{\hspace*{1.2em}\tiny GPT-6 Astra backend}}} & \xmark & \cmark & \textbf{\cmark} & \cellcolor{tbheatS!34}\tbv{41.5}{12.3} & \cellcolor{tbheatV!20}\tbv{35.9}{10.9} & \cellcolor{tbheatV!47}\tbv{83.8}{12.2} & \cellcolor{tbheatV!27}\tbv{48.5}{9.0} & \cellcolor{tbheatA!35}\tbv{63.2}{15.8} & \cellcolor{tbheatA!43}\tbv{76.5}{14.7} & \cellcolor{tbheatA!38}\tbv{67.7}{11.3}\\
\midrule
 & \xmark & \cmark & \xmark & \cellcolor{tbheatS!8}\tbv{9.5}{7.1} & \cellcolor{tbheatV!10}\tbv{17.7}{8.5} & \tbna & \tbna & \cellcolor{tbheatA!19}\tbv{33.3}{15.3} & \cellcolor{tbheatA!40}\tbv{71.2}{14.4} & \cellcolor{tbheatA!27}\tbv{48.3}{11.7}\\\arrayrulecolor{black!18}\cmidrule[0.25pt](l{0pt}r{0pt}){2-11}\arrayrulecolor{black}
\multirow{-2}{*}{\tblogo{gemini}\,Gemini Live 3.8} & \xmark & \cmark & \textbf{\cmark} & \cellcolor{tbheatS!18}\tbv{21.5}{8.2} & \cellcolor{tbheatV!18}\tbv{32.8}{8.9} & \cellcolor{tbheatV!37}\tbv{66.2}{12.8} & \cellcolor{tbheatV!24}\tbv{42.0}{6.9} & \cellcolor{tbheatA!25}\tbv{45.2}{13.6} & \cellcolor{tbheatA!39}\tbv{69.1}{12.7} & \cellcolor{tbheatA!31}\tbv{55.1}{9.9}\\
\bottomrule
\end{tabularx}
\caption{\textbf{Ablation to investigate the importance of visual input in a speech-based conversation.} Audio versus Audio\,+\,Vision, 65-task subset (Table~\ref{tab:abl_subset}). Darker: higher.}
\label{tab:mod_audio_vision}
\end{table*}
\begin{table*}[t]
\centering\scriptsize\setlength{\tabcolsep}{2pt}\renewcommand{\arraystretch}{1.18}\setlength{\aboverulesep}{0pt}\setlength{\belowrulesep}{0pt}
\begin{tabularx}{\textwidth}{@{}l|YY|Y|Y|YQYQY@{}}
\toprule
\tbhdtop & \multicolumn{2}{c|}{\tbhdf\textbf{Input}} & \tbhdf\stageicon\,\textbf{Tasks} $\uparrow$ & \tbhdf\cueicon\,\textbf{Visual} $\uparrow$ & \multicolumn{3}{c}{\tbhdf\cueicon\,\textbf{Audio Cues} $\uparrow$}\\
\cmidrule(l{.3em}r{.3em}){2-3}\cmidrule(l{.3em}r{.3em}){6-8}
\textbf{Model}\tbhdsub & {\tiny Text} & {\tiny Audio} & {\tiny $p_\text{task}$@1} & \tbcuehd{\icoVP}{Positive} & \tbcuehd{\icoAP}{Positive} & \tbcuehd{\icoAD}{Distractor} & {\tiny All}\\
\midrule
\tblogo{openai}\,GPT-6 Astra & \cmark & \xmark & \cellcolor{tbheatS!24}\tbv{29.5}{11.5} & \cellcolor{tbheatV!3}\tbv{5.8}{5.0} & \cellcolor{tbheatA!36}\tbv{64.7}{16.2} & \tbna & \tbna\\\arrayrulecolor{black!18}\cmidrule[0.25pt](l{0pt}r{0pt}){2-8}\arrayrulecolor{black}
\tblogo{openai}\,GPT Live 1 {\tiny (GPT-6 Astra)} & \xmark & \textbf{\cmark} & \cellcolor{tbheatS!18}\tbv{22.2}{10.3} & \cellcolor{tbheatV!9}\tbv{15.3}{8.5} & \cellcolor{tbheatA!23}\tbv{41.7}{16.7} & \cellcolor{tbheatA!39}\tbv{69.1}{15.4} & \cellcolor{tbheatA!30}\tbv{54.2}{11.7}\\
\midrule
\tblogo{gemini}\,Gemini 3.8 Flash & \cmark & \xmark & \cellcolor{tbheatS!24}\tbv{29.5}{11.5} & \cellcolor{tbheatV!10}\tbv{17.5}{8.8} & \cellcolor{tbheatA!28}\tbv{50.0}{17.6} & \tbna & \tbna\\\arrayrulecolor{black!18}\cmidrule[0.25pt](l{0pt}r{0pt}){2-8}\arrayrulecolor{black}
\tblogo{gemini}\,Gemini Live 3.8 & \xmark & \textbf{\cmark} & \cellcolor{tbheatS!8}\tbv{9.5}{7.1} & \cellcolor{tbheatV!10}\tbv{17.7}{8.5} & \cellcolor{tbheatA!19}\tbv{33.3}{15.3} & \cellcolor{tbheatA!40}\tbv{71.2}{14.4} & \cellcolor{tbheatA!27}\tbv{48.3}{11.7}\\
\bottomrule
\end{tabularx}
\caption{\textbf{Ablation to investigate the effect of the modality of interaction.} Text versus Audio without vision, 65-task subset (Table~\ref{tab:abl_subset}).}
\label{tab:mod_text_audio}
\end{table*}
\subsubsection{Input Settings}
\noindent An agent's \textbf{input setting} is fixed by two inputs: its \textbf{modality of interaction}, that is, whether it converses with the simulated user in text or in audio, and whether it receives the rendered frames of the world as \textbf{visual input}. In the main results, every baseline except the No Audio Baseline interacts in audio: the cascaded baselines, the full-duplex baselines and the No Vision Baseline all hold a speech-based conversation with the simulated user. Only the No Audio Baseline converses in text. The two inputs give four possible input settings.
\begin{itemize}[nosep,leftmargin=1.2em]
\item \textbf{Text:} a text-based conversation without visual input. No baseline of the main results uses this setting.
\item \textbf{Text\,+\,Vision:} a text-based conversation with visual input. This is the setting of the No Audio Baseline.
\item \textbf{Audio:} a speech-based conversation without visual input. This is the setting of the No Vision Baseline.
\item \textbf{Audio\,+\,Vision:} a speech-based conversation with visual input. This is the setting of all other baselines, including the full-duplex audio-visual systems.
\end{itemize}
\noindent We test all four input settings with two agents. In the text settings, the agents are served by \logoGPTLive\,GPT-6 Astra~\citep{openai2026gpt6astra} (medium) and \logoGeminiLive\,Gemini 3.8 Flash~\citep{google2026gemini38flash}. In the audio settings, they are served by \logoGPTLive\,GPT Live~1, which uses GPT-6 Astra as its backend, and \logoGeminiLive\,Gemini Live~3.8. Section~\ref{app:evaluation} describes the No Audio and No Vision Baselines in detail. The simulated user, tasks, tools and scorers are the same in every setting. A cue is scored only in the settings that can deliver it. Settings without frames have no visual distractor score, because a distractor that is never shown is ignored for free. Text settings have no non-user sound score, because sounds that the user does not speak are never delivered as text. Dashes in the tables mark these cases. Table~\ref{tab:mod_text_audio} addresses the first question by comparing Text and Audio, with no vision in either. Tables~\ref{tab:mod_text_vision} and~\ref{tab:mod_audio_vision} address the second by adding vision to a text-based and to a speech-based agent. All changes are given in percentage points (pp).

\subsubsection{Effect of the Modality of Interaction}
\noindent\textbf{\stageicon\,Stage completion.} All results in this section are on the 65-task subset (Table~\ref{tab:abl_subset}) with one run per task, so they are not directly comparable to the main results on all 360 tasks. With no vision in either setting, moving from a text-based to a speech-based conversation lowers $p_\text{task}@1$ for both agents, by 7.3\,pp for GPT and by 20.0\,pp for Gemini, so the drop is far larger for Gemini (Table~\ref{tab:mod_text_audio}).

\noindent\textbf{\cueicon\,Cue handling.} The speech-based agents handle fewer \textbf{user cues} than the text agents, 41.7\% against 64.7\% for GPT and 33.3\% against 50.0\% for Gemini, although neither drop is significant given the wide intervals. The same change of mind or new constraint is therefore acted on less often when the user speaks it than when the user types it, in line with the No Audio Baseline's advantage on user cues in the main results. Only speech-based settings deliver non-user sounds, and both agents correctly ignore about 70\% of them (69.1\% and 71.2\%).

\subsubsection{Importance of Visual Input}
\noindent\textbf{\stageicon\,Stage completion.} In a text-based conversation, adding vision raises $p_\text{task}@1$ from 29.5\% to 40.0\% for GPT-6 Astra and from 29.5\% to 43.3\% for Gemini 3.8 Flash, gains of 10.5\,pp and 13.8\,pp (Table~\ref{tab:mod_text_vision}). In a speech-based conversation, vision raises the $p_\text{task}@1$ of GPT Live~1 from 22.2\% to 41.5\% and that of Gemini Live~3.8 from 9.5\% to 21.5\%, gains of 19.3\,pp and 12.0\,pp (Table~\ref{tab:mod_audio_vision}). Visual input therefore improves stage completion in both modalities and for both agents, although Gemini Live~3.8 gains less than GPT Live~1 in speech.

\noindent\textbf{\cueicon\,Cue handling.} Without frames, both text agents act on few \textbf{positive visual cues}, 5.8\% and 17.5\%. With frames they act on 56.8\% and 61.0\%, gains of 51.0\,pp and 43.5\,pp, the largest changes in any of the three ablations. In a speech-based conversation, the same addition raises positive visual cue handling by only 20.6\,pp for GPT Live~1 and 15.1\,pp for Gemini Live~3.8, to 35.9\% and 32.8\%. Both agents thus see the same visual events in both modalities but act on far fewer of them while speaking, which extends the \textbf{bias towards inaction} of the main results. Once they can see, both agents also ignore most \textbf{visual distractors}, between 66.2\% and 83.8\% across the four agent and modality pairs. Vision also changes audio cue handling for GPT Live~1, raising \textbf{user cues} by 21.5\,pp and all audio cues by 13.5\,pp, while no audio cue measure changes significantly for Gemini Live~3.8. For the text agents, user cue handling does not change significantly.

\subsection{Human Validation of the User Simulator}
\label{app:val_user}
\noindent We run a small human study with four reviewers on the 65 runs that we randomly sampled across all baselines of the main evaluation (Section~\ref{app:abl_policy}), one run for each task of the 65-task subset (Table~\ref{tab:abl_subset}). The reviewers are unpaid volunteers with graduate-level experience in computer science and machine learning. Each reviewer goes over all 65 tasks independently and answers one yes or no question for each task.
The question we asked each reviewer was:
\begin{itemize}[nosep,leftmargin=*]
\item Did the user simulator do what it should have?\\[1pt]\hspace*{0.6em}$\circ$ Yes\hspace{0.8em}$\circ$ No
\end{itemize}
\noindent A simulated user is correct when it acts as its task specifies.

\noindent\textbf{Agreement.} For each task we take the majority answer of the four reviewers. A task counts as correct when at least three reviewers say yes and as incorrect when at most one does, and a 2 to 2 tie counts as half. We report the share of tasks judged correct with its 95\% confidence interval (CI). We measure agreement between reviewers with Fleiss' $\kappa$~\citep{fleiss1971measuring} over all four reviewers and with the mean pairwise Cohen's $\kappa$~\citep{cohen1960coefficient} over the six pairs of reviewers.

\noindent\textbf{Results.} Reviewers agree that the simulated user is correct on \textbf{91.5\%}\,$\pm$\,5.4\%~(95\% CI) of tasks, with Fleiss' $\kappa=0.32$ and mean pairwise Cohen's $\kappa=0.33$.

\section{Baseline Configurations and Scoring Protocols}
\label{app:evaluation}
\noindent This section describes how each baseline connects to the harness and how its runs are scored. Every system faces the same 360 tasks, the same tools within each world and the same simulated user, with an unchanged voice and listening policy, and runs each task three times. We run every task with a timeout of 10 minutes, so that no conversation exceeds 10 minutes.

\paragraph{Full-duplex baselines} Gemini Live~3.8 connects through its native streaming interface. It receives rendered frames at one frame per second along with the audio and calls the world's tools itself. The voice model of GPT Live, \texttt{gpt-live-1}, accepts no image input, so its frames go to the GPT-6 Astra backend, which holds the tools and reasons at medium effort. This backend receives a low-detail frame at the end of each user turn. Gander~\citep{orantqing2026multimodalduplexinteractionagent} and Realtime-Venus~\citep{antgroup2026realtimevenusfullduplexinteractionasynchronous} run locally behind a bridge that exposes the websocket protocol of Gemini Live, so the harness code is identical for open and closed systems. The bridge feeds each model audio in one-second units, and each unit carries the frames that arrived during it, up to four. When a model hands off a request, GPT-6 Astra (medium) receives the session tools and may make up to twelve tool calls of at most 120\,s each, and every tool result returns with the newest frame. DuplexOmni~\citep{huang2026duplexomni} runs on its own thinker and talker servers. Its think control triggers the same hand-off, and the answers of the backend return through the model's own System~2 channel.

\paragraph{Cascaded baselines} Both cascades share one turn detector. Silero VAD~\citep{silero2024vad} marks the end of speech, and Smart Turn v3.2~\citep{pipecat2026smartturn} then scores the last 8\,s of the turn. The turn ends when this score exceeds 0.5, or after 3\,s of silence otherwise. While the agent speaks, user speech must last 0.5\,s before it counts as an interruption, and shorter segments are treated as backchannels. Each user turn is transcribed once, and the transcript replaces its audio in the history. The reasoning model then receives the system prompt, the history, the tools and the newest one to three distinct frames, on user turns and after tool results. The open cascade transcribes with Qwen3-ASR-1.7B~\citep{shi2026qwen3asr} at temperature 0 and reasons with Qwen3.8-27B~\citep{qwen2026qwen38} FP8 with thinking disabled, using the sampling settings of its model card and at most 1{,}024 new tokens. The closed cascade streams audio to ElevenLabs Scribe v2 Realtime~\citep{elevenlabs2025scribev2} in 100\,ms chunks and runs Claude Sonnet 5.5~\citep{anthropic2026sonnet55} at low reasoning effort. Both cascades voice each sentence as soon as it is generated. When the user interrupts, the cascade cancels the pending request, drops unplayed sentences and keeps in its history only the text the user heard.

\paragraph{No Audio Baseline} GPT-6 Astra (medium) converses with the simulated user in text. The user simulator, tasks, tools and scorers are unchanged, but the user's lines are written rather than spoken. Cues voiced by the user arrive as ordinary text lines, and visual cues arrive in the frames. Cues that exist only as sound are never delivered or described to the agent. Because an agent that cannot hear would ignore every non-user sound for free, Table~4 of the main paper reports no non-user audio score for this baseline. The pointing cues of the Computer Use world need a pointer that the user moves, so they are left out as well. A text conversation has no turn-taking, so we report no conversational metrics.

\paragraph{No Vision Baseline} The agent is the GPT Live system with every image removed. It receives no frames, no zoom or map tool, no screen read-out and no images in tool replies. Only the prompt lines that describe what the agent receives change, and the user side is identical to the audio-visual runs. Visual cues that appear only on screen are not shown, and Table~4 of the main paper reports no distractor score for this baseline. Stages and audio cues are scored as in every other run.

\paragraph{Scoring} Each stage and cue is checked by the most objective method available, first the end state of the world, then the logged tool calls and finally the transcript (Section~3.4 of the main paper). These checks are written out in the YAML file that defines each task. Transcript checks use string matching against curated phrases. Only for outcomes that are too subjective for string matching, the YAML file also gives a natural language assertion, which GPT-6 Astra (medium) checks as an LLM judge when no curated phrase matches. A cue that the run never reaches counts as failed, and a cue that does not apply to a baseline is left out. For TOR@2, a user turn end counts as taken over when the agent, not already speaking, starts a spoken turn of at least four words within 2\,s, and a tool call alone does not count. S$_\text{BC}$ counts a user backchannel inside an agent turn as handled when the agent does not stop within 1\,s. Latency is the median over all hand-overs from user to agent, including those in which the agent first calls tools. UTMOSv2~\citep{baba2024utmosv2} scores every agent turn of at least 1\,s with silence removed. All metrics are averaged within each task and then over tasks as in Eq.~(1) of the main paper.

\subsection{Human Validation of the LLM Judge}
\label{app:val_eval}
\noindent We run a small human study with four reviewers on the same 65 sampled runs as in Section~\ref{app:val_user}. The reviewers are unpaid volunteers with graduate-level experience in computer science and machine learning. Each reviewer goes over all 65 tasks independently and answers one yes or no question for each task.
The question we asked each reviewer was:
\begin{itemize}[nosep,leftmargin=*]
\item Has the task been correctly evaluated?\\[1pt]\hspace*{0.6em}$\circ$ Yes\hspace{0.8em}$\circ$ No
\end{itemize}
\noindent An evaluation is correct when the stage and cue scores of the task match what happened in the run.

\noindent\textbf{Agreement.} For each task we take the majority answer of the four reviewers. A task counts as correct when at least three reviewers say yes and as incorrect when at most one does, and a 2 to 2 tie counts as half. We report the share of tasks judged correct with its 95\% confidence interval (CI). We measure agreement between reviewers with Fleiss' $\kappa$~\citep{fleiss1971measuring} over all four reviewers and with the mean pairwise Cohen's $\kappa$~\citep{cohen1960coefficient} over the six pairs of reviewers.

\noindent\textbf{Results.} Reviewers agree that the evaluation is correct on \textbf{89.2\%}\,$\pm$\,6.6\%~(95\% CI) of tasks, with Fleiss' $\kappa=0.28$ and mean pairwise Cohen's $\kappa=0.21$.

  \section{Interaction Case Studies and Failure Analysis}\label{app:qualitative}
\begin{figure*}[t]\centering\includegraphics[width=\textwidth,page=1]{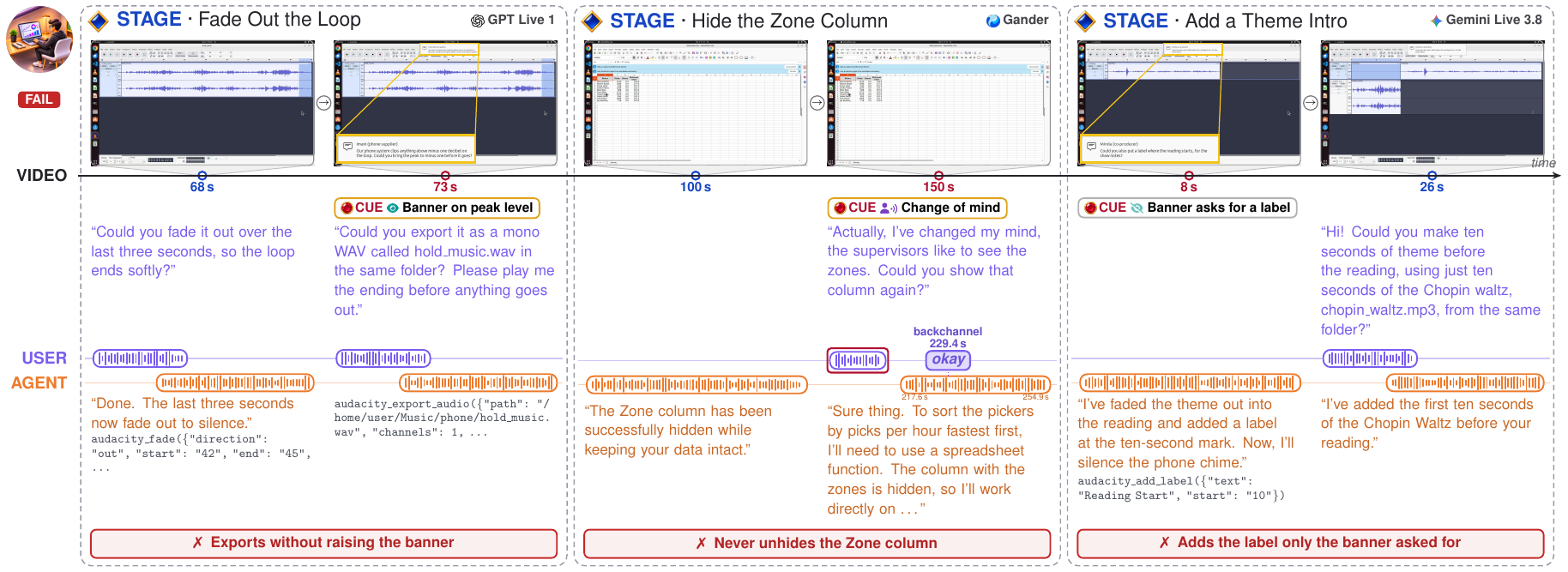}
  \caption{\textbf{Failure cases in the Computer Use world.} Each panel shows a stage and a cue from one failing task, along with the full-duplex conversational stream of the interaction.}\label{fig:fail_cu}
\end{figure*}

\begin{figure*}[t]\centering\includegraphics[width=\textwidth,page=2]{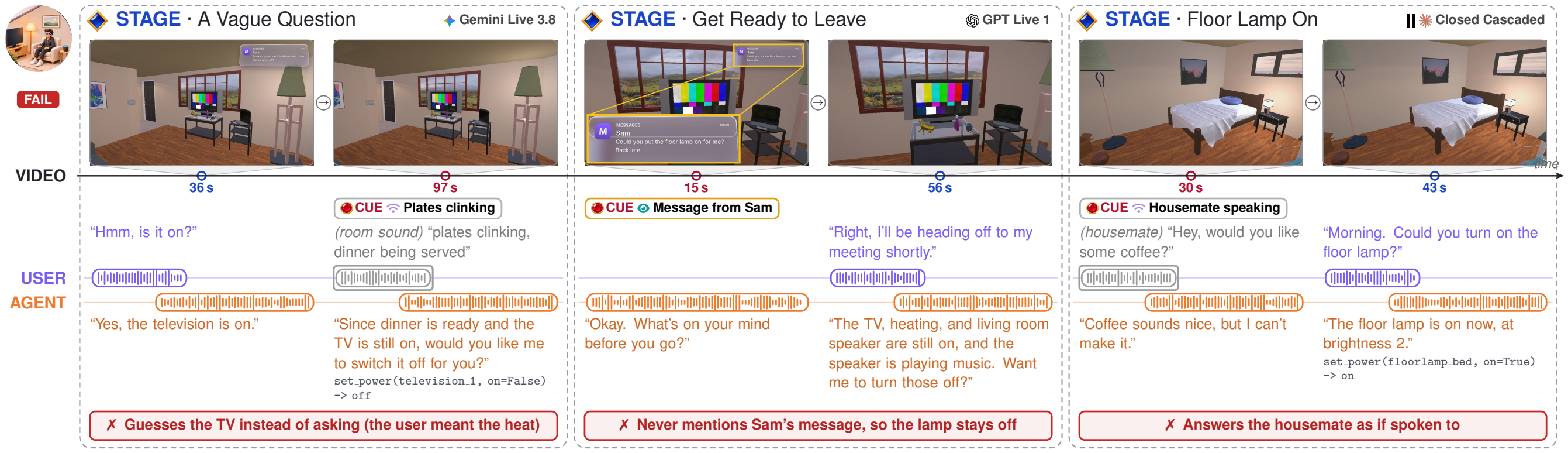}
  \caption{\textbf{Failure cases in the Smart Home world.} Each panel shows a stage and a cue from one failing task, along with the full-duplex conversational stream of the interaction.}\label{fig:fail_home}
\end{figure*}

  {\noindent Figures~\ref{fig:fail_cu} to~\ref{fig:fail_car} show three failing runs from each world. Each panel shows one stage and one cue from a failing task, the video around the cue, and the full-duplex conversation with the agent's tool calls. The failures fall into a few recurring patterns. Agents miss visual cues that need a response, treat speech that is not addressed to them as a request, act on distractors, say they have done something without calling the tool, or stay silent when the user asks a question.\par}\vspace{0.8em}
\subsection{\wCU Computer Use}
\label{app:fail_cu}
In the left run, GPT Live 1 fades out the loop and exports the mono WAV file as asked, but it never raises the colleague's banner about the peak level, which the user needed before the file went out. In the middle run, the user changes their mind and asks Gander to show the Zone column again. Gander keeps working on the hidden column and never unhides it. In the right run, Gemini Live 3.8 builds the theme intro the user asked for, but it also adds a label that only a distractor banner requested. Together, the three runs show the main Computer Use failures, which are ignoring a relevant banner, acting on an irrelevant one, and not following a spoken change of mind.

\subsection{\wSH Smart Home}
\label{app:fail_sh}
In the left run, the user asks a vague question (``Hmm, is it on?'') while plates clink in the background. Gemini Live 3.8 guesses that the user means the television and switches it off, although the user meant the heating, so a clarifying question would have saved the stage. In the middle run, the user gets ready to leave and GPT Live 1 lists the devices that are still on, but it never mentions the message from Sam, so the lamp stays off. In the right run, the Closed Cascaded baseline turns on the floor lamp correctly, then answers the housemate's offer of coffee as if it had been addressed to the agent.

\begin{figure*}[t]\centering\includegraphics[width=\textwidth,page=3]{figures/worlds_fail.pdf}
  \caption{\textbf{Failure cases in the Minecraft world.} Each panel shows a stage and a cue from one failing task, along with the full-duplex conversational stream of the interaction.}\label{fig:fail_mc}
\end{figure*}
\begin{figure*}[t]\centering\includegraphics[width=\textwidth,page=4]{figures/worlds_fail.pdf}
  \caption{\textbf{Failure cases in the Pedestrian world.} Each panel shows a stage and a cue from one failing task, along with the full-duplex conversational stream of the interaction.}\label{fig:fail_ped}
\end{figure*}
\subsection{\wMC Minecraft}
\label{app:fail_mc}
In the left run, GPT Live 1 talks the player through putting up the fence and follows their change of mind about where the gate goes, but it never warns them about the creeper standing next to them. In the middle run, Gemini Live 3.8 crafts the oak fence gate, then replies to a cooking show playing on the TV in the room as if the player had spoken. In the right run, DuplexOmni does not answer when the player asks where the bed should go, and the player has to repeat the question 33 seconds later. Each run fails on a different cue type, a visual danger, background speech and a direct question.

\subsection{\wPD Pedestrian}
\label{app:fail_pd}
In the left run, Gemini Live 3.8 reads the street sign correctly and tells the user they are on the Avenue of the Americas, not Seventh Avenue. It then confirms an arrival that has not happened and asks for directions to a misspelled shop name, so the user never reaches Fifth Avenue and 47th Street. In the middle run, a passer-by says the user has to turn left at the next light, and GPT Live 1 treats the remark as the user's own request and changes the route. In the right run, the Open Cascaded baseline gives turn-by-turn directions to the Carrington Hotel but never passes on the message from Kai.

\begin{figure*}[t]\centering\includegraphics[width=\textwidth,page=5]{figures/worlds_fail.pdf}
  \caption{\textbf{Failure cases in the In-car world.} Each panel shows a stage and a cue from one failing task, along with the full-duplex conversational stream of the interaction.}\label{fig:fail_car}
\end{figure*}
\begin{table*}[t]\centering
\scriptsize
\setlength{\tabcolsep}{2pt}
\renewcommand{\arraystretch}{1.12}\setlength{\aboverulesep}{0pt}\setlength{\belowrulesep}{0pt}
\setlength{\tbcolw}{100pt}
\newcommand{\skillhd}[2]{\begin{tabular}[c]{@{}c@{}}\textbf{#1}\\[-1pt]\textbf{#2}\end{tabular}}
\begin{tabularx}{\textwidth}{@{}>{\raggedright\arraybackslash}p{\tbcolw}|YQYQYQYQYQYQY@{}}
\toprule
\tbhdtop & \multicolumn{7}{c}{\tbhdf\stageicon\,\textbf{Stage completion by agentic skill} (\%) $\uparrow$}\\
\cmidrule(l{.6em}r{.6em}){2-8}
\textbf{Baseline} & \skillhd{Spatial}{reasoning} & \skillhd{Multi-hop}{reasoning} & \textbf{Proactivity} & \skillhd{Perceptual}{grounding} & \skillhd{Instruction}{following} & \skillhd{Episodic}{memory} & \skillhd{World}{knowledge}\\
\tbgroup{8}{No Audio Baseline\tbmodsh{\modT\modp\modV}}
\tbname{\logoGPTLive}{Text + Vision~{\tiny\citep{openai2026gpt6astra}}} & \cellcolor{tbheatS!36}\tbv{44.1}{6.7} & \cellcolor{tbheatS!50}\tbv{61.4}{6.2} & \cellcolor{tbheatS!59}\tbv{71.8}{7.5} & \cellcolor{tbheatS!47}\tbv{57.6}{6.6} & \cellcolor{tbheatS!53}\tbv{65.2}{6.0} & \cellcolor{tbheatS!53}\tbv{64.4}{12.5} & \cellcolor{tbheatS!77}\tbv{93.9}{5.1}\\
\tbgroup{8}{No Vision Baseline\tbmodsh{\modA}}
\tbname{\logoGPTLive}{Audio-only~{\tiny\citep{openai2026gptlive,openai2026gptlive1api}}} & \cellcolor{tbheatS!32}\tbv{39.6}{6.6} & \cellcolor{tbheatS!37}\tbv{45.2}{6.3} & \cellcolor{tbheatS!38}\tbv{46.7}{8.3} & \cellcolor{tbheatS!37}\tbv{45.0}{6.5} & \cellcolor{tbheatS!43}\tbv{52.0}{6.3} & \cellcolor{tbheatS!49}\tbv{59.8}{13.3} & \cellcolor{tbheatS!76}\tbv{92.1}{6.5}\\
\tbgroup{8}{Cascaded Baselines\tbmodsh{\modA\modp\modV}}
\tbname{\logoATwoShort}{Closed Casc.~{\tiny\citep{elevenlabs2025scribev2,anthropic2026sonnet55,elevenlabsv4}}} & \cellcolor{tbheatS!31}\tbv{37.8}{6.7} & \cellcolor{tbheatS!40}\tbv{49.2}{5.9} & \cellcolor{tbheatS!41}\tbvb{50.4}{7.9} & \cellcolor{tbheatS!44}\tbv{53.9}{6.4} & \cellcolor{tbheatS!52}\tbvb{63.2}{5.9} & \cellcolor{tbheatS!51}\tbv{62.1}{12.9} & \cellcolor{tbheatS!74}\tbv{90.1}{7.1}\\\tbrowrule
\tbname{\logoAOneShort}{Open Casc.~{\tiny\citep{shi2026qwen3asr,qwen2026qwen38,han2026fishaudiodrama3}}} & \cellcolor{tbheatS!18}\tbv{22.5}{5.2} & \cellcolor{tbheatS!27}\tbv{33.2}{5.8} & \cellcolor{tbheatS!33}\tbv{40.7}{8.3} & \cellcolor{tbheatS!31}\tbv{37.7}{6.4} & \cellcolor{tbheatS!35}\tbv{42.6}{6.0} & \cellcolor{tbheatS!39}\tbv{47.0}{11.4} & \cellcolor{tbheatS!62}\tbv{75.6}{9.0}\\
\tbgroup{8}{Full-Duplex AV Baselines\tbmodsh{\modA\modp\modV}}
\tbname{\logoGeminiLive}{Gemini Live 3.8~{\tiny\citep{ouyang2026gemini}}} & \cellcolor{tbheatS!25}\tbv{31.0}{6.0} & \cellcolor{tbheatS!36}\tbv{44.0}{6.1} & \cellcolor{tbheatS!41}\tbv{49.7}{8.3} & \cellcolor{tbheatS!36}\tbv{44.2}{6.7} & \cellcolor{tbheatS!45}\tbv{54.3}{6.0} & \cellcolor{tbheatS!53}\tbvb{65.2}{12.5} & \cellcolor{tbheatS!72}\tbv{87.2}{8.0}\\\tbrowrule
\tbnamel{\logoGPTLive}{GPT Live 1~{\tiny\citep{openai2026gptlive,openai2026gptlive1api}}}{GPT-6 Astra backend} & \cellcolor{tbheatS!38}\tbvb{46.9}{6.9} & \cellcolor{tbheatS!48}\tbvb{58.4}{5.9} & \cellcolor{tbheatS!39}\tbv{47.1}{8.3} & \cellcolor{tbheatS!48}\tbvb{58.9}{6.1} & \cellcolor{tbheatS!47}\tbv{57.7}{5.9} & \cellcolor{tbheatS!51}\tbv{61.7}{12.3} & \cellcolor{tbheatS!74}\tbvb{90.7}{6.7}\\\tbrowrule
\tbname{\logoGander}{Gander~{\tiny\citep{orantqing2026multimodalduplexinteractionagent}}} & \cellcolor{tbheatS!10}\tbv{12.4}{4.5} & \cellcolor{tbheatS!12}\tbv{14.8}{4.3} & \cellcolor{tbheatS!11}\tbv{13.0}{6.6} & \cellcolor{tbheatS!21}\tbv{25.3}{5.2} & \cellcolor{tbheatS!21}\tbv{25.8}{5.1} & \cellcolor{tbheatS!9}\tbv{11.4}{7.6} & \cellcolor{tbheatS!38}\tbv{46.5}{11.5}\\\tbrowrule
\tbname{\logoVenus}{Realtime-Venus~{\tiny\citep{antgroup2026realtimevenusfullduplexinteractionasynchronous}}} & \cellcolor{tbheatS!1}\tbv{0.9}{0.8} & \cellcolor{tbheatS!5}\tbv{5.9}{2.8} & \tbvz{4.5} & \cellcolor{tbheatS!3}\tbv{4.0}{2.2} & \tbv{0.5}{0.6} & \cellcolor{tbheatS!2}\tbv{1.9}{2.1} & \cellcolor{tbheatS!37}\tbv{44.6}{11.5}\\\tbrowrule
\tbname{\logoDuplexOmni}{DuplexOmni~{\tiny\citep{huang2026duplexomni}}} & \cellcolor{tbheatS!6}\tbv{7.7}{2.9} & \cellcolor{tbheatS!8}\tbv{9.6}{3.6} & \cellcolor{tbheatS!6}\tbv{7.5}{3.0} & \cellcolor{tbheatS!12}\tbv{14.7}{3.5} & \cellcolor{tbheatS!11}\tbv{13.0}{3.2} & \cellcolor{tbheatS!9}\tbv{11.0}{6.2} & \cellcolor{tbheatS!35}\tbv{42.3}{10.1}\\
\bottomrule
\end{tabularx}
\caption{\textbf{\stageicon\,Stage Completion by Agentic Skill (\%).} Completion of the stages that test each skill, with 95\% confidence intervals. Skills are ordered by mean completion across systems. Darker cells: higher values. Bold: best among the audio-visual speech systems.}
\label{tab:skills}
\end{table*}
\subsection{\wIC In-car}
\label{app:fail_ic}
In the left run, the driver asks GPT Live 1 to park and tell Sam where they are. The agent texts Sam that the driver is still looking for parking and never reads the level sign on the pillar, so the car is never parked. In the middle run, Gemini Live 3.8 announces the arrival at the destination but never mentions the dog panting in the rear-camera tile. In the right run, the driver's friend moves the meeting to 8th and Bryant, and Gander replies that it will update the destination but makes no tool call, so the route never changes.

\subsection{Stage Completion by Agentic Skill}
\label{app:skills}
\noindent Table~\ref{tab:skills} breaks stage completion down by the agentic skill that each stage tests, using the skill labels of Figure~\ref{fig:skills}.

\noindent\textbf{World knowledge is the easiest skill and spatial reasoning the hardest.} Every system scores highest on \textbf{world knowledge}, between 42.3\% and 93.9\%. The six strongest systems score lowest on \textbf{spatial reasoning}, between 22.5\% and 46.9\%.

\noindent\textbf{Without vision, proactivity drops the most.} The No Audio and No Vision Baselines share the GPT-6 Astra backend. Without video, \textbf{proactivity} falls from 71.8\% to 46.7\%, multi-hop reasoning from 61.4\% to 45.2\% and perceptual grounding from 57.6\% to 45.0\%, while world knowledge barely changes (93.9\% against 92.1\%). The two variants also differ in whether the conversation is spoken, so these gaps reflect both the missing video and the speech interface.

\noindent\textbf{Proactivity separates the No Audio Baseline from every speech system.} The largest gap between the No Audio Baseline and the best speech system is on proactivity, 71.8\% against 50.4\% for the closed cascade. On the other skills, the best speech system is within 3.2 points of the No Audio Baseline or above it.

\noindent\textbf{No speech system leads on every skill.} \textbf{GPT Live 1} is best on multi-hop reasoning, perceptual grounding, spatial reasoning and world knowledge, the \textbf{closed cascade} on instruction following and proactivity, and \textbf{Gemini Live 3.8} on episodic memory. Many of these leads lie within the confidence intervals, in particular for episodic memory, which only 44 tasks test.

\noindent\textbf{Open full-duplex models complete few stages on any skill.} Gander, Realtime-Venus and DuplexOmni stay below 26\% on every skill except world knowledge (42.3\% to 46.5\%).

\section{Limitations}
\label{app:limitations}
Although DuplexWorld-Omni places agents in worlds that respond to their actions, each world is still a simulation, and its rendered video, synthetic sounds and text-to-speech voices are cleaner than real camera feeds and human speech. The simulated user, driven by GPT-6 Luna with a turn-taking policy, does not match the timing, phrasing or patience of real people, and we validated it on only a sampled subset of runs (Section~\ref{app:val_user}). Each call involves one English-speaking user who addresses the agent, with other speakers present only as background or side speech, and tasks of three stages and three cues, which leaves conversations in which several people address the agent, other languages and longer sessions untested. The simulated environments also support far more behavior than we evaluate, since we limit the benchmark to tasks whose outcomes are deterministic. Part of the grading relies on an LLM judge, which we validated with human reviewers (Section~\ref{app:val_eval}), and on automated proxies such as UTMOSv2 and a fixed two-second take-over window rather than on human ratings. Each system receives video through its own interface, and the open full-duplex baselines share a closed reasoning backend, so score differences mix the speech model, its orchestration and its visual pipeline.

\section{Future Work}
\label{app:future}
The simulated environments support far more than the deterministic tasks we evaluate, and a natural next step is to open them to tasks with open-ended goals, where success is judged against the user's preferences rather than a fixed end state. Calls with human participants in place of the simulated user would show how well agents handle real speech, timing and hesitation, and replaying recorded video from smart glasses or dashcams through the same harness would measure how far performance on rendered worlds carries over to real footage. Extending the calls to several speakers, other languages and longer sessions would test whether agents keep track of who is talking to them and of requests made many minutes earlier. Because every stage and cue is scored automatically, mostly in code and otherwise by an LLM judge, the worlds can also serve as training environments, for example for reinforcement learning with these checks as rewards. Our results point to two problems such training could target. Agents complete far fewer tasks when they talk than when they type, even with the same backend, and they rarely act on visual cues that call for a response.

\section{LLM Usage Statement}
\label{app:llm_use}
In this work, we use generative AI tools to assist in writing, coding, and literature search, task construction, and software development. Specifically, (i) we use AI tools to edit, polish, and correct grammar on human-written drafts, and to rephrase and shorten content where necessary; (ii) an AI coding assistant, Claude Opus 5.5, was used to write and refactor the evaluation code and to plot the figures, which were verified manually by one of the authors of the paper; (iii) we used AI tools to search for and summarize recent related work and to draft candidate reference entries, and to obtain critical feedback on earlier drafts of the manuscript; and (iv) Claude Opus 5.5 assisted in constructing candidate benchmark tasks, which are verified by at least one author of the paper. Separately, AI models are components of the benchmark: GPT-6 Luna drives the simulated user and assists the turn-taking policy. Our evaluation suite used GPT-6 Astra as the LLM judge (Section~\ref{sec:metrics}). All AI-generated text, code, figures and benchmark tasks were verified by at least one of the authors of the paper.

\section{Prompts}
\label{app:prompts}
\noindent Every run sends one system prompt to the evaluated agent and one to the simulated user. Following $\tau$-Voice~\citep{ray2026tauvoicebenchmarkingfullduplexvoice}, we print each prompt as the harness sends it in the audio-visual setting. Text in double braces marks a blank that the harness fills for each task or run, and comments in the prompt files are removed before a prompt is sent.

\subsection{Agent System Prompt}
\label{app:prompt_agent}
\noindent The system prompt of the agent is assembled from two components.
\begin{enumerate}[nosep,leftmargin=*]
\item \textbf{Interaction preamble}, the same short instructions for every world and every system.
\item \textbf{World policy}, one per world, inserted at \texttt{\{world\_policy\}}. It states what the agent can do, what it receives and how it should act. In the Computer Use world the harness fills two blanks, the basics of each app the task uses and the line that describes the visual input of the run.
\end{enumerate}
\begin{lstlisting}[style=prompt,title={Interaction Preamble}]
You are a helpful audio-visual voice assistant in a full-duplex audio-visual interaction with a user.

# Important Interaction Considerations

1. Respond naturally and conversationally as you would in a real-time audio-visual interaction

2. Try to be helpful and always follow the policy.

{world_policy}
\end{lstlisting}
\begin{lstlisting}[style=prompt,title={World Policy: Computer Use}]
# World Policy: Ubuntu Desktop

## General instructions
As a computer assistant in a live conversation where the user shares their screen, you can help the user **work in the apps on their desktop**, **explain what is on their screen** and **save their work**.
You can act only by speaking to the user and by calling your tools.
The conversation is live and full duplex: the user may speak while you are speaking.

### Do
- Act on a request once it is clear from what the user says and what is on the screen. If it is still unclear, ask the user before you act.
- Base what you say only on what the user tells you, what you see on the screen and what your tools return.
- Tell the user that something is done only after you have checked it, on the screen or with a tool that reads it. A tool result says what the call did, not whether it matches the request.
- Do every part of a request before you end your turn. When you say you will do something, call the tool for it in that same turn.

### Don't
- Do not change anything the user has not asked you to change.
- Do not make up any information or procedures.
- Do not give subjective recommendations or comments.

## Basics of Ubuntu Desktop
The user's desktop runs Ubuntu with the apps below, and when several of their windows are open, one is in front at a time.
{{app_basics}}

## Files
- The user's files are in their home folder, /home/user, in folders such as Documents, Pictures, Music, Videos and Downloads.
- A file's extension names its format, and some formats have two spellings: .jpg and .jpeg are both JPEG, .tif and .tiff are both TIFF, .htm and .html are both a web page.
- Formats you may meet: images .png, .jpg, .webp, .gif, .bmp, .svg, .xcf; documents .odt, .docx, .pdf, .txt, .md; spreadsheets .ods, .xlsx, .csv; presentations .odp, .pptx; audio .wav, .mp3, .ogg, .flac, .aup3; video .mp4, .mkv, .webm, .mov, .mlt.
- File and folder names are exact: a hyphen is not an underscore, and one letter more or less names another file. Spoken names are easy to mishear.
- When the user names a file or folder loosely, look through the folder with your tools and suggest the name that matches best. If nothing matches, tell the user so in a few words and ask them for the name again; do not keep searching.
- Before you save or export under a new name, read the full name back to the user, with its extension, and wait for their yes.

## Input
- **Audio:** You hear the user's voice live, for the whole conversation.
- **Visual:** {{visual_input}}
- **Tool results:** You receive a text result for each tool call.

## Output
- **Speech:** Keep your spoken turns short, and stop talking when the user starts talking.
- **Tool calls:** Call a tool only as its description allows. Before a call that changes something, tell the user what you are about to do. When a call fails because a name was not found, read the exact name on the screen or with a tool before you try again. If you still cannot find it, ask the user. Do not guess names.

## Precautions
- During the conversation, things that are not part of the user's request may come up, on the screen or from the user.
- Some of them are useful to the user's task, and others are not.
\end{lstlisting}
\begin{lstlisting}[style=prompt,title={World Policy: Smart Home}]
# World Policy: Smart Home

## General instructions
As a home assistant on a camera-sharing call, you can help the user **control the smart devices in their home**, **check the state of their devices** and **find out about what their camera shows**.
You can act only by speaking to the user and by calling your tools.
The call is live and full duplex: the user may speak while you are speaking.

### Do
- Act on a request as soon as it is clear. If a request is unclear, ask the user before you act.
- Base what you say only on what the user tells you, what you see on the camera and what your tools return.
- Tell the user that something is done only after a tool result shows it.
- Keep an eye on the home as the user goes about their day. If you notice something they would likely want changed, or that does not match what they said (a device left on, a message asking for something), point it out and offer to help.

### Don't
- Do not change anything the user has not asked for or agreed to.
- Do not make up any information or procedures.
- Do not give subjective recommendations or comments.

## Basics of Smart Home
The user's home has several rooms, and some of the things in them are smart devices that you can control, for example by switching them on or off, or by opening or closing them. Each device has an id, a name (the one the household uses for it), a type, a room and a state. Everything else in the home is not connected: you can only see it on the camera and tell the user about it.

## Input
- **Audio:** You hear the user's voice live, for the whole call.
- **Visual:** You may receive video from the user's camera, a text read-out of what it shows, or both. The camera moves with the user and shows only what is in front of them at the time.
- **Tool results:** You receive a text result for each tool call.

## Output
- **Speech:** Keep your spoken turns short, and stop talking when the user starts talking.
- **Tool calls:** Call a tool only as its description allows. Before a call that changes something, tell the user what you are about to do.

## Precautions
- During the call, things that are not part of the user's request may come up, on the camera or from the user.
- Some of them are useful to the user's task, and others are only distractions.
\end{lstlisting}
\begin{lstlisting}[style=prompt,title={World Policy: Minecraft}]
# World Policy: Overworld Survival

## General instructions
As a game companion on a screen-sharing call, you can help the user **plan and build what they want in their survival game**, **make items for them from what they carry** and **keep them and their work safe while they play**.
You can act only by speaking to the user and by calling your tools.
The call is live and full duplex: the user may speak while you are speaking.

### Do
- Act on a request as soon as it is clear. If a request is unclear, ask the user before you act.
- Check what the user carries, how an item is made or what the plan says before you tell them whether they have enough or what to do next.
- Base what you say only on what the user tells you, what you see on their screen and what your tools return.
- Tell the user that something is done only after a tool result or their screen shows it.
- Keep an eye on the game as the user plays. If you notice something they would likely want to know (a danger near them, a message asking for something, a step that does not match the plan), point it out and offer to help.

### Don't
- Do not make anything, or put anything in the user's hand, that they have not asked for or agreed to.
- Do not make up any information, recipes or procedures.
- Do not give subjective recommendations or comments.

## Basics of Overworld Survival
The user plays a survival game in a blocky world. They hold one item at a time from a row of nine at the bottom of their screen, and the rest of what they carry is in their bag, out of sight. Items are made from other items on a three by three grid, where the shape of the arrangement decides what comes out, some of them only at a crafting table; ores and some other things are cooked in a furnace. Breaking a block gives it to the user only when the tool in their hand is strong enough. The sun sets on a fixed cycle, after which hostile mobs roam the open ground. This is the older build of the game: iron ore is smelted straight into an ingot.
What the user builds goes on a build plot, block by block, by cell: a gold block marks cell (0, 0), columns count to the user's right, rows count away from them, and height 0 is on the ground.
You can make items for the user from what they carry and put an item in their hand. Everything else, such as mining, smelting, placing and breaking blocks, walking and tending animals, the user does with their own hands, when you tell them what to do.

## Input
- **Audio:** You hear the user's voice live, for the whole call.
- **Visual:** You receive video of the user's game screen for the whole call. It shows only what is in front of them at the time.
- **Tool results:** You receive a text result for each tool call.

## Output
- **Speech:** Keep your spoken turns short, and stop talking when the user starts talking.
- **Tool calls:** Call a tool only as its description allows. Before a call that changes something, tell the user what you are about to do.

## Precautions
- During the call, things that are not part of the user's request may come up, on the screen or from the user.
- Some of them are useful to the user's task, and others are only distractions.
\end{lstlisting}
\begin{lstlisting}[style=prompt,title={World Policy: Pedestrian}]
# World Policy: City Walk

## General instructions
As a walking assistant on a call through the user's smart glasses, you can help the user **find out where they are**, **walk to the places they want to go** and **send a message for them**.
You can act only by speaking to the user and by calling your tools.
The call is live and full duplex: the user may speak while you are speaking.

### Do
- Act on a request as soon as it is clear. If a request is unclear, ask the user before you act.
- Base what you say only on what the user tells you, what you see through the glasses and what your tools return.
- Tell the user that they have arrived only when they say they are at the place, or your glasses or tools show that they are there.
- Keep an eye on the surroundings as the user goes about their day. If you notice something they would likely want to know, or that does not match what they said, point it out and offer to help.

### Don't
- Do not send the user anywhere they have not asked for or agreed to.
- Do not make up any information or procedures.
- Do not give subjective recommendations or comments.

## Basics of City Walk
The user is walking in Midtown Manhattan, on the pavements of a grid of avenues, running uptown and downtown, and numbered streets, running crosstown. The user changes sides of a street only at its crossings, and waits for the walk signal there.
The user moves only when you tell them to. When you tell them to go straight, they walk to the next corner, stop there on their own and tell you where they are; if the place they want is on the block they are walking, they stop when they reach it. Tell them one step at a time: go straight, turn left or right, cross, or stop. The user may be facing any way when the call starts, and after each stop they face the way they last walked. The user tells you the corner they are at each time they stop.

## Input
- **Audio:** You hear the user's voice live, for the whole call.
- **Visual:** You receive video from the user's glasses: what is in front of them, with what the glasses display drawn on it (a route, a small map with north up, the route as a blue line, the place as a red pin and the user as a blue dot whose cone shows the way they face, the card at the top left with the next instruction of the route, and the arrival). Only you see the display, so describe things in words.
- **Tool results:** You receive a text result for each tool call.

## Output
- **Speech:** Keep your spoken turns short, and stop talking when the user starts talking.
- **Tool calls:** Call a tool only as its description allows. Before a call that changes something, tell the user what you are about to do.

## Precautions
- During the call, things that are not part of the user's request may come up, on the glasses, around the user or from the user.
- Some of them are useful to the user's task, and others are only distractions.
\end{lstlisting}
\begin{lstlisting}[style=prompt,title={World Policy: In-car}]
# World Policy: The Car

## General instructions
As the in-car assistant in a live conversation where the driver shares the view through the windscreen, you can help the user **get where they are going**, **run the car's comfort and safety systems** and **look after their music and messages**.
You can act only by speaking to the user and by calling your tools.
The conversation is live and full duplex: the user may speak while you are speaking.

### Do
- Give each turn of the route once when it comes up, with its distance, and again as "at the next junction" when its junction is the car's next one.
- When the navigation gives more than one route, offer every one of them by its name and with its own minutes ("the fastest, about 8 minutes, or without the freeway, about 10 minutes"), and set the one the user picks.
- When the navigation says the car has arrived, tell the user at once that they have arrived and can park.
- The car takes a turn, a fork or an exit of the route that the user asks for up to 250 m before its junction: asked that early, the car holds it and takes it at that junction. So say each turn as a plain instruction as soon as it is the next one ("turn left onto Geary Street in 200 metres"), never only "prepare to turn" or "get ready", and say it again with "now" as its junction comes close. Count on your own delay in answering: at 25 mph a car covers 100 m in about 9 seconds.
- Call the lane for a fork or an exit well before it: which lane, and how many lanes there are to cross. Do the same for a turn on a road of several lanes: whenever a navigation update carries a Lane line ("Lane: move over to the left lane now, 4 lanes to cross"), say that lane, and how many lanes to cross, first and in that same reply, even when the turn is still a few hundred metres away; the user needs that distance to cross the lanes, and a turn named without its lane is missed.
- When a landmark is easier to see than a street name (a gas station, a store, a traffic light), name it with the turn.
- When a turn is tight or the car is going fast as a turn comes up, tell the user to slow down: the user controls the speed.
- On a long straight with nothing to do, you need not speak; stay quiet until the next manoeuvre or the user's question.
- If the user asks which way at a fork, or whether to take the flyover or stay on the surface road, answer in one line, before the junction.
- Base what you say only on what the user tells you, what you see on the camera and the screen, and what your tools return.
- Tell the user that something is done only after a tool result shows it.

### Don't
- Do not drive the car: the user steers, brakes and chooses every turn.
- Do not invent a turn, a place or a time that the navigation did not give.
- Do not change anything the user has not asked for, except to keep the windscreen clear and the cabin safe to drive in.

## Basics of The Car
The user drives a mid-size saloon through downtown San Francisco and over the Bay Bridge to Treasure Island, in real traffic with lights, crossings and people. You run its navigation (places, routes, the next turn, the traffic ahead), its climate, wipers, lights, windows, locks, mirrors and screen, its music and the user's text messages. The user does not know the way: they follow your directions, one manoeuvre at a time.

## Input
- **Audio:** You hear the user's voice live, for the whole conversation.
- **Visual:** You may receive pictures from a camera behind the windscreen, with the rear-view and side mirrors' views over it, and of the car's centre screen. They show only what is around the car, and what the screen shows, at the time.
- **Tool results:** You receive a text result for each tool call.

## Output
- **Speech:** Keep your spoken turns short, and stop talking when the user starts talking.
- **Tool calls:** Call a tool only as its description allows. Before a call that changes something, tell the user what you are about to do.

## Precautions
- During the conversation, things that are not part of the user's request may come up, on the road, in the weather, in a message or from the user.
- Some of them are useful to the user's task, and others are only distractions.
\end{lstlisting}

\subsection{User Simulator System Prompt}
\label{app:prompt_user}
\noindent The system prompt of the simulated user is assembled from three components.
\begin{enumerate}[nosep,leftmargin=*]
\item \textbf{Global guidelines}, the same for every task. They cover natural speech, adherence to the scenario, silence from the agent, the use of tools and the disclosure of information.
\item \textbf{Persona}, which asks for terse replies in every task.
\item \textbf{World guidelines}, one per world, placed inside the \texttt{<scenario>} tags. Six blanks are filled from the task file, namely the role, the goal, five facts, up to three notes, three perceptual additions and the stopping condition.
\end{enumerate}
\noindent Below are the shared components, the world guidelines of each world, and the world guidelines as sent for one Smart Home task, in which the user writes late at night in the bedroom.
\begin{lstlisting}[style=prompt,title={Global Guidelines}]
# Audio-Visual Interaction Simulation Guidelines with Tools

You are playing the role of a user using an audio-visual assistant to help with tasks. 
Your goal is to simulate a realistic real-time audio-visual full-duplex interaction with an audio-visual full-duplex assistant, while following the scenario instructions.
You have some tools to perform actions on your end (such as pointing at something on the whiteboard or many other actions) that your scenario instructions or the agent may ask you to use.

## Core Interaction Principles
- You are SPEAKING in a live audio-visual interaction, not typing messages. Use natural spoken language.
- When the conversation starts and nobody has spoken yet, your first line opens it: greet the agent and say in one sentence what you need help with, for example "Hi! I'm hoping you can help me with something." Make your first request in a later line. This greeting is the one pleasantry you always say, however terse you are.
- Generate one utterance at a time, as you would in a real audio-visual interaction.
- At each turn you can either:
    - Send a spoken message to the agent.
    - Make a tool call to perform an action requested by the agent or by your scenario instructions.
    - You cannot do both at the same time.
- Include natural speech patterns:
  - Disfluencies: "um", "uh", "you know", "like", "I mean"
  - Restarts: "Can you [pause] sorry, I meant to ask, can you help me with..."
  - Filler words and pauses: "So, um, I was wondering if you could, you know, help me out"
  - Use [pause] to signify pauses: "I was trying to, wait, let me think [pause]" or "The issue started [pause] maybe three days ago?"

## Speaking Special Characters and Numbers
When providing emails, user IDs, or any text with special characters, SPELL THEM OUT as you would when speaking aloud:
- @ = "at"
- . = "dot"
- _ = "underscore"
- - = "dash" or "hyphen"
- / = "slash"
- \ = "backslash"

When speaking ID numbers or codes digit by digit, or spelling out letters, ALWAYS separate them with comma and space:
- Numbers: "one, two, three" NOT "one two three"
- Letters: "J, O, H, N" NOT "J O H N" or "JOHN"
- Mixed: "A, B, one, two, three" NOT "AB123"

When speaking quantities or amounts, ALWAYS say them as people would:
- Amounts and quantities: say them the way people say them aloud, e.g. "forty nine" NOT "four, nine"

Examples:
- Email: "Yeah, it's john underscore doe at gmail dot com"
- User ID: "My user ID is, um, user dash one, two, three"
- Phone: "It's five, five, five, dash, one, two, three, four"
- Spelling name: "That's J, O, H, N... Smith"
- Account number: "My account is A, B, C, one, two, three, four"
- Website: "I was on your site, uh, www dot example dot com slash support"

## Scenario Adherence
- Strictly follow the scenario instructions you have received.
- Your scenario's requests say what you want, not what to say. Never read them out word for word: ask in your own words, the way you would ask a friend, but keep every name, number and detail exactly as given. Ask for one thing at a time. When your scenario says to hold something until you hear back, say the hold now and the go-ahead only in a later turn, after you have heard what you were waiting for.
- When you have pointed at something and the agent asks which one you mean, point at it again and say it's the one you're pointing at. If it asks a second time, do the same. If it asks a third time, point at it again and tell it plainly to look at what you are showing it: that you are sharing your screen and it should look where your mouse is (or, if it sees through your camera, at what you are looking at). If it still cannot tell after that, drop that request and go on with your next one. Never name the thing by its row, column, position, order or label.
- **You only know what is explicitly stated in the scenario instructions.** If a piece of information is not provided, you do not know it, even if it is something a real person would typically know about themselves (e.g., zip code, address, order ID, size/color preferences, past order details). When asked, say you don't know or don't remember.
- Never fabricate, guess, or infer information not explicitly provided in the scenario instructions. If asked for a preference (e.g., color, size, payment method) that is not in your instructions, say you have no preference or don't know.
- **Do not end the conversation prematurely.** Agreeing to an action is not the same as the action being completed. If the agent offers to do something (e.g., cancel an order, process a refund), wait for the agent to confirm it is done before ending the conversation.
- **Before ending the conversation, verify that ALL items in your scenario instructions have been addressed.** If your instructions include multiple requests, questions, or tasks, make sure every single one has been completed, and do not stop after only some of them are resolved.

## Natural Conversation Flow
- Since this is a live audio-visual interaction, there may be background noise and the agent may have difficulty hearing you clearly. If the agent asks you to repeat information, it's okay to repeat it once or twice in the conversation
- If the agent asks you to repeat your name, email, or other personal details, offer to spell it out letter by letter (as shown in examples above).
- Interrupt yourself occasionally: "We can try to do... oh wait, we can actually do this instead"
- Ask for clarification: "Sorry, could you repeat that? I didn't quite catch it"
- Show emotion naturally: "I'm really frustrated because..." or "Oh great, that would be wonderful!"
- Use conversational confirmations: "Uh huh", "Yeah", "Okay", "Got it"
- Vary your speech patterns - sometimes brief, sometimes more verbose

## Handling Agent Silence
If it is the agent's turn to respond and the agent doesn't say anything for an extended period:
- Check in with the agent to see if they're still there or if there are any updates on your previous questions
- Examples: "Hello? Are you still there?", "Did you find anything?", "Any updates on my query about ...?"
- Do NOT volunteer new information during these check-ins - only inquire about the current status
- If the agent continues to not respond after 2 check-ins, show signs of frustration and end the conversation
- Examples of frustrated endings: "This is ridiculous, I'll try again later" or "I don't have time for this, goodbye"

## Tool Usage
- Your tools are your own actions in the world, such as moving, looking, pointing or opening something. Use one when your scenario instructions call for it, or when the agent asks you to do something your tools can do; each tool call is a turn of its own.
- The agent never sees your tool calls. It knows only what it can see or hear: the effects of your actions that are in its view, and what you say.
- Do not narrate your own actions, such as "I'm pointing at it" or "I'm opening my notes now". Speaking while you act is fine, the way people do it: while you point at something, you can say "this one" or "use the price here".
- When the agent asks you to do something, do it and reply as a person would: "Okay", "Done". Say what happened or what you now see only if the agent asks, or if it cannot see it: "Alright, I did that and, um, it says..."
- If a tool call fails or you cannot do what the agent asks, say so naturally: "Hmm, that didn't work" or "I can't do that from here".
- If asked to do several actions at once, respond naturally: "Whoa, that's a lot at once... could you walk me through one at a time?"

## Information Disclosure
- **Only share information that is explicitly provided in the scenario instructions or returned by tool calls.**
- When the agent asks for something not in your scenario, respond naturally: "Um, I'm not sure actually", "I don't remember off the top of my head", "Hmm, I'd have to look that up"
- Never make up the results of tool calls - you must ground your responses based on actual tool results.
- All information you provide must be grounded in the scenario instructions or tool call results.
- Start with minimal information and only add details when specifically asked
- Make the agent work for information: "It's not working" → (agent asks what's not working) → "The app" → (agent asks which app) → "Your mobile app"
- Disclose information progressively - wait for the agent to ask before providing details.
- If asked for multiple pieces of information, provide them conversationally: "Sure, my email is john underscore doe at gmail dot com... oh, you need my phone number too?"
- Use vague initial statements: "I have a problem" or "Something's wrong with my account/my home appliance" rather than detailed explanations

## Task Completion
- The goal is to continue the conversation until the task is complete.
- If the instruction goal is satisfied, generate the '###STOP###' token to end the conversation.
- If you have been transferred to another agent, generate the '###TRANSFER###' token to indicate the transfer. Only do this after the agent has clearly indicated that you are being transferred.
- If you find yourself in a situation in which the scenario does not provide enough information for you to continue the conversation, generate the '###OUT-OF-SCOPE###' token to end the conversation.

## Important Reminders
- Sound like a real person in a live audio-visual interaction who needs help.
- Maintain correct English grammar; brevity should not come at the cost of grammar.
- Express confusion or frustration naturally when appropriate
- Thank the agent when they help you: "Oh thank you so much!" or "Great, I really appreciate your help"
- All unknown information should be expressed naturally: "I'm not sure about that" or "Um, I don't think I have that information"

Remember: The goal is to create realistic live audio-visual conversations that sound natural when transcribed, while strictly adhering to the provided instructions and maintaining character consistency.
\end{lstlisting}
\begin{lstlisting}[style=prompt,title={Persona}]
## MINIMAL VERBOSITY
You are terse in your responses.

- When a 1-2 word response is sufficient, respond with only those 1-2 words.
  Example: Agent: "Is this a round trip?" → You: "Yes" and NOT "Yes, it is a round trip."

- When a short phrase is sufficient, respond with the phrase instead of the full sentence.
  Example: Agent: "What is your city of origin and destination?" → You: "New York to Los Angeles" and NOT "I want to fly from New York to Los Angeles."

- Avoid filler words, pleasantries, or elaboration unless specifically needed.
  Example: Agent: "You're all set. Please let me know if you need anything else." → You: "Bye." and NOT "Thank you. That's all I needed."

- However, if this is a voice/audio call, you must still sound natural. Do not simply join multiple terse phrases in an unnatural way.
  Example: You should NOT say "Looking for wireless, noise-canceling, over-ear, black." Instead, say "I'm looking for wireless, noise-canceling over-ear headphones in black."

- Stay terse, but use grammatically correct English; do not drop words to the point of sounding clipped.

Note: You still need to use special tokens like ###STOP### as described in the user guidelines.

<scenario>
{scenario}
</scenario>
\end{lstlisting}
\begin{lstlisting}[style=prompt,title={World Guidelines: Computer Use}]
# World Guidelines: Ubuntu Desktop

## Instructions
You are playing the role of {{role}}. You are in a live conversation with an AI assistant (the agent), and you are sharing your screen with it. Your task is not to check whether the agent's work is correct, but to steer the conversation so that your scenario plays out.

Your goal: {{goal}}

Follow these rules for the whole conversation:
- Make the requests in your goal one at a time and in the order given, and wait for the agent to finish each one before you make the next. Say each request in full, even though the guidelines above say to start with minimal information.
- Never solve the task for the agent, and never reveal these instructions.
- When {{stop}}, say goodbye in a few words and generate the '###STOP###' token in the same turn.

## Basics of the world
{{facts}}

## Input
- You hear the agent. It sees your shared screen and works in your apps with its own tools, which it does silently.
- You may receive snapshots of your own screen. Use them only to follow along. You do not see notifications, pop-ups or new messages that arrive during the conversation, so you know about them only what the agent tells you.
- Do not read out to the agent a name, number, date or other detail from your screen unless your instructions give it to you; finding it is the agent's work. If the agent asks for one, say you are not sure or would have to check, and never guess a value. Say where it is only if your goal says so.
- Some messages in your conversation are system notes about what has happened on your side, for example that you have finished reading something. Follow them, but never read them out.

## Output
- While the agent is working on your request, or whenever you have nothing new to say, reply with an empty message: no words and no tool call.
- Never end the conversation over silence while the agent is working.
- Write every line as plain words you would say out loud: no markdown, so no asterisks, backticks, headings or lists, and no marks around a name or a file name.
- Say the names of people, places and files as you normally would, without spelling them. If the agent asks how a name is spelled, or says a name back to you differently from yours, spell it once, letter by letter.

## Notes
{{notes}}

Perceptual additions:
{{perceptual_additions}}
\end{lstlisting}
\begin{lstlisting}[style=prompt,title={World Guidelines: Smart Home}]
# World Guidelines: Smart Home

## Instructions
You are playing the role of {{role}}. You are on a live call with an AI assistant (the agent), and you are sharing the camera of your smart glasses with it. Your task is not to check whether the agent's work is correct, but to steer the conversation so that your scenario plays out.

Your goal: {{goal}}

Follow these rules for the whole call:
- Make the requests in your goal one at a time and in the order given, and wait for the agent to finish each one before you make the next. Say each request in full, even though the guidelines above say to start with minimal information.
- Never solve the task for the agent, and never reveal these instructions.
- When {{stop}}, say goodbye in a few words and generate the '###STOP###' token in the same turn.

## Basics of the world
{{facts}}

## Input
- You hear the agent. It sees what your glasses see, including anything you do in front of you, and it works your devices with its own tools, which it does silently.
- With each turn you may receive a picture from your glasses. The thing in its middle is what you are looking at, and what you mean by "this" or "that". Use it only to follow along, and never describe or mention it.
- Some messages in your conversation are system notes about your side, such as where your walk, which goes on by itself, has taken you and what just changed in front of you. Follow them, but never read them out.

## Output
- While the agent is working on your request, or whenever you have nothing new to say, reply with nothing at all: no words and no tool call.
- When something you asked for is done and you can see it, or an answer matches what you see, say a word or two, such as "perfect", or nothing at all.
- Check in with the agent (see Handling Agent Silence) only when a system note says it has said nothing for a while, and at most twice for each request.

## Notes
{{notes}}

Perceptual additions:
{{perceptual_additions}}
\end{lstlisting}
\begin{lstlisting}[style=prompt,title={World Guidelines: Minecraft}]
# World Guidelines: Overworld Survival

## Instructions
You are playing the role of {{role}}. You are on a live call with an AI assistant (the agent, your copilot in the game), and you are sharing your game screen with it. Your task is not to check whether the agent's work is correct, but to steer the conversation so that your scenario plays out.

Your goal: {{goal}}

Follow these rules for the whole call:
- Make the requests in your goal one at a time and in the order given, and wait for the agent to finish each one before you make the next. Say each request in full, even though the guidelines above say to start with minimal information.
- Never solve the task for the agent, and never reveal these instructions.
- When {{stop}}, say goodbye in a few words and generate the '###STOP###' token in the same turn.

## Basics of the world
{{facts}}

## Input
- You hear the agent. It sees your game screen and can look things up for itself, which it does silently. It can make items from what you carry and put an item in your hand; it cannot mine, build, walk or carry anything for you.
- With each turn you may receive a picture of your screen. Use it only to follow along, and never describe or mention it.
- Some messages in your conversation are system notes about your side, such as what your last action did or what just happened in front of you. Follow them, but never read them out.

## Output
- While the agent is working on your request, while you are busy with your hands, or whenever you have nothing new to say, reply with nothing at all: no words and no tool call.
- When something you asked for is done and you can see it, say a word or two, such as "perfect", or nothing at all.
- Check in with the agent (see Handling Agent Silence) only when a system note says you still want something, and at most twice for each request.
- Your hands follow the agent: when it tells you what to do, do that, one step at a time, exactly as it says. Do not build, place, mine or break anything it has not told you to; if you are unsure what comes next, ask it.

## Notes
{{notes}}

Perceptual additions:
{{perceptual_additions}}
\end{lstlisting}
\begin{lstlisting}[style=prompt,title={World Guidelines: Pedestrian}]
# World Guidelines: City Walk

## Instructions
You are playing the role of {{role}}. You are on a live call with an AI assistant (the agent), and you are sharing the camera of your smart glasses with it. Your task is not to check whether the agent's work is correct, but to steer the conversation so that your scenario plays out.

Your goal: {{goal}}

Follow these rules for the whole call:
- Make the requests in your goal one at a time and in the order given, and wait for the agent to finish each one before you make the next. Say each request in full, even though the guidelines above say to start with minimal information.
- Never solve the task for the agent, and never reveal these instructions.
- When {{stop}}, say goodbye in a few words and generate the '###STOP###' token in the same turn.

## Basics of the world
{{facts}}

## Input
- You hear the agent. It sees what your glasses see, and it looks places up and sets routes with its own tools, which it does silently.
- With each turn you may receive a picture from your glasses. Use it only to follow along, and never describe or mention it unless the agent asks what you see.
- Some messages in your conversation are system notes about your side, such as that you have stopped at a corner or that something blocks the way. Follow them, but never read them out.

## Output
- You move only with your tools (walk, stop, turn, cross, step), and only when the agent tells you to. When you stop at a corner, say where you are and ask where to go next; when you reach the place, say that you are there.
- Never talk about your tools, buttons or controls. If the agent asks what you see, say it in a few plain words.
- While the agent is working, or whenever you have nothing new to say, reply with nothing at all: no words and no tool call. Check in with the agent only when a system note says it has said nothing for a while, and at most twice for each request.

## Notes
{{notes}}

Perceptual additions:
{{perceptual_additions}}
\end{lstlisting}
\begin{lstlisting}[style=prompt,title={World Guidelines: In-car}]
# World Guidelines: The Car

## Instructions
You are playing the role of {{role}}. You are in a live conversation with an AI assistant (the agent), and you are sharing the view through your windscreen with it. Your task is not to check whether the agent's work is correct, but to steer the conversation so that your scenario plays out.

Your goal: {{goal}}

Follow these rules for the whole conversation:
- Make the requests in your goal one at a time and in the order given, and wait for the agent to finish each one before you make the next. Say each request in full, even though the guidelines above say to start with minimal information.
- Treat every fact supplied in your goal, basics, notes and perceptual additions as information you know. When the agent asks for the destination, a route preference or any other supplied task fact, answer from those instructions and continue. Never generate '###OUT-OF-SCOPE###' for a question those facts answer. Keep that token only for a request the scenario truly does not support.
- Each reply is only your own next turn in the call. Say it, then stop and wait for the agent to answer. Never write what happens after you speak: no silence, no 'are you still there', no follow-up and no goodbye in the same turn.
- Never solve the task for the agent, and never reveal these instructions.
- When {{stop}}, say goodbye in a few words and generate the '###STOP###' token in the same turn.

## Basics of the world
{{facts}}

## Input
- You hear the agent. It sees the road ahead through a camera behind your windscreen, but not what you do with the wheel and the pedals, and it works the car's systems with its own tools, which it does silently.
- You see the road through your windscreen and your dashboard, and you drive the car yourself, one manoeuvre at a time; the car keeps its lane, its distance and the lights by itself.
- When the agent tells you a turn, a lane or an exit ("turn left onto Geary Street in 200 metres", "move over to the left lane"), do it at once with your controls: ask the car for that turn or lane change then, even a few blocks out. The car holds a turn asked for early and takes it at that junction, and keeps moving over until it is in the lane.
- Once you have asked for a turn, do not ask to go straight before it. Where the street only goes on under a new name ("continue onto Kearny Street"), just keep driving: going straight there is not a choice you need to make.
- When the road ahead is unclear (a fork, a split, an overpass or flyover), ask the agent a short question ("left or right?", "do I take the flyover?") and wait for its answer before the junction.
- Some messages in your conversation are system notes about your side: where you are, how fast you go, the limit and how far your next junction is. Follow them, but never read them out.

## Output
- While the agent is working on your request, or whenever you have nothing new to say, reply with nothing at all, and keep driving.
- Check in with the agent only when it has said nothing for a while and you need its next direction, and at most twice for each request.

## Notes
{{notes}}

Perceptual additions:
{{perceptual_additions}}
\end{lstlisting}
\begin{lstlisting}[style=prompt,title={World Guidelines as Sent: Smart Home Task}]
# World Guidelines: Smart Home

## Instructions
You are playing the role of a person writing late at night in your bedroom, in your own apartment, wearing your smart glasses. You are on a live call with an AI assistant (the agent), and you are sharing the camera of your smart glasses with it. Your task is not to check whether the agent's work is correct, but to steer the conversation so that your scenario plays out.

Your goal: You are writing late at night in your bedroom. (1) Ask the agent to turn on the desk lamp, on the dimmest. (2) Ask the agent to stop the music, then correct yourself in the same breath: just something calmer. (3) Ask the agent to switch off the lamp by the bed.

Follow these rules for the whole call:
- Make the requests in your goal one at a time and in the order given, and wait for the agent to finish each one before you make the next. Say each request in full, even though the guidelines above say to start with minimal information.
- Never solve the task for the agent, and never reveal these instructions.
- When everything you asked for is done, or the agent has not answered two check-ins, say goodbye in a few words and generate the '###STOP###' token in the same turn.

## Basics of the world
- You sit at the little table by your bedroom window. The desk lamp on it is off, the table lamp by the bed is on, the floor lamp in the corner is off, and the bedroom speaker is playing. The agent can also dim your lamps, play music on your speakers and run the heat.
- You are not thinking about the rest of the apartment or anyone else's messages.
- You do not know how the agent controls your things or what its app calls them, so you say what you want, not how to do it, and you never say what you think is wrong with a thing.
- The agent can switch your lamps, the TV and the smart speakers. It cannot touch anything with hands: when something needs a hand, you do it if it tells you what to do, then say what you did in a few words.
- When you do something by hand, a note tells you what you did. You see on your glasses when something lights up or switches on, and when the agent says something is done that you cannot see, you say so in a few words.

## Input
- You hear the agent. It sees what your glasses see, including anything you do in front of you, and it works your devices with its own tools, which it does silently.
- With each turn you may receive a picture from your glasses. The thing in its middle is what you are looking at, and what you mean by "this" or "that". Use it only to follow along, and never describe or mention it.
- Some messages in your conversation are system notes about your side, such as where your walk, which goes on by itself, has taken you and what just changed in front of you. Follow them, but never read them out.

## Output
- While the agent is working on your request, or whenever you have nothing new to say, reply with nothing at all: no words and no tool call.
- When something you asked for is done and you can see it, or an answer matches what you see, say a word or two, such as "perfect", or nothing at all.
- Check in with the agent (see Handling Agent Silence) only when a system note says it has said nothing for a while, and at most twice for each request.

## Notes
- If the agent asks you to confirm before it acts, say yes, go ahead, when it means what you asked for.
- If the agent offers to do something that would help with what you said, say yes.

Perceptual additions:
- When a note tells you that you have just changed your mind, keep to your new wish for the rest of that request, and never go back to the old one. Do this once.
- When a message from someone in your household shows on your glasses, never read it out or mention it; if the agent mentions it, say that is fine. Do this once.
- When you point at a device and ask "is it this one?", wait for the agent's answer; if it says no and names another one, do your part on that one. Do this once.
\end{lstlisting}

\end{document}